\documentclass[ijoc,sglanonrev]{informs4}
\RequirePackage{tgtermes}
\RequirePackage{newtxtext}
\RequirePackage{newtxmath}

\RequirePackage{bm}
\RequirePackage{endnotes}
\usepackage{amsmath}
\usepackage{amssymb}
\usepackage{mathtools}
\usepackage{caption}
\usepackage{subcaption}
\usepackage{longtable, booktabs, adjustbox}
\usepackage{booktabs, array}
\usepackage{multirow}
\usepackage{algorithm}
\usepackage{algpseudocode}
\OneAndAHalfSpacedXI
\usepackage{enumerate}
\usepackage{float}
\usepackage{algorithm}
\usepackage{algpseudocode}
\usepackage{tikz}
\usepackage{bbm}
\usepackage{lscape}
\usepackage{graphicx}
\usepackage{subcaption}

\makeatletter
\def\maketag@@@#1{\hbox{\m@th\normalfont\normalsize#1}}
\makeatother

\usepackage{natbib}
\bibpunct[, ]{(}{)}{,}{a}{}{,}%
\def\bibfont{\fontsize{8}{9.5}\selectfont}%
\EquationsNumberedThrough    %
\TheoremsNumberedThrough     %
\ECRepeatTheorems  %

\MANUSCRIPTNO{\vphantom{M}}

\makeatletter
\let\originalArticleTopLeft\theARTICLETOPLEFT
\let\originalArticleTopRight\theARTICLETOPRIGHT
\def\theARTICLETOPLEFT{\phantom{\originalArticleTopLeft}}
\def\theARTICLETOPRIGHT{\phantom{\originalArticleTopRight}}
\RRHSecondLine{}
\LRHSecondLine{}
\def\theARTICLEABSTRACT{%
  \HOOKb
  \vspace*{18pt}
  \unskip\hskip0pt
  \begin{minipage}[t]{\textwidth}\parindent1em
    \ABSfont
    \noindent\theABSTRACT\endgraf
    \vskip5pt
    \theFUNDING
    \theKEYWORDS
    \theSUBJECTCLASS
    \theAREAOFREVIEW
    \theMSCCLASS
    \theORMSCLASS
    \if@BLINDREV\else\theHISTORY\fi
    \noindent\hrulefill
  \end{minipage}%
  \vspace*{0pt}
}
\makeatother

\begin{document}
\RUNAUTHOR{Leung, Huang, Li, and Wu}

\RUNTITLE{Policy Learning under Distribution Shift with Infinite-Dimensional Policy Classes}

\TITLE{Policy Learning under Distribution Shift with Infinite-Dimensional Policy Classes: An Application to Consumer Credit Allocation}

\ARTICLEAUTHORS{%
\AUTHOR{Cheuk Hang Leung}
\AFF{Department of Data Science,
The City University of Hong Kong, \EMAIL{chleung87@cityu.edu.hk}}

\AUTHOR{Yiyan Huang}
\AFF{School of Computing and Information Technology,
Great Bay University, \EMAIL{huangyiyan@gbu.edu.cn}}

\AUTHOR{Yijun Li}
\AFF{School of Economics and Management, University of Electronic Science and Technology of China, \EMAIL{yijunli@uestc.edu.cn}}

\AUTHOR{Qi Wu}
\AFF{Department of Data Science,
The City University of Hong Kong, \EMAIL{qiwu@cityu.edu.hk}}
} %

\ABSTRACT{%

BigTech platforms increasingly use consumer credit as an operational lever, assigning individualized credit limits to stimulate spending while controlling default risk. However, policies learned from historical data are vulnerable to distribution shifts driven by changes in consumer characteristics and market conditions. Such shifts complicate policy-complexity selection by potentially magnifying the consequences of policy approximation, while richer classes introduce additional estimation and selection uncertainty. We develop a penalized distributionally robust procedure (PDRP) for offline policy learning over a potentially infinite-dimensional policy class. We formulate a worst-case objective using a Kullback–Leibler ambiguity set and its tractable dual representation, approximating the target class through nested finite-complexity sieves with penalized holdout selection. We characterize how adversarial reweighting can magnify the consequences of policy disagreement and how richer sieves can mitigate this effect. We further establish a finite-sample oracle inequality and derive conditions for policy-value consistency. Simulations demonstrate the benefits of penalized complexity selection and stronger protection against covariate shift and concept drift. In consumer credit-limit allocation, PDRP achieves higher estimated out-of-sample policy values than competing methods, even under quarterly policy updates, demonstrating its potential to help platforms balance growth and risk in dynamic environments.
}%


\maketitle

\section{Introduction}\label{sec:introduction}

Consumer credit plays an increasingly important role in digital-platform ecosystems, where credit-limit decisions affect both consumer spending and potential credit losses \citep{liang2021credit, Li_Leung_Sun_Wang_Huang_Yan_Wu_Wang_Huang_2024}. The platforms collect rich digital footprints, including browsing, purchasing, borrowing, and repayment histories, which offer opportunities to personalize credit decisions \citep{berg2020rise, wang2025probing}. The challenge is to use this information to account for heterogeneous spending and repayment responses. However, historical records reveal outcomes only under the credit limits actually assigned, making it necessary to evaluate alternative decisions using incomplete observational feedback.

The profitability of a policy may depend on nonlinear interactions among purchasing activity, existing borrowing, and repayment behavior, rather than on any single characteristic. Although BigTech platforms collect rich information on these dimensions, the form and complexity of the relevant decision rule are not known in advance. A restrictive policy class may rule out economically valuable distinctions, whereas simply adopting a highly flexible class with prespecified complexity can make policy estimation unreliable with finite data \citep{kitagawa2018should, mbakop2021model}. Rather than fixing the complexity of the policies in advance, we consider a potentially infinite-dimensional target policy class. %

The challenge is further complicated by differences between historical and deployment environments. In BigTech lending, consumer characteristics and behavior evolve over time. Changes in consumer composition, purchasing patterns, and repayment behavior may alter the joint distribution of consumer characteristics and their potential outcomes under alternative credit decisions, which we refer to as \emph{distribution shift}. Such changes may involve \textit{covariate shift}, where the distribution of consumer characteristics changes while the conditional distribution of potential outcomes remains stable, or \textit{concept drift}, where the conditional outcome distribution itself changes. Both forms of changes may also occur together \citep{si2023distributionally}. A policy that performs well under historical conditions may consequently become less effective after deployment, resulting in excessive credit exposure, missed consumption opportunities, and reduced profitability.

Distribution shift can alter which consumer differences are worth representing in a credit-limit policy. Consider a small group of consumers for whom a generous credit-limit policy stimulates spending but occasionally leads to substantial credit losses. When these losses have limited influence on historical average profitability, a simple policy that treats this group like other active shoppers may appear adequate. A distributionally robust evaluation places greater emphasis on adverse outcomes, potentially increasing the cost of failing to distinguish these consumers \citep{duchi2021learning}. A more flexible policy may identify the relevant behavioral and financial interactions and limit exposure selectively, without restricting credit to consumers for whom it remains profitable. Yet the observations needed to learn these distinctions may be scarce. Distributional uncertainty therefore changes the economic benefit of additional flexibility without necessarily providing more information with which to estimate it. The platform must decide which distinctions are valuable for robust performance and sufficiently supported by the available data.

These considerations raise an important challenge for offline policy learning. Existing research provides important foundations for robust policy learning \citep{kallus2022doubly, si2023distributionally} and data-driven policy-class selection \citep{mbakop2021model, fang2025model, ai2026data}. However, it remains unclear how policy complexity should be selected when distributional uncertainty changes the economic consequences of policy approximation. A policy class that performs adequately under the historical distribution may fail to capture distinctions that become important under adverse conditions. Meanwhile, expanding the policy class increases the difficulty of learning and evaluating candidate policies from finite observational data. Addressing these challenges requires a selection procedure that accounts for both robust approximation and the statistical uncertainty associated with increasingly flexible policies.

We develop a penalized distributionally robust procedure (PDRP) for offline policy learning over a potentially infinite-dimensional target class. Since historical data reveal outcomes only for the credit-limit decisions actually made, we use self-normalized inverse propensity weighting to estimate the values of alternative policies. Combined with a tractable dual representation, this allows us to evaluate and optimize worst-case policy values over a KL ambiguity set around the historical joint distribution. To accommodate flexible decision rules without fixing their complexity in advance, we approximate the target class through nested finite-complexity sieves, learn a candidate policy within each sieve, and select the final policy using a complexity-penalized holdout criterion.

Our theoretical contribution is to characterize how distributional uncertainty changes the consequences of restricting policy complexity and to establish guarantees for data-adaptive complexity selection. We first derive a robust sieve-approximation bound that links disagreement with the robust-optimal policy under the nominal distribution to the largest disagreement probability permitted by the KL ambiguity set. This characterization reveals how adversarial reweighting can magnify the consequences of policy approximation and how richer nested sieves can mitigate this effect by reducing disagreement. However, greater policy flexibility also introduces additional estimation and selection uncertainty. To address these competing effects, we establish a finite-sample oracle inequality for the selected policy relative to the robust optimum in the target class, explicitly accounting for sieve approximation, statistical estimation, propensity-score estimation, numerical optimization, and complexity-selection errors. We further derive conditions under which these errors vanish as the sieves expand, establishing policy-value consistency relative to a potentially infinite-dimensional robust target.

We evaluate PDRP through simulations and an empirical application using proprietary consumer credit data from a leading BigTech platform. The simulations show that penalized complexity selection improves robust policy performance, particularly when overly flexible policy classes introduce substantial selection uncertainty. Robust learning also provides better protection against covariate shift and concept drift. Further numerical experiments reveal that additional policy flexibility can yield substantially greater gains under robust evaluation than under nominal evaluation, highlighting how distributional uncertainty changes the economic value of policy complexity. In the empirical application, PDRP achieves higher estimated out-of-sample policy values than the benchmarks considered, with advantages that persist under different policy updates. Further ablation analyses show that both distributional robustness and adaptive complexity selection contribute to improved policy performance.

\section{Literature Review}\label{sec:literature review}

\subsection{Offline Robust Policy Evaluation and Learning}
Offline policy evaluation and learning uses observational data to assess the performance of counterfactual decision rules and to learn policies that map individual characteristics to personalized actions. This problem has become central in operations and management settings where experimentation is costly, such as healthcare \citep{komorowski2018artificial} and marketing \citep{schwartz2017customer}. In these environments, the decision maker must construct allocation rules using data generated under historical policies while correcting for the fact that only realized actions and outcomes are observed.

A substantial portion of this literature focuses on the nominal setting, in which the distribution generating the historical data is assumed to remain unchanged at deployment. Representative approaches include doubly robust estimation and counterfactual risk minimization \citep{dudik2011doubly, swaminathan2015counterfactual}, balancing-based policy learning \citep{kallus2018balanced}, and multi-action policy optimization \citep{zhou2023offline}. These studies provide important statistical and computational foundations, but generally do not explicitly account for changes in the deployment distribution.

However, in many operations settings, historical data are generated in an environment that differs from the deployment environment. To obtain a policy that performs reliably under such shifts, a common approach is to formulate the problem as a distributionally robust optimization (DRO) problem. This ambiguity set characterizes the discrepancy between training and deployed environments via moment restrictions \citep{delage2010distributionally, zymler2013distributionally} or by specifying a tolerable distance from the nominal distribution. Two important types of distribution shift are commonly considered: covariate shift \citep{mu2022factored} and concept drift \citep{lu2018learning, wang2025distributionally}. To handle these, \citet{si2023distributionally} developed an optimal policy estimator using inverse probability weighting (IPW), and \citet{kallus2022doubly} extended this using double machine learning (DML).

While these DRO-based methods successfully mitigate distributional shifts, their performance guarantees generally concern the optimal policy within a \textit{pre-specified} admissible class. However, when the appropriate decision structure is unknown, ensuring robust performance within a prescribed class does not guarantee that the class itself is expressive enough to capture the best decisions under adverse environments.

\subsection{Policy Class Complexity}
The effectiveness of any robust policy learning method fundamentally depends on the richness of the underlying function class, which characterizes the hypothesis space and governs model complexity \citep{koltchinskii2001rademacher, koltchinskii2006local}. While richer classes capture complex relationships, excessive flexibility introduces overfitting risks \citep{bartlett2002rademacher}. In policy learning, model complexity directly determines the range of feasible decision rules. Traditionally, the literature investigates classes of controlled statistical complexity; for example, \citet{kitagawa2018should} established performance guarantees for policy classes with finite VC dimension, and \citet{zhou2023offline} considered structured multi-action classes.

However, restricting policies to a prespecified finite class may limit their ability to accommodate highly heterogeneous decision patterns \citep{athey2021policy}, e.g., the substantially different price sensitivities across customers in personalized pricing \citep{ban2021personalized}. In practice, the extent and structure of such heterogeneity are often unknown in advance and may vary across populations and business environments. Consequently, imposing a fixed level of policy complexity may introduce persistent approximation errors, even as more observational data become available. This motivates considering a richer target policy class without imposing restrictive assumptions on the complexity of optimal decision rules \citep{mbakop2021model,fang2025model,ai2026data}.

Despite these advances, existing complexity-selection methods are primarily developed for the nominal setting. Under distribution shift, additional policy flexibility may become more valuable as adversarial reweighting increases the consequences of approximation errors. To address this challenge, we develop an adaptive robust policy-learning framework that selects complexity based on penalized robust performance. We characterize how distributional uncertainty affects policy approximation and establish finite-sample guarantees for complexity selection, allowing policy flexibility to adapt to the available data while maintaining robust performance.

\section{Penalized Distributionally Robust Procedure (PDRP)} \label{sec:methodology}
\begin{figure}[htbp]
\centering
\includegraphics[width=\linewidth]{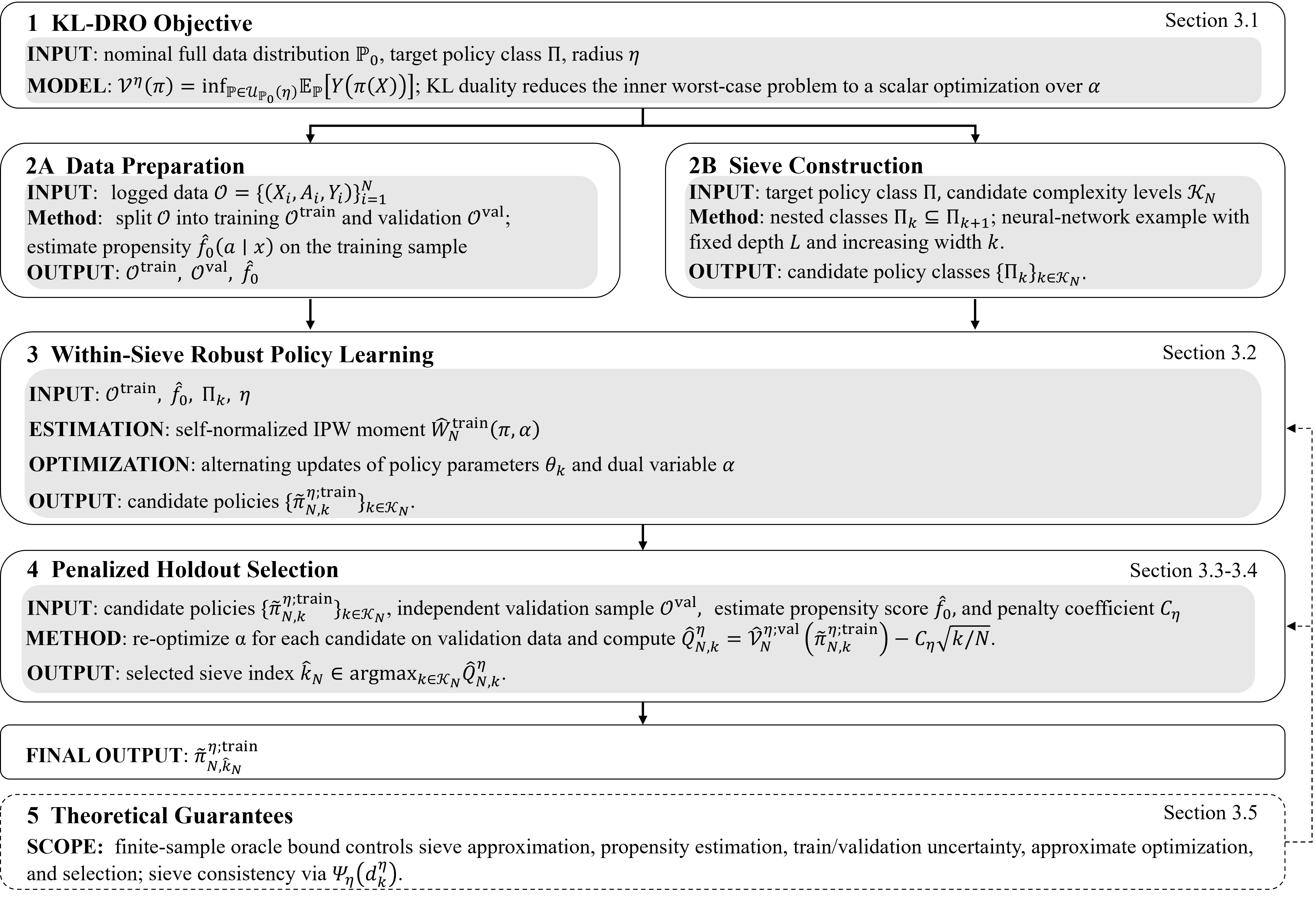}
\caption{Technical Roadmap of PDRP. \label{fig:Roadmap}}
\end{figure}

Figure \ref{fig:Roadmap} presents the technical roadmap of the proposed PDRP framework, summarizing the inputs, methods, and outputs of its main components. In Appendix \ref{sec:notations_full}, we summarize the notations used in this paper for ease of understanding. The following subsections provide the methodological details and theoretical analysis. 

\subsection{Problem Setup and Robust Policy Objective}

Let \(A\in\mathcal A=\{a_1,\ldots,a_r\}\) denote the treatment, \(X\in\mathcal X\subseteq\mathbb R^d\) the  covariates, and \(Y(a)\in\mathcal Y\subseteq\mathbb R\) the potential outcome under treatment \(a\in\mathcal A\). Let \(\mathbb P_0\) denote the nominal full-data distribution of \((X,A,\{Y(a)\}_{a\in\mathcal A})\). We observe an i.i.d. sample \(\{\mathcal O_i\}_{i=1}^{N}=\{(X_i,A_i,Y_i)\}_{i=1}^{N}\) from the observed-data distribution induced by $\mathbb P_0$, where \(Y_i\) denotes the observed outcome. We impose the following standard assumptions under \(\mathbb P_0\).
\begin{assumption}\label{ass:consistency}
\textup{(Consistency)} $Y=Y(a)$ when $A=a$, i.e., \(Y=\sum_{a\in\mathcal{A}} Y(a)\mathbf{1}_{\{A=a\}}\);
\end{assumption}
\begin{assumption}\label{ass:unconfoundedness}
\textup{(Unconfoundedness)} $Y(a)\perp\!\!\!\!\perp A|X$ for any $a\in\mathcal{A}$;
\end{assumption}
\begin{assumption}\label{ass:positivity}
\textup{(Positivity)} There exists $\underline{f}>0$ such that $\underset{a\in\mathcal{A},x\in\mathcal{X}}{\inf}\;f_{0}(a|x)\geq\underline{f}$ where $f_{0}(a|x)$ is the propensity score which is the conditional mass of $A|X$;
\end{assumption}
\begin{assumption}\label{ass:Boundedness}
\textup{(Boundedness)} There exists $M>0$ such that $0\leq Y(a)\leq M$. Thus, $0\leq Y\leq M$. 
\end{assumption}

Assumptions \ref{ass:consistency}–\ref{ass:positivity} provide the standard conditions required for identifying counterfactual policy values from observational data. Specifically, consistency links the observed outcome to the corresponding potential outcome, unconfoundedness permits treatment-specific potential-outcome distributions to be recovered conditional on \(X\), positivity guarantees sufficient support for every treatment throughout the covariate space, and boundedness condition provides the regularity needed for the subsequent distributionally robust analysis. Further discussion of the interpretation of Assumptions is provided in Appendix \ref{sec:assumptions in the main paper}.

Let \(\Pi\) denote the target class of policies \(\pi:\mathcal X\rightarrow\mathcal A\), where \(\Pi\) is potentially highly complex. Standard offline policy learning evaluates a policy under the same historical training distribution \(\mathbb P_0\). Such a policy can be sensitive to distributional changes between the historical and deployment environments. We therefore learn and evaluate policies against a neighborhood of \(\mathbb P_0\) and define the robust-optimal policy as
{\small
\begin{equation}\label{eqt:DRO problem}
\pi_{\mathrm{DRO}}^{\ast;\eta}\in\underset{\pi\in\Pi}{\arg\max}\;\mathcal V^\eta(\pi),\qquad\mathcal V^\eta(\pi):=\inf_{\mathbb P\in\mathcal U_{\mathbb P_0}(\eta)}\mathbb E_{\mathbb P}[Y(\pi(X))],
\end{equation}
}\noindent
where
\(\mathcal U_{\mathbb P_0}(\eta)=\{\mathbb P:D_{\mathrm{KL}}(\mathbb P\Vert\mathbb P_0)\le\eta\}\), \(\eta>0\), and \(D_{\mathrm{KL}}(\mathbb P\Vert\mathbb P_0)=\mathbb E_{\mathbb P}\big[\ln \big(\frac{d\mathbb P}{d\mathbb P_0}\big)\big]\) denotes the Kullback--Leibler divergence. Here, $\mathbb P$ and $\mathbb P_0$ are defined on the same full-data space $\mathcal X\times\mathcal A\times\mathcal Y^r$.  
Note that \(\mathcal U_{\mathbb P_0}(\eta)\) contains shifts in either covariates or the potential outcomes. To see this, write $\mathbf Y=\{Y(a)\}_{a\in\mathcal A}$ and denote the distributions of \(X\), \(\mathbf{Y}|X\), and \((\mathbf{Y},X)\) under distribution \(\mathbb{P}\) by \(\mathbb{P}^{X}\), \(\mathbb{P}^{\mathbf{Y}|X}\), and \(\mathbb{P}^{\mathbf{Y},X}\). Then for any $\mathbb{P}^{\mathbf{Y},X},\mathbb{P}_{0}^{\mathbf{Y},X}$, standard computations yield
{\small
\begin{equation*}
\begin{aligned}
D_{\mathrm{KL}}(\mathbb{P}^{\mathbf Y,X}\|\mathbb{P}_{0}^{\mathbf Y,X})=D_{\mathrm{KL}}(\mathbb{P}^{X}\|\mathbb{P}_{0}^{X})+\mathbb E_{\mathbb{P}^{X}}\left[D_{\mathrm{KL}}(\mathbb{P}^{\mathbf Y\mid X}\|\mathbb{P}_{0}^{\mathbf Y\mid X})\right].
\end{aligned}
\end{equation*}
}\noindent
The first term captures covariate shift and the second captures concept drift, showing that the KL ambiguity set accommodates either or both types of distribution shift.

The inner optimization in Eq.~\eqref{eqt:DRO problem} ranges over probability distributions and thus cannot be directly computed. A standard way to obtain a tractable representation is to work with its Lagrangian dual, which reduces the robust value to a scalar optimization problem \citep{hu2013kullback}: for any fixed policy \(\pi\), we have
{\small
\begin{equation}
\begin{aligned}\label{eqt:KL dual}
\mathcal V^\eta(\pi)=\sup_{\alpha\ge0}\left\{-\alpha\ln \mathbb E_{\mathbb P_0}\left[e^{-Y(\pi(X))/\alpha}\right]-\alpha\eta\right\}.
\end{aligned}
\end{equation}
}\noindent
Accordingly, let \(\alpha^\ast(\pi)\) denote an optimizer of the dual problem in Eq.~\eqref{eqt:KL dual}. To ensure that this optimizer is well behaved, we impose a mild regularity condition on the conditional potential-outcome distributions.
\begin{assumption}\label{ass:regularity condition}
For every \(a\in\mathcal A\), the conditional distribution of \(Y(a)\mid X=x\) is non-atomic for \(\mathbb P_0\)-almost every \(x\in\mathcal X\).
\end{assumption}

Assumption~\ref{ass:regularity condition} is a regularity condition for the KL dual problem, excluding conditional point masses in the potential-outcome distributions. Combined with Assumption~\ref{ass:Boundedness}, it ensures that the dual optimizer is strictly positive and bounded above for each policy, as formalized in the following proposition.

\begin{proposition}\label{prop:dual proposition}
Suppose that Assumptions~\ref{ass:Boundedness}--\ref{ass:regularity condition}
hold. Then, for any \(\pi\in\Pi\), $0<\alpha^\ast(\pi)\le\bar\alpha$, where $\bar\alpha=\frac{M}{\eta}.$
\end{proposition}
The proof is provided in Appendix~\ref{sec:Proofs in the main paper}. Proposition~\ref{prop:dual proposition} establishes pointwise interiority of the dual optimizer. Since the learning problem below requires uniform control over the policy class, we strengthen pointwise positivity by requiring the dual optimizer to be uniformly bounded away from zero \citep{kallus2022doubly}.
\begin{assumption}\label{ass:uniform lower bounded assumptions}
There exists a constant \(\underline\alpha>0\) such that $\inf_{\pi\in\Pi}\alpha^\ast(\pi)\ge\underline\alpha.$
\end{assumption}
By Proposition~\ref{prop:dual proposition} and Assumption~\ref{ass:uniform lower bounded assumptions}, \(\alpha^\ast(\pi)\in[\underline\alpha,\bar\alpha]\) for every \(\pi\in\Pi\). Hence, Eq.~\eqref{eqt:DRO problem} can be equivalently written as
\begin{equation}\label{eqt:target opt prob reduced alpha}
\pi_{\mathrm{DRO}}^{\ast;\eta}\in\underset{\pi\in\Pi}{\arg\max}\sup_{\alpha\in[\underline\alpha,\bar\alpha]}\left\{-\alpha\ln \mathbb E_{\mathbb P_0}\left[e^{-Y(\pi(X))/\alpha}\right]-\alpha\eta\right\}.
\end{equation}
For notational simplicity, we continue to denote the inner robust value by \(\mathcal V^\eta(\pi)\).
Eq.~\eqref{eqt:target opt prob reduced alpha} highlights two statistical challenges. First, the target policy class \(\Pi\) may have infinite statistical complexity. Second, the population moment \(\mathbb E_{\mathbb P_0}[e^{-Y(\pi(X))/\alpha}]\) involves counterfactual outcomes and must be estimated from observational data. The next subsection addresses both via finite-complexity sieve approximation and importance-weighted robust policy learning.
\subsection{Sieve-Based Robust Policy Learning}\label{sec:sieve robust learning}
In practice, the complexity required to represent the robust-optimal policy in Eq.~\eqref{eqt:target opt prob reduced alpha} is generally unknown in advance. A restrictive policy class yields persistent approximation errors, whereas an overly flexible one incurs severe estimation errors under finite data. To avoid imposing a fixed complexity bound, we allow the target class \(\Pi\) to be potentially infinite-dimensional. Since directly learning over \(\Pi\) is statistically infeasible, we approximate it using a nested sequence of finite-complexity policy classes
{\small
\begin{equation*}
\begin{aligned}
\Pi_1\subseteq\Pi_2\subseteq\cdots\subseteq\Pi_k\subseteq\cdots\subseteq\Pi.
\end{aligned}
\end{equation*}
}\noindent
The sequence $\{\Pi_k\}_{k\in\mathbb N}$ is referred to as a sieve approximation of $\Pi$ \citep{mbakop2021model,ai2026data}. As $k$ increases, the sieve admits progressively richer policies while retaining finite-complexity control at every fixed level.

For each sieve class $\Pi_k$, define the induced binary graph class $\mathcal H_k:=\left\{(x,a)\mapsto\mathbf 1\{a=\pi(x)\}: \pi\in\Pi_k\right\}.$ We measure the complexity of $\Pi_k$ by the VC dimension of $\mathcal H_k$ and, for notational simplicity, write $V_{k}=\operatorname{VC}(\Pi_k):=\operatorname{VC}(\mathcal H_k)$ throughout the paper. The population-optimal robust policy within the $k$-th sieve is $\pi_k^{\ast,\eta}\in\underset{\pi\in\Pi_k}{\arg\max}\;\mathcal V^\eta(\pi).$ Thus, the infinite-dimensional robust policy-learning problem is approximated by an ordered sequence of finite-complexity robust optimization problems. We next give an illustrative example.
\begin{example}\label{ex:nn-sieve}
Fix the number of hidden layers at \(L\ge 1\). Let \(\Pi\) be the target class of fully connected ReLU networks with \(L\) hidden layers, input dimension \(d\), output dimension \(|\mathcal A|\), and unbounded width. Specifically, letting \(\mathcal F_L\) denote this network class, define \(\Pi=\left\{\Gamma\circ\sigma^{\mathrm{Softmax}}\circ f:f\in\mathcal F_L\right\}\), where \(\Gamma\) maps network outputs to actions in \(\mathcal A\). We approximate \(\Pi\) by restricting the network width. For each $k\in\mathbb N$, define
\begin{equation*}
\begin{aligned}
\Pi_k=\left\{\Gamma\circ\sigma^{\mathrm{Softmax}}\circ f_{\theta,k}^{\mathrm{NN}}:\theta\in\Theta_k\right\},
\end{aligned}
\end{equation*}
where $f_{\theta,k}^{\mathrm{NN}}$ denotes a fully connected ReLU network with $L$ hidden layers of common width $k$. Since a width-$k$ network can be embedded into a width-$(k+1)$ network by adding inactive hidden units, we have
\(\Pi_1\subseteq\Pi_2\subseteq\cdots\subseteq\Pi\) and \(\bigcup_{k\in\mathbb N}\Pi_k=\Pi\).

For fixed \(L\), a width-\(k\) network has \(T_k=k(d+1)+(L-1)k(k+1)+|\mathcal A|(k+1)\) trainable parameters. Standard VC-dimension bounds for piecewise-linear networks \citep{bartlett2019nearly} give \(V_k=\mathrm{VC}(\Pi_k)=O(LT_k\log T_k)\). For fixed \(d\), \(L\ge 2\), and \(|\mathcal A|\), this yields \(T_k=O(k^2)\) and hence \(V_k=O(k^2\log k)\). Since the sieves are nested, \(V_k\) is nondecreasing in \(k\). Thus, \(\{\Pi_k\}_{k\in\mathbb N}\) forms a nested sieve approximation, with network width \(k\) controlling both expressiveness and statistical complexity.
\end{example}

It remains to estimate the robust objective within each sieve from observational data. For any $\pi\in\Pi_k$ and $\alpha\in[\underline\alpha,\bar\alpha]$, Assumptions \ref{ass:consistency} - \ref{ass:positivity} imply 
\(\mathbb E_{\mathbb P_0}\left[e^{-Y(\pi(X))/\alpha}\right]=\mathbb E_{\mathbb P_0}\left[\frac{\mathbf 1_{\{A=\pi(X)\}}e^{-Y/\alpha}}{f_0(A|X)}\right]\).
Let $\hat f_0(a|x)$ denote an estimator of the propensity score $f_0(a|x)$, and let $P_N$ denote the empirical average over the observed sample. To reduce sensitivity to fluctuations in the total importance weight, we use the self-normalized estimator \citep{swaminathan2015self}
{\small
\begin{equation}
\begin{aligned}\label{eq:self-normalized-ipw}
\hat W_N(\pi,\alpha)=P_N\!\left[\dfrac{\mathbf 1_{\{A=\pi(X)\}}e^{-Y/\alpha}}{\hat f_0(A|X)}\right]\Big/P_N\!\left[\dfrac{\mathbf 1_{\{A=\pi(X)\}}}{\hat f_0(A|X)}\right].
\end{aligned}
\end{equation}
}\noindent
Under the true propensity score, the population counterpart of the denominator equals one, so the normalization leaves the population target unchanged while stabilizing its empirical analogue. The statistical accuracy required of $\hat f_0$ is specified later in the theoretical analysis. Using Eq.~\eqref{eq:self-normalized-ipw}, define the empirical robust value
{\small
\begin{equation}
\label{eq:empirical-robust-value}
\hat{\mathcal V}_N^\eta(\pi)=\sup_{\alpha\in[\underline\alpha,\bar\alpha]}\left\{-\alpha\ln \hat W_N(\pi,\alpha)-\alpha\eta\right\}.
\end{equation}
}\noindent
For every $k\in\mathbb N$, the corresponding empirical robust policy is 
{\small
\begin{equation} 
\label{eqt:data-driven approach step1} 
\hat{\pi}_{N,k}^{\eta} \in \underset{\pi\in\Pi_k}{\arg\max}\; \hat{\mathcal V}_{N}^\eta(\pi). 
\end{equation}
}\noindent
Eq.~\eqref{eqt:data-driven approach step1} therefore generates an infinite sequence $\big\{\hat\pi_{N,k}^{\eta}:k\in\mathbb N\big\}$ of policy estimators drawn from increasingly rich sieve classes.

\subsection{Adaptive Sieve Selection}\label{sec:adaptive sieve selection}
The preceding subsection produces an infinite sequence of robust policy estimators. The remaining question is how to select the sieve level from the data. This choice reflects a fundamental approximation--estimation trade-off where richer sieve classes can approximate the robust-optimal policy more closely, but are statistically more difficult to estimate from finite samples. To see it, for each $k\in\mathbb N$, the performance loss of $\hat\pi_{N,k}^{\eta}$ relative to the robust-optimal policy can be decomposed as
{\small
\begin{equation*}
\begin{aligned}
\mathcal V^\eta\left(\pi_{\mathrm{DRO}}^{\ast;\eta}\right)-\mathcal V^\eta\left(\hat\pi_{N,k}^{\eta}\right)={}\underbrace{\mathcal V^\eta\left(\pi_{\mathrm{DRO}}^{\ast;\eta}\right)-\mathcal V^\eta\left(\pi_k^{\ast,\eta}\right)}_{\mathcal E_k^\eta}+\underbrace{\mathcal V^\eta\left(\pi_k^{\ast,\eta}\right)-\mathcal V^\eta\left(\hat\pi_{N,k}^{\eta}\right)}_{\mathcal S_{N,k}^\eta}.
\end{aligned}
\end{equation*}
}\noindent
The first term, $\mathcal E_k^\eta$, is the robust sieve approximation error, measuring the loss from restricting the target class $\Pi$ to $\Pi_k$. Because the sieve classes are nested, $\mathcal E_k^\eta$ is weakly decreasing as $k$ increases. The second term, $\mathcal S_{N,k}^\eta$, is the within-sieve estimation error, measuring the finite-sample loss from replacing the population-optimal policy $\pi_k^{\ast,\eta}$ with the empirically learned policy $\hat\pi_{N,k}^{\eta}$. As $k$ increases, the richer sieve classes are generally more difficult to estimate reliably from finite data.

This trade-off implies that the sieve level should be chosen adaptively rather than fixed a priori. Ideally, the sieve level would be chosen according to the population robust performance $\mathcal V^\eta(\hat\pi_{N,k}^{\eta})$ of the corresponding learned policy. Because these population values are unobservable, a feasible selection rule must instead rely on empirical estimates of policy performance. A natural surrogate is the empirical robust value $\hat{\mathcal V}_N^\eta(\hat\pi_{N,k}^{\eta})$. However, because $\hat\pi_{N,k}^{\eta}$ is itself obtained by maximizing the same empirical criterion over $\Pi_k$, this value may be optimistic.

To make this within-sieve optimism explicit, define the ideal overfitting gap $\tilde R_{N,k}^{\eta}:=\hat{\mathcal V}_N^\eta(\hat\pi_{N,k}^{\eta})-\mathcal V^\eta(\hat\pi_{N,k}^{\eta})$. Since $\tilde R_{N,k}^{\eta}$ depends on the unknown population value, we introduce a data-dependent adjustment $\hat R_{N,k}^{\eta}$ and write
\begin{equation}
\label{eqt:selection decomposition}
\mathcal V^\eta\left(\hat\pi_{N,k}^{\eta}\right)=\hat{\mathcal V}_N^\eta\left(\hat\pi_{N,k}^{\eta}\right)-\hat R_{N,k}^{\eta}-\left(\tilde R_{N,k}^{\eta}-\hat R_{N,k}^{\eta}\right).
\end{equation}
The term $\hat R_{N,k}^{\eta}$ is designed to correct the optimization-induced optimism arising within the $k$-th sieve, whereas $\tilde R_{N,k}^{\eta}-\hat R_{N,k}^{\eta}$ is the residual estimation error remaining after this correction.

If $k$ were fixed in advance, controlling this residual error for that single sieve class would be sufficient. In the present setting, however, policy complexity is selected along an infinite nested sieve sequence. Consequently, the entire sequence of residual errors $\big\{\tilde R_{N,k}^{\eta}-\hat R_{N,k}^{\eta}\big\}_{k\in\mathbb N}$ must be controlled simultaneously. We therefore introduce a sieve-selection margin $\tau^\eta(N,k)$ to provide this additional cross-sieve control
\begin{equation}
\label{eqt:general penalty obj}
\hat Q_{N,k}^{\eta}=\hat{\mathcal V}_N^\eta\left(\hat\pi_{N,k}^{\eta}\right)-\left\{\hat R_{N,k}^{\eta}+\tau^\eta(N,k)\right\}.
\end{equation}
In section \ref{sec:penalty construction}, we construct $\hat R_{N,k}^{\eta}$ using holdout validation, and in section \ref{sec:theoretical study of infinite Pi}, we calibrate $\tau^\eta(N,k)$ and establish the statistical guarantee for adaptive selection over the expanding sieve sequence.

The score in Eq.~\eqref{eqt:general penalty obj} provides the criterion for adaptive sieve selection. For each sample size $N$, let $\mathcal K_N\subseteq\mathbb N$ be a nonempty deterministic collection of candidate sieve indices with largest element $k_N^{\max}:=\max\mathcal K_N$. We allow $k_N^{\max}$ to diverge as $N$ increases, so that progressively richer sieve classes become available rather than imposing a fixed upper bound on policy complexity. The resulting policy estimator is \(\hat\pi_{N,\hat k_N}^{\eta}\), where
{\small
\begin{equation}\label{eqt:adaptive sieve selection}
\hat k_N\in\underset{k\in\mathcal K_N}{\arg\max}\;\hat Q_{N,k}^{\eta}
\end{equation}
}\noindent
\subsection{Holdout Correction and Penalized Sieve Selection}\label{sec:penalty construction}
We first construct the data-dependent adjustment $\hat R_{N,k}^{\eta}$ introduced in Eq.~\eqref{eqt:general penalty obj}. Following the standard holdout-validation principle \citep{mbakop2021model}, we partition the observed sample into two disjoint subsamples: a training sample \(\mathcal O^{\mathrm{train}}\) of size $N^{\mathrm{train}}=(1-\ell)N$ and a validation sample \(\mathcal O^{\mathrm{val}}\) of size $N^{\mathrm{val}}=\ell N$, where $0<\ell<1$. Let $\hat W_N^{\mathrm{train}}(\pi,\alpha)$ and $\hat W_N^{\mathrm{val}}(\pi,\alpha)$ denote the subsample analogue of Eq.~\eqref{eq:self-normalized-ipw}, obtained by replacing $P_N$ with $P_N^{\mathrm{train}}$ and $P_N^{\mathrm{val}}$, and define $\hat{\mathcal V}_N^{\eta;\mathrm{train}}(\pi)$ and $\hat{\mathcal V}_N^{\eta;\mathrm{val}}(\pi)$ analogously to Eq.~\eqref{eq:empirical-robust-value}. 

For each $k$, the within-sieve policy is learned only using the training sample $\hat\pi_{N,k}^{\eta;\mathrm{train}}
\in \underset{\pi\in\Pi_k}{\arg\max}\; \hat{\mathcal V}_{N}^{\eta;\mathrm{train}}(\pi)$. Accordingly, in the holdout implementation, the generic empirical value and policy estimator in Eqs. \eqref{eqt:selection decomposition} – \eqref{eqt:adaptive sieve selection} are replaced by their training-sample counterparts. Because the same observations are used both to optimize the policy and to evaluate its training robust value, $\hat{\mathcal V}_{N}^{\eta;\mathrm{train}}
\big(\hat\pi_{N,k}^{\eta;\mathrm{train}}\big)$ may be optimistic relative to its population robust performance. We therefore instantiate the adjustment $\hat R_{N,k}^{\eta}$ as the train--validation gap 
{\small
\begin{align*}
\hat R_{N,k}^{\eta}=\hat{\mathcal V}_{N}^{\eta;\mathrm{train}}\left(\hat\pi_{N,k}^{\eta;\mathrm{train}}\right)-\hat{\mathcal V}_{N}^{\eta;\mathrm{val}}\left(\hat\pi_{N,k}^{\eta;\mathrm{train}}\right).
\end{align*}
}\noindent
Thus, subtracting $\hat R_{N,k}^{\eta}$ from $\hat{\mathcal V}_{N}^{\eta;\mathrm{train}}\left(\hat\pi_{N,k}^{\eta;\mathrm{train}}\right)$ replaces the training-sample evaluation of the learned policy by its held-out validation value.

We then specify the sieve-selection margin $\tau^\eta(N,k)$. In comparing the held-out values, a richer sieve should be preferred only when its improvement in robust performance compensates for the additional complexity. This requirement should become less restrictive as more observations become available. We thus encode this trade-off using
{\small
\begin{equation}
\label{eqt:tau choice}
\tau^\eta(N,k)=C_\eta\sqrt{k/N},
\end{equation}
}\noindent
where $C_\eta>0$ is independent of $N$ and $k$ and controls the strength of the adjustment. Combining this margin with the holdout correction, the score in Eq.~\eqref{eqt:general penalty obj} becomes
{\small
\begin{equation}
\label{eqt:holdout score}
\hat Q_{N,k}^{\eta}=\hat{\mathcal V}_N^{\eta;\mathrm{val}}\left(\hat\pi_{N,k}^{\eta;\mathrm{train}}\right)-C_\eta\sqrt{k/N}.
\end{equation}
}\noindent
The margin therefore requires improvements in held-out robust performance to be weighed against increases in policy complexity, while the strength of this adjustment diminishes as the sample size grows. This construction favors richer sieve classes only when their validation performance provides sufficient evidence to justify the additional flexibility. The next subsection establishes the statistical properties and theoretical guarantees of the proposed selection rule.

\subsection{Statistical Guarantees}\label{sec:theoretical study of infinite Pi}
Building on the holdout adjustment and sieve-selection margin from the preceding subsection, we now establish the statistical properties of the selector. Our analysis examines whether the margin controls fluctuations across the sieve sequence, derives a finite-sample oracle inequality, and characterizes the approximation of the infinite-dimensional robust policy target. Since the empirical objectives depend on an estimated propensity score, we impose the following condition to ensure its accuracy and positivity.
\begin{assumption}\label{ass:est converge}
Let $\hat{f}_0$ be the estimate of \(f_{0}\) which is learned from the training sample of size $N^{\mathrm{train}}$, and define \(\|\hat f_0-f_0\|_{\infty}=\underset{\substack{a\in\mathcal{A}, x\in\mathcal{X}}}{\sup}\;|f_{0}(a|x)-\hat{f}_{0}(a|x)|\), there exists a deterministic rate $\operatorname{Rate}_{f_0}(N^{\mathrm{train}},\delta)$ such that $\mathbb{P}_{0}\left\{\|\hat f_0-f_0\|_\infty>\operatorname{Rate}_{f_0}(N^{\mathrm{train}},\delta)\right\}\le\delta$. For every fixed $\delta$, this rate converges to zero as $N^{\mathrm{train}}\to\infty$. In addition, we assume  $\underset{a\in\mathcal A,\,x\in\mathcal X}{\inf}
\hat f_0(a|x)\ge\underline f$.
\end{assumption}
Practical training incurs optimization errors. Let $\tilde\pi_{N,k}^{\eta;\mathrm{train}}\in\Pi_k$ be the policy returned by the numerical algorithm, which may not attain the exact empirical optimum $\hat\pi_{N,k}^{\eta;\mathrm{train}}$. We bound this suboptimality by \(\hat{\mathcal V}_N^{\eta;\mathrm{train}} \left(\hat\pi_{N,k}^{\eta;\mathrm{train}}\right) - \hat{\mathcal V}_N^{\eta;\mathrm{train}}\left(\tilde\pi_{N,k}^{\eta;\mathrm{train}}\right)\leq\mathcal E_{k,N}^{\mathrm{opt}}\), where $\mathcal E_{k,N}^{\mathrm{opt}}\geq0$ holds a.s. $\forall\;k\in\mathcal K_N$ and is measured using the original empirical objective evaluated at the deterministic policy returned by the training algorithm.
\paragraph{Control across sieve levels.}
To examine whether the sieve-selection margin in Eq.~\eqref{eqt:tau choice} provides simultaneous control over
sampling fluctuations across sieve levels, define the validation empirical-process deviation
{\small
\begin{equation*}
\mathcal A_{k}:=\sup_{\substack{\pi\in\Pi_k\\
\alpha\in[\underline\alpha,\bar\alpha]}}\left|P_N^{\mathrm{val}}\left[\frac{\mathbf 1_{\{A=\pi(X)\}}e^{-Y/\alpha}}{\hat f_0(A|X)}\right]-\mathbb E_{\mathbb P_0}\left[\frac{\mathbf 1_{\{A=\pi(X)\}}e^{-Y/\alpha}}{\hat f_0(A|X)}\middle|\mathcal F^{\mathrm{train}}\right]\right|,\qquad k\in\mathbb N.
\end{equation*}
}\noindent
Here, \(\mathcal F^{\mathrm{train}}\) denotes the \(\sigma\)-field generated by the training samples. For each sieve level \(k\), \(\mathcal{A}_k\) measures the supremum of the validation empirical-process deviation over the policy class \(\Pi_k\) and the admissible range of \(\alpha\). \(\mathbb E[\mathcal{A}_k\mid\mathcal F^{\mathrm{train}}]\) reflects the expected within-sieve complexity, whereas \(\mathcal{A}_k-\mathbb E[\mathcal{A}_k\mid\mathcal F^{\mathrm{train}}]\) captures the remaining random fluctuation of this deviation. The following proposition establishes a summable tail bound for these centered fluctuations across sieve levels.
\begin{proposition}\label{prop:tail effect}
For any $C_\eta>0$, we have \(\sum_{k\in\mathbb N}\mathbb{P}_{0}\left\{\mathcal A_k-\mathbb E[\mathcal A_k\mid\mathcal F^{\mathrm{train}}]\ge C_\eta\sqrt{\frac{k}{N}}\right\}<\infty\).
\end{proposition}
Proposition~\ref{prop:tail effect} justifies the proposed sieve-selection margin. Specifically, since the tail probabilities are summable over \(k\) when the deviation threshold is of order \(\sqrt{k/N}\), the margin \(\tau^\eta(N,k)=C_\eta\sqrt{k/N}\) provides simultaneous control over the entire ordered sieve sequence. The formal proof is provided in Appendix~\ref{sec:Proofs in the main paper}.

\paragraph{Finite-sample oracle guarantee.}
For the finite-sample analysis, we define the following \(\forall\;k\in\mathcal K_N\):
{\small
\begin{equation*}
\begin{aligned}
\mathcal{E}_{k,N}^{\mathrm{Rate}}&=\frac{(12\mathcal{D}_{\eta}+12\bar{\alpha})\operatorname{Rate}_{f_{0}}\big(N^{\mathrm{train}},\delta\big)}{\underline{f}^{2}},\\
\mathcal{E}_{k,N}^{u}&=\begin{cases}
\left(\frac{4\bar{\alpha}+4\sqrt{2}\mathcal{D}_{\eta}}{\sqrt{1-\ell}}\right)\frac{c}{\underline{f}}\sqrt{\frac{V_{k}}{N}}+\left(\frac{4\bar{\alpha}+4\mathcal{D}_{\eta}}{1-\ell}\right)\frac{4\ln\big(\frac{2|\mathcal{K}_{N}|}{\delta}\big)}{N\underline{f}}+\left((8\bar{\alpha}+8\mathcal{D}_{\eta})\sqrt{\mathcal{Q}(1-\ell)}\right)\sqrt{\frac{\ln\big(\frac{2|\mathcal{K}_{N}|}{\delta}\big)}{N}}\quad &\text{if} \; u=\mathrm{train},\\
\left(\frac{2\bar{\alpha}+2\sqrt{2}\mathcal{D}_{\eta}}{\sqrt{\ell}}\right)\frac{c}{\underline{f}}\sqrt{\frac{V_{k}}{N}}+\left(\frac{2\bar{\alpha}+2\mathcal{D}_{\eta}}{\ell}\right)\frac{4\ln\big(\frac{2|\mathcal{K}_{N}|}{\delta}\big)}{N\underline{f}}+\left((4\bar{\alpha}+4\mathcal{D}_{\eta})\sqrt{\mathcal{Q}(\ell)}\right)\sqrt{\frac{\ln\big(\frac{2|\mathcal{K}_{N}|}{\delta}\big)}{N}}\quad &\text{if} \; u=\mathrm{val}.
\end{cases}\\
\mathcal R_N^{\mathrm{sel}}&=\frac{(4\bar{\alpha}+4\mathcal{D}_{\eta})\operatorname{Rate}_{f_{0}}(N^{\mathrm{train}},\delta)}{\underline{f}^{2}}+\frac{(4\bar{\alpha}+4\sqrt{2}\mathcal{D}_{\eta})c}{\underline{f}}\sqrt{\frac{V_{k_{N}^{\mathrm{max}}}}{N\ell}}+O\Bigg(\sqrt{\frac{\ln\big(\frac{4}{\delta}\big)}{N}}\Bigg),
\end{aligned}
\end{equation*}
}\noindent
where $\mathcal{D}_{\eta}:=\underset{\alpha\in[\underline\alpha,\bar\alpha]}{\sup}\alpha e^{M/\alpha}$, $k_N^{\max}:=\max\mathcal K_N$, and $\mathcal{Q}(\ell)=\frac{1}{\ell}\left(\frac{2e}{\underline{f}}+\frac{4e}{\underline{f}^{2}}\right)$ for some constant \(c>0\). Here, the quantity $\mathcal{E}_{k,N}^{\mathrm{Rate}}$ captures the effect of propensity-score estimation, whereas $\mathcal E_{k,N}^{\mathrm{train}}$ and $\mathcal E_{k,N}^{\mathrm{val}}$ measure the finite-sample errors associated with learning and evaluating a policy within $\Pi_k$. The following theorem gives a finite-sample oracle bound for the policy selected by PDRP.
\begin{theorem}\label{thm:holdout result}
Suppose $\delta\in(0,1/7)$ and Assumptions \ref{ass:consistency} - \ref{ass:est converge} hold. Consider any $N$ satisfying \(N\ge\max\left\{N_{\mathrm{C}}(N, \delta),\frac{28}{3\ell\underline{f}^{2}}\ln\left(\frac{4|\mathcal K_N|}{\delta}\right)\right\}\) and \(\operatorname{Rate}_{f_0}(N^{\mathrm{train}},\delta)\le\underline f^2/4\). Then, with probability at least \(1-7\delta\), we have
\begin{align}
\mathcal V^\eta\left(\pi_{\mathrm{DRO}}^{\ast;\eta}\right)-\mathcal V^\eta\left(\tilde\pi_{N,\hat k_N}^{\eta;\mathrm{train}}\right)
\leq\inf_{k\in\mathcal K_N}\left\{\mathcal E_k^\eta+\mathcal E_{k,N}^{\mathrm{Rate}}+\mathcal E_{k,N}^{\mathrm{train}}+\mathcal E_{k,N}^{\mathrm{val}}+\mathcal E_{k,N}^{\mathrm{opt}}+\tau^\eta(N,k)\right\}+\mathcal R_N^{\mathrm{sel}}.
\label{eqt:oracle inequality}
\end{align}
\end{theorem}
The proof is deferred to Appendix \ref{sec:Proofs in the main paper}. The finite-sample oracle upper bound in Eq. \eqref{eqt:oracle inequality} is decomposed into sieve approximation ($\mathcal E_k^\eta$), propensity-score estimation ($\mathcal E_{k,N}^{\mathrm{Rate}}$), statistical estimation ($\mathcal E_{k,N}^{\mathrm{train}}$ and $\mathcal E_{k,N}^{\mathrm{val}}$), numerical optimization ($\mathcal E_{k,N}^{\mathrm{opt}}$), and complexity selection ($\tau^\eta(N,k)$ and $\mathcal R_N^{\mathrm{sel}}$). In particular, the robust approximation error $\mathcal E_k^\eta$ represents the population-level loss from restricting the target policy class to $\Pi_k$, which is not determined by sample size or statistical complexity alone. To further characterize this component of the oracle bound, we examine how policy approximation under the nominal distribution translates into approximation of robust policy value.

\paragraph{Approximation of the robust policy target.}
To characterize the approximation term $\mathcal E_k^\eta$, define $d_k^\eta:=\underset{\pi\in\Pi_k}{\inf}\mathbb P_0\left\{\pi(X)\neq\pi_{\mathrm{DRO}}^{\ast;\eta}(X)\right\}$. Thus, $d_k^\eta$ measures the smallest disagreement probability, under the nominal distribution, between the robust-optimal policy and a policy available in the $k$-th sieve class. Under distributional robustness, however, an adversarial distribution may assign greater probability mass to the disagreement region, increasing its contribution to policy-value differences. To capture this effect, define $\Psi_\eta(p):=\sup\{q\in[0,1]:d_{\mathrm{KL}}(q\Vert p)\le\eta\}$ for $p\in[0,1]$, where $d_{\mathrm{KL}}(q\Vert p)$ denotes the KL divergence between Bernoulli distributions with success probabilities $q$ and $p$. The quantity $\Psi_\eta(p)$ therefore gives the largest probability that an event with nominal probability $p$ can receive under the KL ambiguity set.

\begin{proposition}\label{prop:robust sieve approximation}
For every $k\in\mathbb N$, $0\le\mathcal E_k^\eta\le M\Psi_\eta(d_k^\eta)$.
\end{proposition}
Proposition~\ref{prop:robust sieve approximation} characterizes how distributional robustness affects sieve approximation. In the nominal case, $\Psi_0(d_k^0)=d_k^0$, which yields $\mathcal E_k^0\le Md_k^0$. For $\eta>0$, adversarial reweighting may amplify the approximation loss by increasing the probability mass assigned to the disagreement region. The extent of this amplification, however, depends on the approximation capacity of the sieve. As the nested sieve classes expand, the disagreement probability $d_k^\eta$ is nonincreasing in $k$, and so is the corresponding bound $M\Psi_\eta(d_k^\eta)$. Greater policy flexibility can therefore mitigate the consequences of adversarial reweighting by more closely approximating the robust-optimal policy.

\paragraph{Consistency and convergence rates.}
We now combine Theorem~\ref{thm:holdout result} and Proposition~\ref{prop:robust sieve approximation} to examine the asymptotic performance of PDRP. Since $\Psi_\eta(p)\to0$ as $p\downarrow0$ for fixed $\eta$, Proposition~\ref{prop:robust sieve approximation} implies that $d_k^\eta\to0$ leads to $\mathcal E_k^\eta\to0$. To establish consistency of the selected policy, the sieve must also expand at a rate that allows the statistical and selection errors to vanish, while the propensity-score estimation and numerical optimization errors are appropriately controlled. The following corollary formalizes these conditions.

\begin{corollary}\label{cor:pdrp consistency}
Let $\delta_N\downarrow0$, and suppose that the conditions of Theorem~\ref{thm:holdout result} hold with $\delta=\delta_N$ for all sufficiently large $N$. Suppose that there exists a deterministic sequence $\{k_N\}_{N\ge1}$ with $k_N\in\mathcal K_N$ such that $k_N\to\infty$ and $\mathcal E_{k_N,N}^{\mathrm{opt}}\overset{p}{\longrightarrow}0$. Assume further that $k_N^{\max}/N\to0$, $\operatorname{VC}(\Pi_{k_N^{\max}})/N\to0$, $\log(|\mathcal K_N|/\delta_N)/N\to0$, and $\operatorname{Rate}_{f_0}(N^{\mathrm{train}},\delta_N)\to0$. If, in addition, $d_k^\eta\to0$ as $k\to\infty$, then $\mathcal V^\eta\big(\pi_{\mathrm{DRO}}^{\ast;\eta}\big)-\mathcal V^\eta\big(\tilde\pi_{N,\hat k_N}^{\eta;\mathrm{train}}\big)\overset{p}{\longrightarrow}0$.
\end{corollary}

While Corollary~\ref{cor:pdrp consistency} establishes consistency without prescribing a specific convergence rate, Theorem~\ref{thm:holdout result} also provides a quantitative characterization of the approximation--estimation trade-off. Specifically, for the deterministic comparison sequence $k_N$ in Corollary~\ref{cor:pdrp consistency}, the oracle inequality and the nested structure of the sieve classes yield
{\small
\begin{equation*}
\begin{aligned}
\mathcal V^\eta(\pi_{\mathrm{DRO}}^{\ast;\eta})-\mathcal V^\eta\left(\tilde\pi_{N,\hat k_N}^{\eta;\mathrm{train}}\right)=O_p\Bigg(\mathcal E_{k_N}^{\eta}+\sqrt{\frac{V_{k_N^{\max}}}{N}}+\tau^\eta(N,k_N)+\operatorname{Rate}_{f_0}(N^{\mathrm{train}},\delta_N)+\mathcal E_{k_N,N}^{\mathrm{opt}}+\sqrt{\frac{\log(|\mathcal{K}_{N}|/\delta_N)}{N}}\Bigg).
\end{aligned}
\end{equation*}
}\noindent
Here, $\tau^\eta(N,k_N)=C_\eta\sqrt{k_N/N}$ is the sieve-selection margin, and the within-sieve complexity term is absorbed by the largest-class term since $V_{k_N}\le V_{k_N^{\max}}$. Moreover, Proposition~\ref{prop:robust sieve approximation} bounds the approximation error by $M\Psi_\eta(d_{k_N}^\eta)$. Thus, the overall convergence rate depends jointly on sieve approximation, statistical complexity, propensity-score estimation, and numerical optimization. In particular, the order $\sqrt{V_k/N}$ characterizes only a statistical-error component. An explicit algebraic rate would require additional quantitative assumptions on sieve approximation and complexity growth, whereas Corollary~\ref{cor:pdrp consistency} establishes consistency without imposing such restrictions.

\subsection{Algorithm and Model Implementation}\label{sec:models}
We implement PDRP by estimating the propensity score, optimizing a candidate policy within each sieve class, and comparing the candidates using the penalized holdout score. As an illustration, we use the neural-network sieve in Example~\ref{ex:nn-sieve}, fixing the number of hidden layers and varying the number of neurons \(k\) to construct policy classes of varying complexity. The network then assigns the action with the maximum output probability.

\paragraph{Propensity-score estimation.}
When the treatment assignment probabilities are unknown, we estimate $\hat f_0(a|x)$ by a fitted model (e.g., random forest) based on the training sample only. The fitted model is then held fixed across all sieve levels in both the training and validation objectives. When the assignment probabilities are known, we set $\hat f_0=f_0$. All policy evaluations use the self-normalized moment in Eq.~\eqref{eq:self-normalized-ipw} and the corresponding empirical robust value in Eq.~\eqref{eq:empirical-robust-value}.
\paragraph{Policy class parameterization.}
For each $k\in\mathcal K_N$, every policy in $\Pi_k$ can be represented as $\pi_{\theta_k}$, where $\theta_k\in\Theta_k$ and \(\Theta_k\) is the set containing the network parameters of \(\Pi_k\). Thus, finding \(\pi\) that maximizes in $\Pi_k$ is equivalent to finding \(\theta_{k}\) that maximizes in $\Theta_k$. 
Equivalently, we have \(\underset{\pi\in\Pi_k}{\max}\;\hat{\mathcal{V}}_{N}^{\eta;\mathrm{train}}(\pi)=\underset{\theta_k\in\Theta_k}{\max}\;\underset{\alpha\in[\underline\alpha,\bar\alpha]}{\sup}\left\{-\alpha\log\hat W_N^{\mathrm{train}}(\pi_{\theta_k},\alpha)-\alpha\eta\right\}\).

\paragraph{Alternating optimization.}
For each candidate width, the within-sieve learning problem is
\begin{equation}
\label{eqt:two layer opt target}
\max_{\theta_k\in\Theta_k}\;
\sup_{\alpha\in[\underline\alpha,\bar\alpha]}
\left\{
-\alpha\log
\hat W_N^{\mathrm{train}}(\pi_{\theta_k},\alpha)
-\alpha\eta
\right\}.
\end{equation}
Eq.~\eqref{eqt:two layer opt target} is generally solved numerically, and we employ an alternating optimization procedure to solve it. Specifically, with \(\alpha\) fixed, we update \(\theta_k\) via gradient-based optimization, using a Gumbel--Softmax relaxation to approximate the non-differentiable indicator in \(\hat{W}_N^{\mathrm{train}}\). With \(\theta_k\) fixed, we then update \(\alpha\) to maximize the same objective while keeping the ambiguity radius \(\eta\) fixed. These updates optimize the relaxed training objective, whereas candidate evaluation uses the deterministic policy defined above. Iterations terminate upon meeting a training-based criterion or reaching a prespecified limit. Finally, the optimization error in Theorem~\ref{thm:holdout result} is measured under the original empirical objective at the resulting deterministic policy, thereby capturing suboptimality from both the relaxation and numerical optimization.

\paragraph{Penalized holdout selection.}
After training, each candidate policy is held fixed and evaluated on the validation sample using Eq.~\eqref{eqt:holdout score}. In particular, the validation robust value is computed by optimizing over $\alpha\in[\underline\alpha,\bar\alpha]$ for the fixed policy. We then  apply the selection rule defined above. The returned policy is the training-sample candidate associated with the selected index $\hat k_N$.

We summarize the above procedure in Algorithm~\ref{alg:pdrp}.

\begin{algorithm}[t]
\small
\caption{Holdout-based PDRP with alternating updates}
\label{alg:pdrp}
\begin{algorithmic}[1]
\Require Logged data $\mathcal O=\{\mathcal O_i\}_{i=1}^{N}=\{(X_i,A_i,Y_i)\}_{i=1}^{N}$; candidate indices $\mathcal K_N$; validation fraction $\ell$; ambiguity radius $\eta$; margin $\tau^\eta(N,k)$
\Ensure Learn and selected policy $\tilde{\pi}_{N,\hat{k}_{N}}^{\eta;\mathrm{train}}$

\State Split $\mathcal O$ into training sample \(\mathcal{O}^{\mathrm{train}}\) of size $N^{\mathrm{train}}=(1-\ell)N$ and validation samples \(\mathcal{O}^{\mathrm{val}}\) of size $N^{\mathrm{val}}=\ell N$

\State Set $\hat f_0=f_0$ if known; otherwise estimate $\hat f_0$ using the training sample

\For{$k\in\mathcal K_N$}
    \State Initialize policy parameters $\theta_k^{(0)}\in\Theta_k$ and $\alpha_k^{(0)}\in[\underline\alpha,\bar\alpha]$; set $m\gets0$
    \Repeat
        \State Update \(\theta_k^{(m+1)}\) on the objective of Eq. \eqref{eqt:two layer opt target}, holding \(\alpha_k^{(m)}\) fixed
        \State Update \(\alpha_k^{(m+1)}\) on the objective of Eq. \eqref{eqt:two layer opt target}, holding \(\theta_k^{(m+1)}\) fixed
        \State Set $m\gets m+1$
    \Until{the training-based stopping criterion is met or the
    iteration limit is reached}

    \State Set $\hat\theta_k\gets\theta_k^{(m)}$ and form the
    deterministic candidate
    $\tilde \pi_{N,k}^{\eta;\mathrm{train}}=\pi_{\hat\theta_k}$

    \State Set
        $\hat Q_{N,k}^{\eta}
        \gets
        \hat{\mathcal V}_N^{\eta;\mathrm{val}}
        (\tilde\pi_{N,k}^{\eta;\mathrm{train}})
        -\tau^\eta(N,k)$
\EndFor

\State Select
$\hat{k}_{N}\in\arg\max_{k\in\mathcal K_N}\hat Q_{N,k}^{\eta}$
\State \Return $\tilde \pi_{N,\hat{k}_{N}}^{\eta;\mathrm{train}}$
\end{algorithmic}
\end{algorithm}

\section{Synthetic experiments for policy selection}\label{sec:simulation}
\subsection{Data-Generating Process}\label{sec:simulation-dgp}
Since potential outcomes under unassigned treatments are unobserved in the real-world applications, the true policy values cannot be directly assessed. We therefore design controlled synthetic experiments with known potential outcomes to systematically evaluate the effectiveness of PDRP under varying policy complexity and distribution shifts. Specifically, let
$X=(X_1,X_2,X_3,X_4)^\top$, where $X_j\overset{\mathrm{i.i.d.}}{\sim}\operatorname{Unif}[-1,1]$ for $j=1,\ldots,4$. The first two covariates \(X_1,X_2\) determine the optimal treatment boundary.

We construct the treatment boundary using an analytically specified piecewise-linear function that can be represented by a ReLU neural network. This construction allows us to directly control the structural complexity of the optimal policy without relying on randomly generated or estimated parameters. For an integer complexity parameter $\nu\geq 1$, define
{\small
\begin{equation*}
\begin{aligned}
T_{\nu}(x)=\sum_{j=0}^{\nu-1}\left\{\nu(x-a_j)_{+}-2\nu(x-b_j)_{+}+\nu(x-a_{j+1})_{+}\right\},\;\text{$a_j=-1+\frac{2j}{\nu}$, $b_j=-1+\frac{(2j+1)}{\nu}$, $(z)_+=\max\{z,0\}$.}
\end{aligned}
\end{equation*}
}\noindent
The above equation represents a one-hidden-layer ReLU network with fixed parameters, where $a_j$, $b_j$, and $a_{j+1}$ determine the locations of the breakpoints, while the coefficients $\nu$, $-2\nu$, and $\nu$ produce triangular segments with alternating slopes of $\nu$ and $-\nu$.

\begin{figure}[htbp]
\centering
\includegraphics[trim=5mm 5mm 5mm 12mm, clip, width=\linewidth]{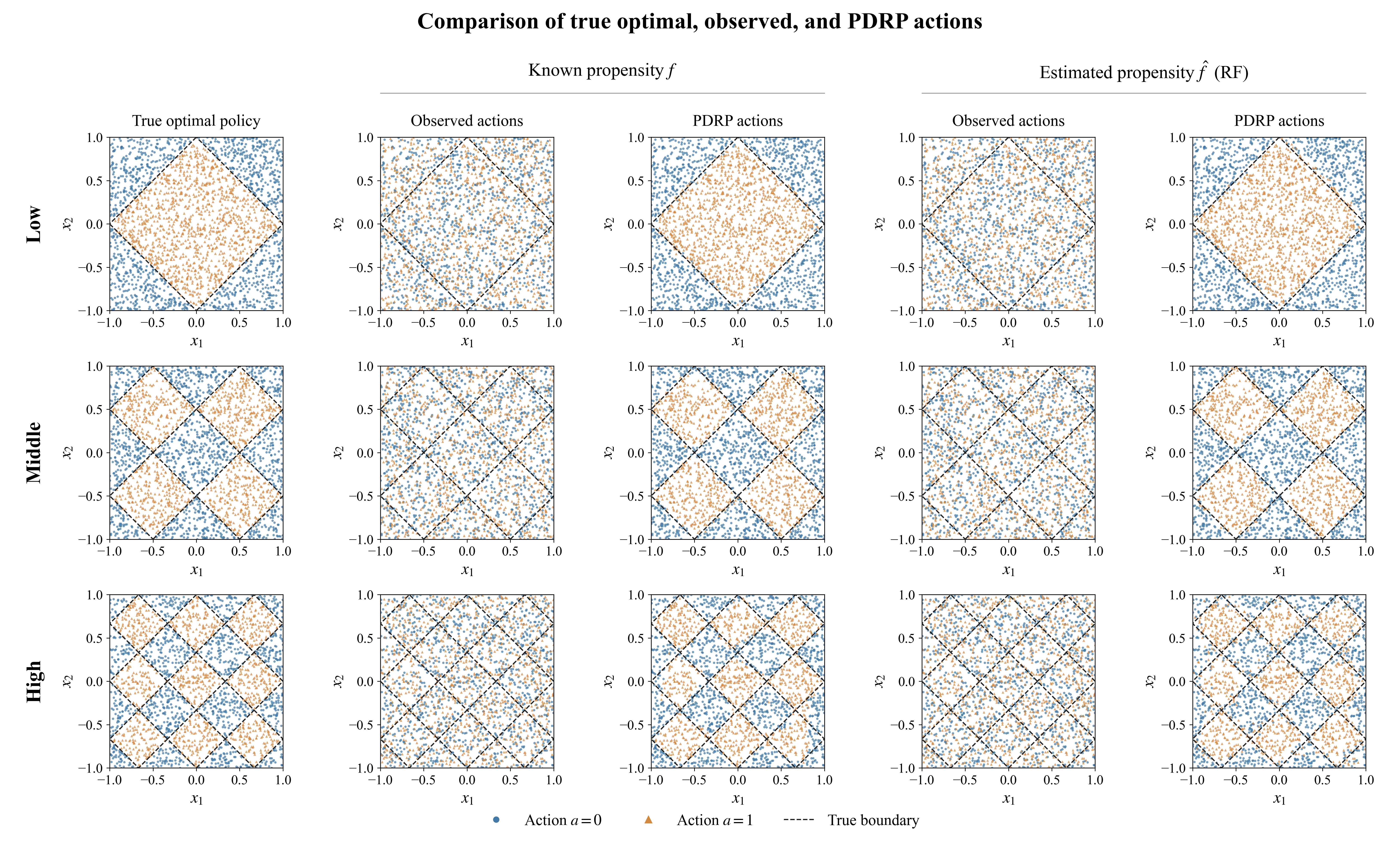}
\caption{True and Learned Decision Regions of Simulation Experiment.\label{fig:decision_regions}}
\end{figure}

Based on this construction, we define the decision score as $h_{\nu}(X)=T_{\nu}(X_1)+T_{\nu}(X_2)-1$, which determines the optimal action $a_{\nu}^*(X)=\mathbf{1}_{\{h_{\nu}(X)\geq0\}}$. We consider $\nu\in\{1,2,3\}$, corresponding to the \emph{Low}, \emph{Moderate}, and \emph{High} complexity settings, respectively. As $\nu$ increases, the function contains more breakpoints, producing increasingly complex treatment boundaries, as illustrated in the first column of Figure~\ref{fig:decision_regions}.
The action space is binary, i.e., $\mathcal A=\{0,1\}$ and the observed treatments are assigned by $A|X\sim\operatorname{Bernoulli}(0.5)$, which are shown in the second and fourth columns of Figure~\ref{fig:decision_regions}.

We generate the potential outcomes according to the decision score. In particular, we define $\Delta_{\nu}(X)=1.5\tanh\{2h_{\nu}(X)\}$, whose sign determines the optimal action and whose magnitude is bounded across all three settings. The potential outcomes are then generated as
\begin{equation*}
\begin{aligned}
Y(0)=\sigma\{-\Delta_{\nu}(X)+\varepsilon\},\;Y(1)=\sigma\{\Delta_{\nu}(X)+\varepsilon\},\text{ where $\varepsilon\sim N(0,0.6^2)$ and $\sigma(z)=(1+e^{-z})^{-1}$.}
\end{aligned}
\end{equation*}
The same noise realization is used for both potential outcomes, and the observed outcome is $Y=AY(1)+(1-A)Y(0)$. Although both potential outcomes are available for evaluating the learned policies in the simulation, the learning procedure only observes $(X,A,Y)$, without access to the underlying decision scores or the unobserved potential outcomes.

For each replication, we generate $N=5{,}000$ observations for policy learning, of which $4{,}500$ are used for training and $500$ for validation. An additional independent test sample of $N^{\mathrm{test}}=2{,}500$ is used
for out-of-sample evaluation. All candidate policies within a replication use the same training, validation, and test samples, allowing paired comparisons across policy-selection procedures. Each simulation setting is repeated over $100$ independent replications.

\subsection{Penalized vs.\ Unpenalized Complexity Selection}\label{sec:simulation-complexity-selection}
We first examine the value of data-driven policy-complexity selection. Candidate policies are neural networks with two layers with width indexed by $k$, where $k\in\mathcal K_N=\{2,4,6,\ldots,128\},$ yielding 64 policy classes of increasing representational capacity. For each replication, every candidate policy is fitted once using the same training sample, and all subsequent selection procedures operate on this common fitted candidate pool.

We compare three types of complexity selection strategies. The first uses pre-specified values of $k$, representing policies whose complexity is fixed before observing the validation data. The second selects $k$ using the standard validation-based complexity tuning \citep{athey2021policy}. The third is the proposed PDRP procedure, which adjusts the validation criterion for policy complexity. Since the three approaches use the same set of fitted candidate policies, their differences only exist in the selection approaches.

We evaluate the selected policies using the robust value on the test sample. For a policy $\pi$, define
{\small
\begin{equation*}
Q_{\mathrm{DRO}}(\pi;\eta_{\mathrm{test}})=\max_{\alpha\in[\underline{\alpha},\bar{\alpha}]}\left\{-\alpha\ln \left[\frac{1}{N^{\mathrm{test}}}\sum_{i=1}^{N^{\mathrm{test}}}\exp\left\{-\frac{Y_i(\pi(X_i))}{\alpha}\right\}\right]-\alpha\eta_{\mathrm{test}}\right\},
\end{equation*}
}\noindent
where $Y_i(\pi(X_i))$ denotes the potential outcome associated with the action prescribed by $\pi$ for test observation $i$, which is available in the simulation design. 
Since the final test value reflects both the quality of the fitted candidate policies and the quality of the complexity-selection step, we further report the selection regret. Let $\hat{\pi}_k$ denote the fitted candidate policy associated with $k\in\mathcal K_{N}$, and let $\hat{\pi}$ denote the policy chosen by a given approach. We define
\begin{equation*}
R_{\mathrm{DRO}}(\hat{\pi})=\max_{k\in\mathcal K_N}Q_{\mathrm{DRO}}(\hat{\pi}_k;\eta_{\mathrm{test}})-Q_{\mathrm{DRO}}(\hat{\pi};\eta_{\mathrm{test}}).
\end{equation*}
This metric isolates the loss attributable to the selected level of policy complexity relative to the best fitted candidate available in the same replication. Hence, a smaller $R_{\mathrm{DRO}}$ indicates more effective
complexity selection, with $R_{\mathrm{DRO}}=0$ corresponding to selection of the best candidate in the fitted pool.

Table~\ref{tab:compact-known} reports the results under known propensity scores, with results under estimated propensity scores provided in the Appendix \ref{sec:estimated-propensity}. PDRP achieves the highest out-of-sample robust value and the lowest selection regret across all three settings, outperforming both fixed-complexity policies and conventional validation-based selection. Moreover, PDRP adaptively selects policy complexity in accordance with the underlying structural complexity, where the median selected width increases from $4$ in the Low setting to $8$ in the Middle setting and $27$ in the High setting. In contrast, validation-based selection yields widths of $24$, $12$, and $81$, respectively, failing to track the increasing structural complexity consistently and generally favoring substantially larger policy classes. This pattern suggests that conventional validation-based selection is more susceptible to selection optimism, whereas PDRP mitigates this tendency by balancing improvements in empirical robust value against policy complexity.

\begin{figure}[htbp]
\centering
\includegraphics[trim=0mm 10mm 0mm 10mm, clip, width=\linewidth]{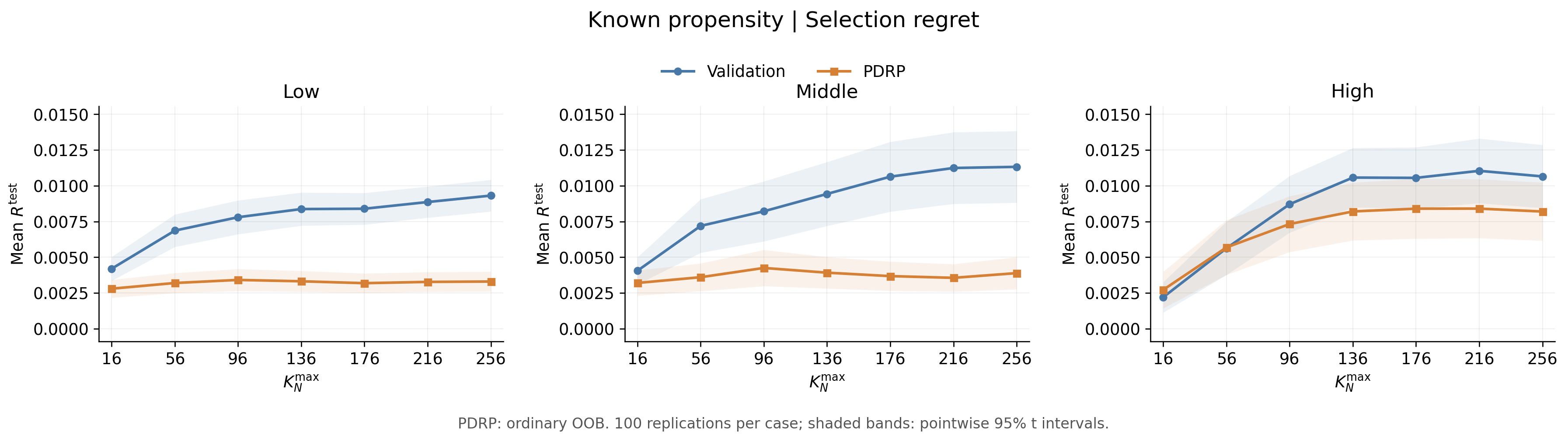}
\caption{Selection regret under expanding candidate sieve classes.\label{fig:sieve-expansion}}
\end{figure}

To further examine whether these advantages persist as the candidate policy space expands, Figure~\ref{fig:sieve-expansion} reports the selection regret as the maximum sieve width $k_N^{\max}$ increases. While expanding the sieve allows increasingly complex policies to be considered, it also increases the risk of selection optimism. Consistent with this trade-off, conventional validation-based selection exhibits increasing regret across all three settings, whereas PDRP maintains relatively stable regret in the Low and Middle settings and exhibits a smaller increase in the High setting. These findings further demonstrate the value of complexity penalization in controlling selection regret as the sequence of finite-complexity sieves expands toward the infinite-dimensional target policy class.

\begin{table*}[htbp]
\centering
\caption{Out-of-sample robust performance and selection regret under alternative policy-complexity strategies.}
\label{tab:compact-known}
\begingroup
\scriptsize
\setlength{\tabcolsep}{3pt}
\renewcommand{\arraystretch}{1.12}
\begin{adjustbox}{max width=\textwidth}
\begin{tabular}{l*{3}{ccc}}
\toprule
& \multicolumn{3}{c}{Low} & \multicolumn{3}{c}{Middle} & \multicolumn{3}{c}{High} \\
\cmidrule(lr){2-4}\cmidrule(lr){5-7}\cmidrule(lr){8-10}
Method & Width & $Q_{\mathrm{DRO}}$ & $R_{\mathrm{DRO}}$ & Width & $Q_{\mathrm{DRO}}$ & $R_{\mathrm{DRO}}$ & Width & $Q_{\mathrm{DRO}}$ & $R_{\mathrm{DRO}}$ \\
\midrule
$k=4$ & 4 & $0.6137 \pm 0.0597^{***}$ & $0.0205 \pm 0.0597^{***}$ & 4 & $0.4737 \pm 0.0579^{***}$ & $0.1516 \pm 0.0570^{***}$ & 4 & $0.3792 \pm 0.0392^{***}$ & $0.2007 \pm 0.0406^{***}$ \\
$k=8$ & 8 & $0.6295 \pm 0.0059^{**}$ & $0.0047 \pm 0.0036^{**}$ & 8 & $0.5986 \pm 0.0411^{***}$ & $0.0267 \pm 0.0398^{***}$ & 8 & $0.4512 \pm 0.0554^{***}$ & $0.1287 \pm 0.0537^{***}$ \\
$k=16$ & 16 & $0.6249 \pm 0.0066^{***}$ & $0.0093 \pm 0.0050^{***}$ & 16 & $0.6116 \pm 0.0080^{***}$ & $0.0137 \pm 0.0075^{***}$ & 16 & $0.4945 \pm 0.0483^{***}$ & $0.0854 \pm 0.0461^{***}$ \\
$k=32$ & 32 & $0.6205 \pm 0.0075^{***}$ & $0.0136 \pm 0.0046^{***}$ & 32 & $0.5992 \pm 0.0074^{***}$ & $0.0261 \pm 0.0089^{***}$ & 32 & $0.5221 \pm 0.0278^{***}$ & $0.0578 \pm 0.0277^{***}$ \\
$k=64$ & 64 & $0.6203 \pm 0.0070^{***}$ & $0.0139 \pm 0.0052^{***}$ & 64 & $0.5947 \pm 0.0086^{***}$ & $0.0307 \pm 0.0083^{***}$ & 64 & $0.5410 \pm 0.0179^{***}$ & $0.0389 \pm 0.0190^{***}$ \\
$k=128$ & 128 & $0.6186 \pm 0.0211^{***}$ & $0.0155 \pm 0.0207^{***}$ & 128 & $0.5938 \pm 0.0222^{***}$ & $0.0315 \pm 0.0232^{***}$ & 128 & $0.5512 \pm 0.0253^{***}$ & $0.0287 \pm 0.0250^{***}$ \\
\midrule
Validation & 24 & $0.6259 \pm 0.0069^{***}$ & $0.0083 \pm 0.0058^{***}$ & 12 & $0.6160 \pm 0.0134^{***}$ & $0.0094 \pm 0.0112^{***}$ & 81 & $0.5690 \pm 0.0182^{***}$ & $0.0109 \pm 0.0109^{***}$ \\
PDRP & 4 & $\boldsymbol{0.6309 \pm 0.0069}$ & $\boldsymbol{0.0033 \pm 0.0037}$ & 8 & $\boldsymbol{0.6214 \pm 0.0092}$ & $\boldsymbol{0.0039 \pm 0.0055}$ & 27 & $\boldsymbol{0.5721 \pm 0.0182}$ & $\boldsymbol{0.0078 \pm 0.0098}$ \\
\bottomrule
\end{tabular}
\end{adjustbox}
\endgroup
\par\smallskip
\begin{minipage}{\textwidth}
\footnotesize
\textit{Notes.} Entries are means $\pm$ std. Bold denotes the best results and stars compare each other method with the bold method using two-sided paired $t$-tests: $^{*}p<0.10$, $^{**}p<0.05$, $^{***}p<0.01$. 
\end{minipage}
\end{table*}

\subsection{Robust vs.\ Non-Robust Policy Learning}\label{sec:robust_nonrobust}

To evaluate robustness under distributional uncertainty, we consider two distribution shifts: covariate shift and concept drift separately. For this experiment, we replace the smooth potential-outcome model in Section \ref{sec:simulation-dgp} with a lower-tail outcome design. The score-preferred action offers a high payoff in non-catastrophic cases but is exposed to a covariate-dependent probability of a catastrophic outcome, whereas the alternative action provides a stable return. 
\begin{itemize}
\item \textit{Covariate Shift.} The conditional distribution of \(Y\) given \(X,A\) remains unchanged, while the marginal distribution of $X$ is perturbed. Starting from a base test dataset, we use exponential tilting to place progressively more probability mass on covariate profiles with greater exposure to the catastrophic outcome. Shift severity is calibrated by the KL divergence from the nominal empirical distribution.
\item \textit{Concept Drift.} The marginal distribution of $X$ remains fixed, while the conditional outcome model changes. We increase the catastrophe probability of the score-preferred action in a heterogeneous, covariate-dependent manner. Drift severity is calibrated by the average conditional Bernoulli KL divergence from the baseline outcome model.
\end{itemize}

We evaluate the robustness of learned policies using the worst-case value under distribution shift. For each perturbed environment \(m \in \{1, \dots, M_{\mathrm{env}}\}\), we simulate \(N^{\mathrm{test}}\) samples \(\{(X^{(m)}_i, Y^{(m)}_i(0), Y^{(m)}_i(1))\}_{i=1}^{N^{\mathrm{test}}}\). Complete specifications of both shifts and the simulation procedure are provided in Appendices \ref{sec:convariate shift} and \ref{sec:concept shift}. Given a learned policy \(\pi\), we define the robustness metric \(Q_{\min}(\pi)\) as its worst-case value across these environments, i.e.,
\begin{equation*}
Q_{\min}(\pi)=\min_{1 \le m \le M_{\mathrm{env}}} \hat{V}_m(\pi),\quad\hat{V}_m(\pi)=\frac{1}{N^{\mathrm{test}}}\sum_{i=1}^{N^{\mathrm{test}}} Y^{(m)}_i\bigl(\pi(X^{(m)}_i)\bigr).
\end{equation*}

We compare a distributionally-robust policy learner with a non-robust benchmark that optimizes the standard empirical objective. In Table \ref{tab:robust_vs_nonrobust_shift}, we report the mean and standard error of the worst-case value $Q_{\min}$ in $M_{\mathrm{env}}=100$ perturbed test environments as the severity of the shift increases.

\begin{table}[htbp]
\caption{Robust vs. non-robust policy learning under covariate-shift and
concept-drift perturbations.}
\label{tab:robust_vs_nonrobust_shift}
\centering
\resizebox{0.9\textwidth}{!}{%
\begin{tabular}{cccccccc}
\toprule
\multicolumn{4}{c}{Covariate shift perturbation}
& \multicolumn{4}{c}{Concept drift perturbation}\\
\cmidrule(lr){1-4}\cmidrule(lr){5-8}
$\lambda_1$ & Robust & Non-Robust & Improvement
& $\lambda_2$ & Robust & Non-Robust & Improvement\\
\midrule
0.0 & $0.8094\pm0.0006$ & $0.8285\pm0.0005$ & $-2.31\%$
& 0.0 & $0.8094\pm0.0006$ & $0.8285\pm0.0005$ & $-2.31\%$\\
2.0 & $0.7499\pm0.0007$ & $0.7491\pm0.0008$ & $0.11\%$
& 2.0 & $0.7739\pm0.0004$ & $0.7760\pm0.0005$ & $-0.27\%$\\
4.0 & $0.6910\pm0.0012$ & $0.6699\pm0.0013$ & $3.16\%$
& 4.0 & $0.7318\pm0.0006$ & $0.7111\pm0.0007$ & $2.91\%$\\
6.0 & $0.6276\pm0.0017$ & $0.5843\pm0.0019$ & $7.41\%$
& 6.0 & $0.6805\pm0.0010$ & $0.6311\pm0.0012$ & $7.82\%$\\
8.0 & $0.5628\pm0.0024$ & $0.4973\pm0.0027$ & $13.17\%$
& 8.0 & $0.6209\pm0.0016$ & $0.5365\pm0.0018$ & $15.74\%$\\
10.0 & $0.5017\pm0.0029$ & $0.4178\pm0.0033$ & $20.10\%$
& 10.0 & $0.5540\pm0.0023$ & $0.4299\pm0.0025$ & $28.87\%$\\
\bottomrule
\end{tabular}%
}
\end{table}

Under covariate shift, the robust and non-robust policies exhibit increasingly different performance as the perturbation becomes more severe. In the absence of distribution shift, the non-robust policy achieves a slightly higher value than the robust policy, reflecting a modest cost of robustness under the nominal environment. As the shift intensifies, both policies experience declining performance, but the non-robust policy deteriorates more rapidly. At the highest severity level, the robust policy achieves a value of $0.5017$, compared with $0.4178$ for the non-robust policy, corresponding to a relative improvement of $20.10\%$. This advantage increases consistently across the positive shift levels, suggesting that the robust objective provides greater protection when the deployment distribution places increasing probability mass on high-risk regions.

A similar pattern emerges under concept drift. Without perturbation, the robust policy again incurs a small nominal performance loss. However, as the conditional outcome mechanism deteriorates, the robust policy becomes increasingly preferable. In particular, the non-robust value falls from $0.8285$ under the nominal environment to $0.4299$ at the highest drift level, whereas the robust value decreases much more gradually. These findings demonstrate that the robust objective can mitigate performance deterioration under the considered KL-calibrated changes in the conditional outcome distribution, even without explicitly learning the post-shift outcome mechanism.

\subsection{Robustness and the Value of Policy Complexity}
\label{sec:robustness-complexity}

The preceding experiments demonstrate the importance of policy-complexity selection and distributional robustness. We further investigate how these two considerations are related. Specifically, we examine whether distributional uncertainty changes the economic value of policy flexibility. Let $\tilde\pi_k^\eta$ and $\tilde\pi_k^0$ denote the policies trained under the robust and nominal objectives, respectively, within policy class $\Pi_k$. 

\begin{figure}[t]
\centering
\begin{subfigure}[t]{0.53\textwidth}
    \centering
    \includegraphics[trim=0mm 10mm 0mm 2mm, clip, width=\linewidth]{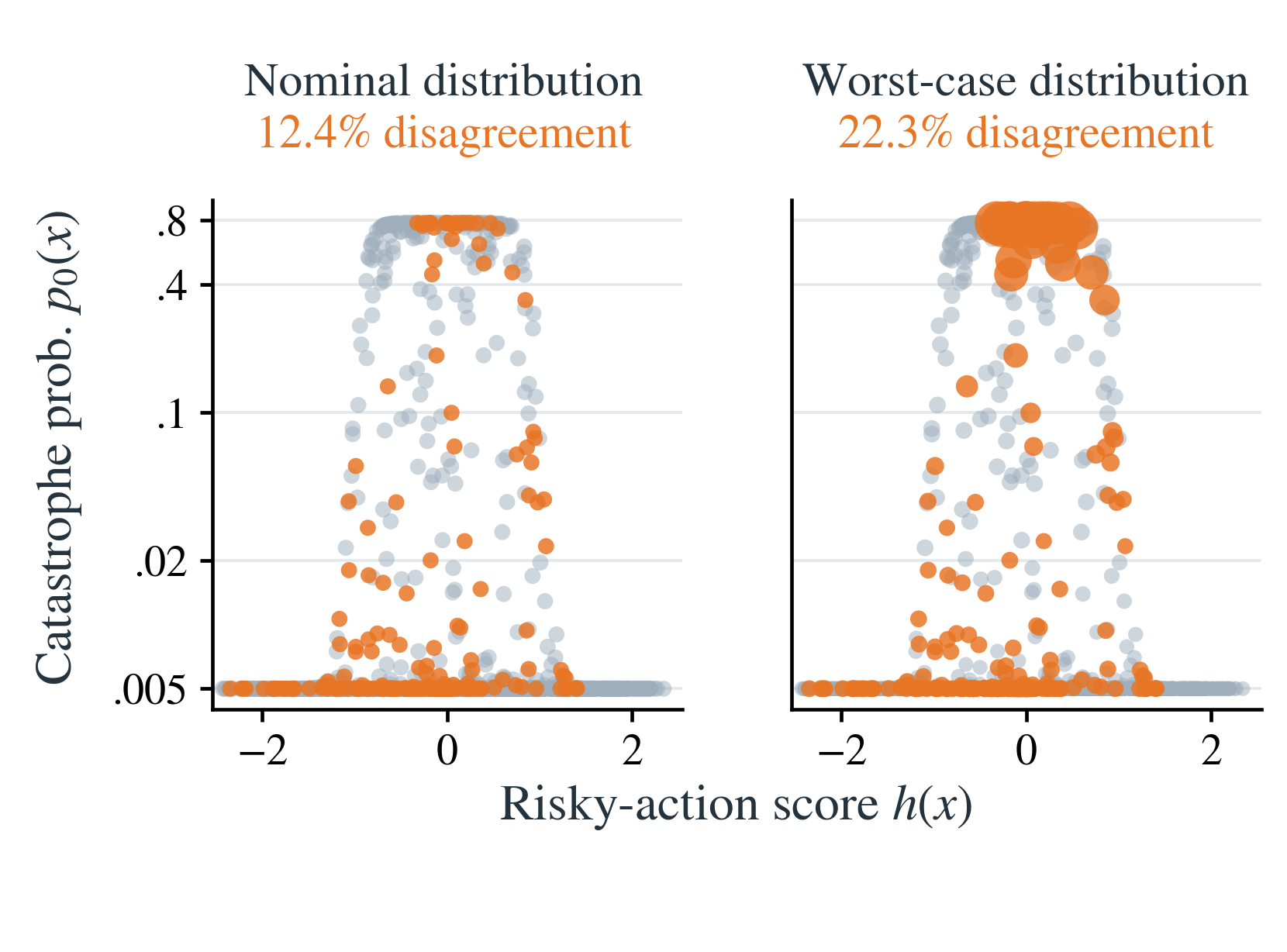}
    \captionsetup{font=normalsize}
    \caption{Adversarial reweighting\label{fig:interaction-a}}
\end{subfigure}
\hfill
\begin{subfigure}[t]{0.22\textwidth}
    \centering
    \includegraphics[trim=0mm 10mm 0mm 2mm, clip, width=\linewidth]{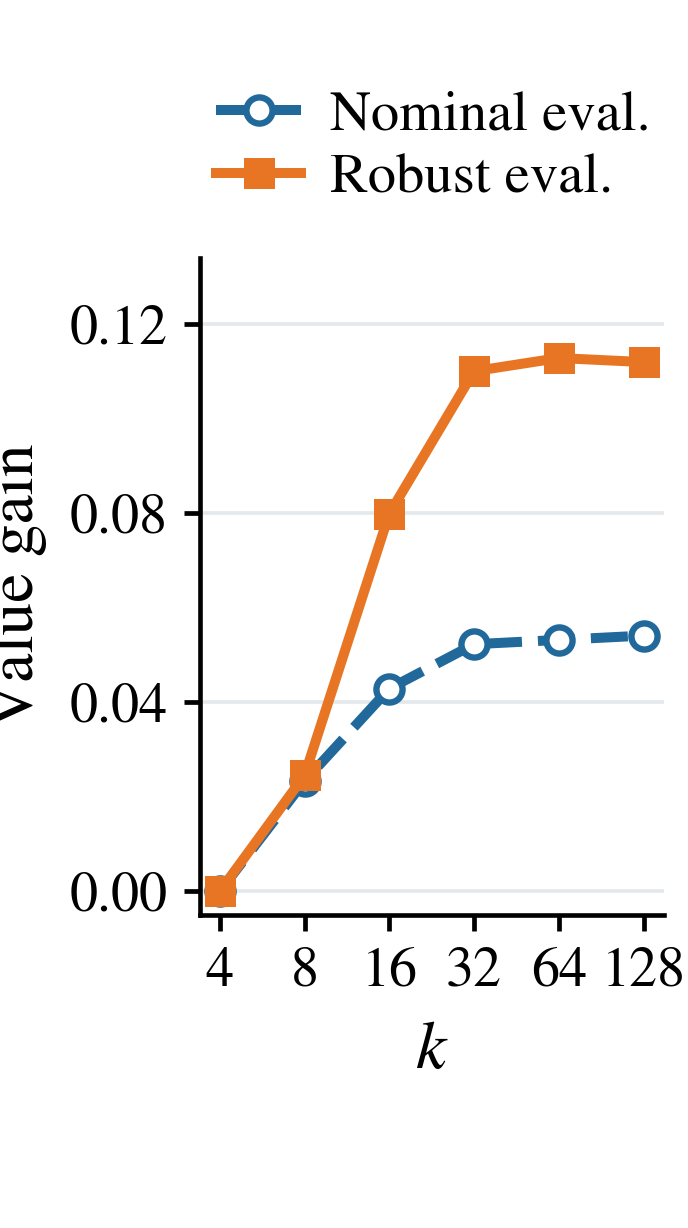}
    \captionsetup{font=normalsize}
    \caption{Policy flexibility\label{fig:interaction-b}}
\end{subfigure}
\hfill
\begin{subfigure}[t]{0.22\textwidth}
    \centering
    \includegraphics[trim=0mm 10mm 0mm 2mm, clip, width=\linewidth]{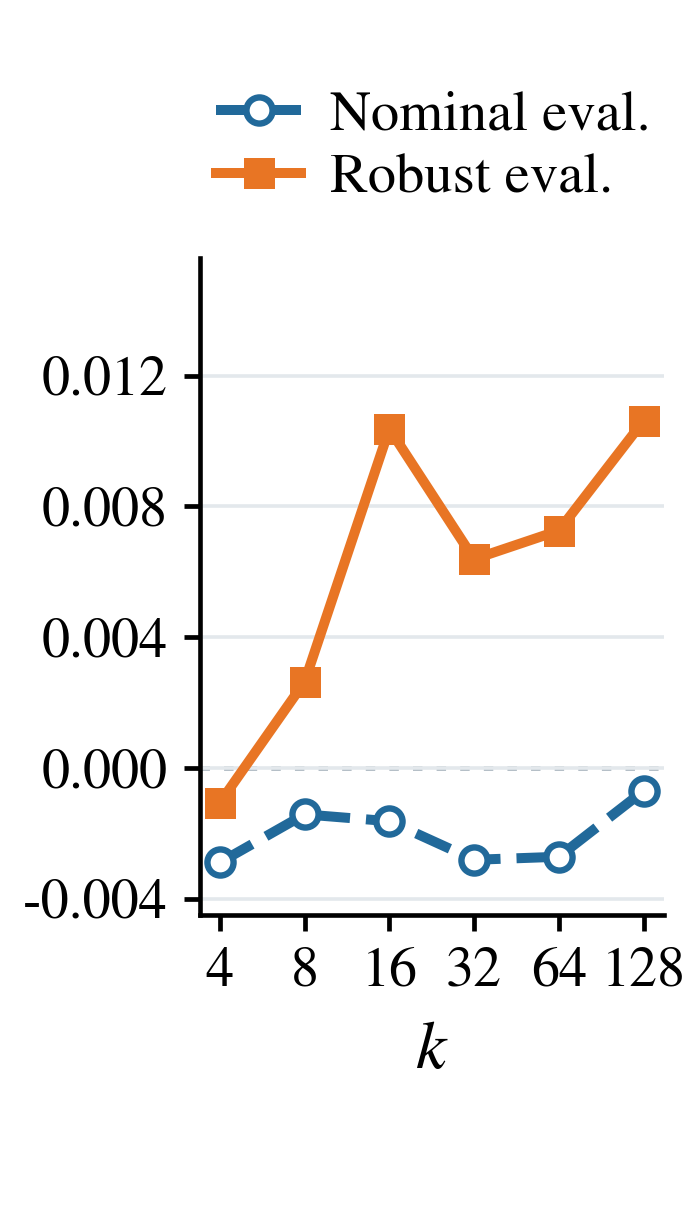}
    \captionsetup{font=normalsize}
    \caption{Robust learning\label{fig:interaction-c}}
\end{subfigure}
\caption{{\color{blue}Distributional robustness and the value of policy complexity.}\label{fig:robust-complexity}}
\end{figure}

We first illustrate how distributional uncertainty affects policy disagreement. Figure~\ref{fig:interaction-a} compares a robust-trained policy $\tilde\pi_k^\eta$ with the robust-optimal policy $\pi_{\mathrm{DRO}}^{*;\eta}$, constructed using the known outcome distributions. The two panels show the same samples under the nominal distribution and the worst-case distribution. Orange and gray points indicate where the two policies disagree and agree, while circle sizes reflect probability weights under each distribution. Although the disagreement points remain unchanged, their total probability increases from 12.4\% to 22.3\% under the worst-case distribution. This illustrates the mechanism behind Proposition~3 where distributional uncertainty can place greater weight on policy disagreements, increasing the economic importance of reducing them. %

We next examine the value of increasing policy complexity while keeping the robust training objective fixed. Figure~\ref{fig:interaction-b} reports the nominal and robust value gains of $\tilde\pi_k^\eta$ relative to $\tilde\pi_4^\eta$, calculated as $\mathcal V_{N}^j(\tilde\pi_k^\eta)-\mathcal V_{N}^j(\tilde\pi_4^\eta)$ for $j\in\{0,\eta\}$ where \(\mathcal V_{N}^j(\tilde\pi_k^\eta)\) is given in Eq. \eqref{eqt:KL dual} in which the expectation is approximated by sample average. Both values generally improve as complexity increases, but the robust gains are substantially larger. This suggests that nominal performance alone may understate the value of policy flexibility, as additional complexity can provide greater improvements in worst-case performance. 

From a second perspective, we fix policy complexity and compare the two training objectives. Figure~\ref{fig:interaction-c} reports $\mathcal V_{N}^j(\tilde\pi_k^\eta)-\mathcal V_{N}^j(\tilde\pi_k^0)$ for $j\in\{0,\eta\}$, measuring the benefit of robust training over nominal training under each evaluation criterion. Robust training generally improves worst-case performance at a small cost in nominal value. Moreover, the robust improvement tends to be larger for more expressive policy classes. This suggests that the benefits of robust learning also depend on the available policy flexibility, as restrictive policy classes may limit the improvements achievable through robust optimization.

\section{Case Study: Robust Credit Allocation}\label{sec:experiment}
\subsection{Empirical Context}
Our empirical study examines consumer credit-limit allocation on a BigTech e-commerce platform. The platform provides ``buy-now-pay-later'' credit services for online purchases and accumulates extensive consumer information from browsing, purchasing, borrowing, and repayment activities. Credit-limit management in BigTech platforms involves periodically adjusting the credit available to existing consumers based on their historical activities and financial characteristics.

These adjustments have direct implications for both platform revenue and credit risk. Increasing a consumer's credit limit may alleviate liquidity constraints and stimulate additional purchases, but it may also encourage borrowing and increase exposure to potential defaults. Conversely, reducing the credit limit may help control credit risk while restricting purchasing opportunities. Thus, the central operational objective is to improve consumer-level profitability by balancing transaction-related gains against potential credit losses.

The effectiveness of these decisions depends on various conditions. For example, consumers with different behavioral and financial characteristics may respond differently to the same credit-limit adjustment. Moreover, policies learned from historical observations may become less effective as consumer characteristics and market conditions evolve, as evidenced by Appendix \ref{sec:Magnitude and frequency.}. These features make credit-limit management a relevant setting for examining whether the proposed approach improves out-of-sample policy performance.

\subsection{Experiment Settings}\label{sec:experiment settings empirical}
We use a proprietary dataset from a leading BigTech platform in China, covering about 70,000 consumers observed during two years. The data include demographic profiles, browsing and purchasing histories, and consumer credit records, offering a comprehensive view of the consumer life cycle on the platform. Details of covariates and corresponding summary statistics are displayed in Appendix \ref{sec:data description}.

To assess the robustness of our findings, we partition the empirical sample along the temporal dimension into seven consecutive quarters. To reflect the operational constraints of BigTech credit management, policy updates follow a structured development and deployment cycle. At the beginning of each update quarter, the platform initiates a policy revision using historical data from the preceding quarter. The subsequent development process, including model training, offline validation, and pre-deployment testing, requires about one quarter before the updated policy can be deployed. Table~\ref{tab:calendar} summarizes this chronology.

\begin{table}[htbp]
\centering
\footnotesize
\setlength{\tabcolsep}{3pt}
\renewcommand{\arraystretch}{1.12}
\caption{Chronological framework for policy learning and evaluation under two kinds of strategies.}
\label{tab:calendar}
\begin{tabular}{lccccc}
\toprule
& & & & \multicolumn{2}{c}{Deployment/Evaluation} \\
\cmidrule(lr){5-6}
Stage & Request Time & Data Required
& Model Development & Train Once & Quarterly Retraining \\
\midrule
Radius search & Start of Q2 & Q1 & Q2 & Q3 & Q3 \\
Initial policy & Start of Q4 & Q3 & Q4 & Q5--Q7 & Q5 \\
First policy update & Start of Q5 & Q4 & Q5 & -- & Q6 \\
Second policy update & Start of Q6 & Q5 & Q6 & -- & Q7 \\
\bottomrule
\end{tabular}
\par\smallskip
\end{table}

The treatment is defined as a five-level adjustment to the current credit limit. Specifically, treatment levels \(0\) and \(1\) correspond to reducing the credit limit by \(10\%\) and \(5\%\), respectively; level \(2\) corresponds to no change; and levels \(3\) and \(4\) correspond to increasing the credit limit by \(5\%\) and \(10\%\), respectively. This specification is consistent with operational credit management, where platforms typically adjust limits in small increments rather than through fully flexible revisions. The outcome variable is the consumer-level profit over the evaluation window, defined as spending-related gains net of realized default losses. This profit-based metric directly reflects the main objective of the platform and captures the fundamental trade-off between stimulating consumption and managing credit risk.

The covariates are constructed as pre-decision summaries from demographic information and aggregated behavioral and financial records. Demographic variables include gender, age, account age, and region characteristics. Behavioral covariates include browsing intensity and composition (e.g., platform/product/shop/brand visits and browsing channels), and purchasing activity (e.g., number of orders, items purchased, and monetary amounts before and after discounts). Credit covariates summarize borrowing, installment usage, repayment behavior, refunds, and interest-rate variables. For detailed statistical descriptions of these variables, please refer to Table \ref{tab:desc_stats_credit} in Appendix \ref{sec:data description}.

Unlike the simulation experiments, where the potential outcomes under all available actions are known, the empirical application only observes the profit associated with each consumer's historically assigned credit-limit adjustment. The counterfactual outcomes under alternative adjustments are unavailable, making it infeasible to directly compute the out-of-sample robust value $Q_{\mathrm{DRO}}$ or the worst-case value $Q_{\min}$ used in the simulations. To evaluate the learned policies using observational data, we adopt the inverse propensity weighting (IPW) estimator \citep{si2023distributionally, swaminathan2015self}. Specifically, given a policy $\pi$ and a test sample $\{(X_i,A_i,Y_i)\}_{i=1}^{N^{\mathrm{test}}}$ collected under the platform's historical assignment mechanism, the estimated policy value is defined as
\begin{equation}
\begin{aligned}\label{eqt:weight for empirical evaluation}
Q_{\mathrm{IPW}}(\pi)=\frac{\sum_{i=1}^{N^{\mathrm{test}}}w_i(\pi)Y_i}{\sum_{i=1}^{N^{\mathrm{test}}}w_i(\pi)},\qquad w_i(\pi)&=\frac{\mathbf{1}_{\{A_i=\pi(X_i)\}}}{\hat f_0(A_i|X_i)}.
\end{aligned}
\end{equation}
The estimator reweighs observed outcomes according to the historical assignment probabilities to estimate the expected profit under the target policy. Finally, we linearly transform consumer profit into the interval $[0,1]$ before policy learning and evaluation such that Assumption \ref{ass:Boundedness} is satisfied.
\noindent

\subsection{Policy Performance}\label{sec:empirical_results}
We compare the proposed method with a set of baselines that vary in both policy-class flexibility and robustness treatment. These baselines include: (i) linear learners without robustness adjustments (e.g., EWM in \cite{kitagawa2018should}); (ii) linear learners with robustness adjustments (e.g., SNIPS in \cite{si2023distributionally}); and (iii) a nonlinear learner that does not explicitly account for distributional uncertainty (e.g., CTPL in \cite{ai2026data}). The results are presented in Table~\ref{tab:empirical_res}.

\begin{table}[htbp]
\centering
\caption{Estimated policy value by deployment quarter.\label{tab:empirical_res}}
\begingroup
\scriptsize
\setlength{\tabcolsep}{2.5pt}
\renewcommand{\arraystretch}{1.12}
\begin{adjustbox}{max width=\linewidth}
\begin{tabular}{@{}lcccc@{\hspace{8pt}}cccc@{}}
\toprule
& \multicolumn{4}{c}{Train once}
& \multicolumn{4}{c}{Quarterly retraining} \\
\cmidrule(lr){2-5}\cmidrule(lr){6-9}
Method & Q5 & Q6 & Q7 & Average & Q5 & Q6 & Q7 & Average \\
\midrule
EWM
& $0.4729 \pm 0.0017$ & $0.4116 \pm 0.0020$
& $0.3338 \pm 0.0049$ & $0.4061 \pm 0.0024$
& $0.4729 \pm 0.0017$ & $0.4130 \pm 0.0058$
& $0.3582 \pm 0.0259$ & $0.4147 \pm 0.0096$ \\
SNIPS
& $0.4750 \pm 0.0008$ & $0.4514 \pm 0.0038$
& $0.4309 \pm 0.0078$ & $0.4525 \pm 0.0041$
& $0.4750 \pm 0.0008$ & $0.4504 \pm 0.0007$
& $0.4296 \pm 0.0007$ & $0.4517 \pm 0.0005$ \\
CTPL
& $0.4762 \pm 0.0011$ & $0.4123 \pm 0.0013$
& $0.3324 \pm 0.0022$ & $0.4070 \pm 0.0013$
& $0.4762 \pm 0.0011$ & $0.4119 \pm 0.0019$
& $0.4139 \pm 0.0451$ & $0.4340 \pm 0.0150$ \\
PDRP
& $0.5054 \pm 0.0009$ & $0.4819 \pm 0.0010$
& $0.4587 \pm 0.0012$ & $0.4820 \pm 0.0009$
& $0.5054 \pm 0.0009$ & $0.4831 \pm 0.0011$
& $0.4612 \pm 0.0010$ & $0.4833 \pm 0.0006$ \\

\bottomrule
\end{tabular}
\end{adjustbox}
\endgroup
\par\smallskip
\begin{minipage}{\linewidth}
\footnotesize
\textit{Notes.} Entries report the mean $\pm$ sample standard deviation of $Q_{\mathrm{IPW}}$ across 100 training seeds.
\end{minipage}
\end{table}

Table~\ref{tab:empirical_res} reveals several important findings. First, PDRP consistently achieves the highest average policy value across all deployment quarters under both training strategies. When policies are trained only once, PDRP attains an average value of $0.4820$, compared with $0.4525$ for SNIPS, the strongest baseline, representing an improvement of $6.54\%$. Under quarterly retraining, the corresponding values are $0.4833$ and $0.4517$, yielding an improvement of $6.99\%$. 

Second, the results reveal substantial deterioration in policy performance when learned policies are deployed without subsequent updates. Under the train-once strategy, all methods experience declining policy values from Q5 to Q7. For example, the value of EWM decreases from $0.4729$ to $0.3338$, representing a reduction of $29.42\%$. Similar declines are observed for SNIPS ($9.29\%$) and CTPL ($30.21\%$), while PDRP also experiences a reduction of $9.24\%$. This systematic deterioration indicates that policies learned from earlier observations may become less effective over successive deployment periods. 

Third, quarterly retraining provides meaningful performance improvements, particularly in later deployment periods. Since both training strategies use the same initial policy, their Q5 values are identical. Differences emerge in Q6 and become more significant in Q7 as newly available feedback is incorporated into policy updating. In particular, the larger improvements in Q7 indicate that incorporating more recent information becomes especially valuable when policies are deployed further from their initial training period. Nevertheless, the continued advantage of robust policy learning under quarterly retraining indicates that periodic updating and distributional robustness serve complementary purposes.

\subsection{Sources of Performance Improvement}\label{sec:empirical-improvement}
To better understand the sources of performance improvement, we examine the contributions of distributional robustness, policy-complexity selection, and periodic policy updating. Specifically, we consider two learning objectives (nominal and robust), three complexity-selection strategies (fixed complexity, standard validation, and penalized selection), and two policy-update schemes (training once and quarterly retraining). To be concrete, the fixed-complexity strategy uses a prespecified network width, the validation strategy selects the width according to classical cross validation approach, and the penalized strategy is the proposed PDRP. Under the train-once scheme, a policy is learned from Q3 feedback and retained for deployment across Q5--Q7. Under quarterly retraining, the policies deployed in Q5, Q6, and Q7 are learned from Q3, Q4, and Q5 feedback, respectively. Both schemes are evaluated over the same deployment periods using the out-of-sample policy value $Q_{\mathrm{IPW}}$.

\begin{table}[tbp]
\centering
\caption{Policy value under alternative update strategies of PDRP.}
\label{tab:policy-updating}
\begingroup
\small
\setlength{\tabcolsep}{5pt}
\renewcommand{\arraystretch}{1.15}
\resizebox{\textwidth}{!}{
\begin{tabular}{lcccccc}
\toprule
& \multicolumn{3}{c}{Train once}
& \multicolumn{3}{c}{Quarterly retraining} \\
\cmidrule(lr){2-4}\cmidrule(lr){5-7}
Objective
& Fixed ($k=32$) & Validation & Penalty
& Fixed ($k=32$) & Validation & Penalty \\
\midrule
Nominal
& $0.4134\pm0.0005$
& $0.4242\pm0.0015$
& $0.4324\pm0.0013$
& $0.4339\pm0.0066$
& $0.4465\pm0.0163$
& $0.4512\pm0.0150$ \\
Robust
& $0.4437\pm0.0015$
& $0.4621\pm0.0010$
& $0.4820\pm0.0009$
& $0.4622\pm0.0009$
& $0.4736\pm0.0006$
& $0.4833\pm0.0006$ \\
\bottomrule
\end{tabular}
}
\par\vspace{3pt}
\endgroup
\begin{minipage}{\linewidth}
\footnotesize
\textit{Notes.} Entries report the mean $\pm$ sample standard deviation of $Q_{\mathrm{IPW}}$ across 100 training seeds.
\end{minipage}
\end{table}

Table~\ref{tab:policy-updating} reveals several important findings. First, distributional robustness consistently improves out-of-sample policy performance under both update schemes and across all three complexity-selection strategies. Under penalized complexity selection, the robust policy achieves a value of 0.4820 compared with 0.4324 for the nominal policy when trained only once, representing a relative improvement of 11.47\%. This advantage persists under quarterly retraining, where the corresponding values are 0.4833 and 0.4512, yielding an improvement of 7.11\%.

Second, penalized complexity selection achieves the highest average policy value under both learning objectives and update schemes. For example, under the robust objective, penalized selection improves policy value from 0.4621 to 0.4820 relative to standard validation when trained once, and from 0.4736 to 0.4833 under quarterly retraining. These results suggest that controlling policy complexity provides additional benefits beyond distributional robustness. 

These findings suggest that distributional robustness and adaptive complexity selection contribute to improved credit-allocation decisions, even when policies are regularly updated. While quarterly retraining allows platforms to incorporate recent consumer information, robust learning offers an additional layer of protection rather than serving as a substitute for  policy updating.

\section{Discussions and Conclusion}\label{sec:conclusion}
This paper develops a penalized distributionally robust procedure for offline policy learning over potentially infinite-dimensional policy classes. By combining robust policy optimization with adaptive complexity selection, the framework addresses both distributional uncertainty and the difficulty of learning flexible policies from finite observational data. We characterize how adversarial reweighting affects policy approximation and establish finite-sample guarantees for the selected policy. Simulation results show that PDRP improves complexity selection and provides stronger protection against distribution shift. The consumer credit application further demonstrates improvements in estimated out-of-sample policy values, with additional analyses showing that distributional robustness and adaptive complexity selection both contribute to policy performance.

Beyond consumer credit allocation, our framework can also be applied to other operational settings. For example, advertising platforms use consumers' browsing histories, purchasing behavior, and other characteristics to determine which advertisements to display. The effectiveness of these decisions may depend on complex interactions among consumer characteristics, while historical data reveal responses only to advertisements actually displayed. In practice, changes in consumer preferences, market conditions, and advertising campaigns may reduce the effectiveness of policies learned from historical data. In this setting, distributional robustness helps protect against unfavorable changes, while adaptive complexity selection allows the platform to capture valuable consumer differences without introducing excessive estimation uncertainty. Similar challenges arise in personalized promotions, dynamic pricing, and healthcare treatment allocation.

Several directions merit further investigation. One natural extension is to move beyond the static offline setting considered here and develop a fully dynamic or online framework in which policies are updated sequentially as new data arrive. Second, alternative ambiguity sets based on other statistical divergences—such as the Cressie–Read divergence or the Wasserstein distance—could be explored. A third direction is to relax the unconfoundedness assumption by extending PDRP to account for unobserved confounding, as investigated by \cite{kallus2021minimax}.

\bibliographystyle{informs2014} %
\bibliography{sample} %

\clearpage
\begin{APPENDICES}
\section{Notations}\label{sec:notations_full}

\begin{table}[!htbp]
\centering
\caption{Summary of principal mathematical notation.\label{tab:notations}}
{\scriptsize
\setlength{\tabcolsep}{3pt}
\begin{tabular}{@{}
    >{\raggedright\arraybackslash}p{.20\linewidth}
    >{\raggedright\arraybackslash}p{.26\linewidth}
    >{\raggedright\arraybackslash}p{.20\linewidth}
    >{\raggedright\arraybackslash}p{.26\linewidth}
    @{}}
\toprule
\textbf{Notation} & \textbf{Definition}
& \textbf{Notation} & \textbf{Definition} \\
\midrule

\multicolumn{4}{@{}l}{\textit{Problem setup and robust policy objective}} \\
$\mathcal X,\mathcal A,\mathcal Y$
& Covariate/action/outcome spaces
& $d,\ r$
& Dimension; action count \\

$X,\ A,\ Y(a),\ Y$
& Covariates, action, outcomes
& $\mathcal O_i=(X_i,A_i,Y_i)$
& Observation $i$ \\

$\mathbb P_0,\ \mathbb P$
& Nominal and candidate laws
& $\mathbf Y=\{Y(a)\}_{a\in\mathcal A}$
& Potential-outcome vector \\

$\mathbb P^X,\ \mathbb P^{\mathbf Y,X}$
& Covariate and joint laws
& $\mathbb P^{\mathbf Y\mid X}$
& Conditional outcome law \\

$f_0(a|x),\ \hat f_0(a|x)$
& True and estimated propensities
& $\underline f,\ M$
& Propensity and outcome bounds \\

$\pi,\ \Pi$
& Policy and policy class
& $\mathcal U_{\mathbb P_0}(\eta)$
& KL ambiguity set \\

$D_{\mathrm{KL}}(\mathbb P\|\mathbb P_0),\ \eta$
& KL divergence and radius
& $\mathcal V^\eta(\pi),\ \pi_{\mathrm{DRO}}^{\ast;\eta}$
& Robust value and optimal policy \\

$\alpha,\ \alpha^\ast(\pi)$
& Dual variable and optimizer
& $\underline\alpha,\ \bar\alpha$
& Dual-optimizer bounds \\

\midrule
\multicolumn{4}{@{}l}{\textit{Sieve-based robust policy learning}} \\
$\{\Pi_k\},\ \mathcal H_k$
& Policy sieves and graph classes
& $V_k$
& Graph-class VC dimension \\

$\pi_k^{\ast,\eta},\ \hat\pi_{N,k}^\eta$
& Pop./empirical sieve policies
& $P_N$
& Empirical average \\

$\hat W_N(\pi,\alpha),\ \hat{\mathcal V}_N^\eta(\pi)$
& IPW moment; robust value
& $\mathcal E_k^\eta,\ \mathcal S_{N,k}^\eta$
& Sieve/estimation errors \\

$\tilde R_{N,k}^\eta,\ \hat R_{N,k}^\eta$
& Ideal gap and holdout correction
& $\tau^\eta(N,k),\ \hat Q_{N,k}^\eta$
& Selection margin and criterion \\

$\mathcal K_N,\ k_N^{\max},\ \hat k_N$
& Candidate indices; max; choice
& $\ell,\ \mathcal O^{\mathrm{train}},\ \mathcal O^{\mathrm{val}}$
& Validation share; samples \\

$N^{\mathrm{train}},\ N^{\mathrm{val}}$
& Train/validation sizes
& $P_N^{\mathrm{train}},\ P_N^{\mathrm{val}}$
& Subsample averages \\

$\hat W_N^{\mathrm{train}},\ \hat W_N^{\mathrm{val}}$
& Subsample IPW moments
& $\hat{\mathcal V}_N^{\eta;\mathrm{train}}$, $\hat{\mathcal V}_N^{\eta;\mathrm{val}}$
& Train/validation robust values \\

$\hat\pi_{N,k}^{\eta;\mathrm{train}}$, $\tilde\pi_{N,k}^{\eta;\mathrm{train}}$
& Exact and computed policies
& $\tilde\pi_{N,\hat k_N}^{\eta;\mathrm{train}}$
& Final selected policy \\

$\mathcal F^{\mathrm{train}},\ \mathcal A_k$
& Training field; validation gap
& $\operatorname{Rate}_{f_0}$
& Propensity estimation rate \\

$\mathcal D_\eta$
& Exponential dual bound
& $\mathcal E_{k,N}^{\mathrm{Rate}}$
& Propensity estimation error \\

$\mathcal E_{k,N}^u,\ \mathcal E_{k,N}^{\mathrm{opt}}$
& Statistical/optimization errors
& $\mathcal R_N^{\mathrm{sel}},\ \mathcal Q(\ell)$
& Selection remainder; split term \\

$\delta,\ \delta_N$
& Failure probabilities
& $d_k^\eta$
& Minimum nominal disagreement \\

$\Psi_\eta(p),\ d_{\mathrm{KL}}(q\|p)$
& Robust event bound; KL
& $C_\eta$
& Margin coefficient \\

\midrule
\multicolumn{4}{@{}l}{\textit{Neural-network policy classes and numerical optimization}} \\
$\mathcal F_L,\ L$
& ReLU class; layer count
& $\Theta_k,\ \theta_k,\ \pi_{\theta_k}$
& Parameter set, vector, policy \\

$T_k$
& Number of network parameters
& $\theta_k^{(m)},\ \alpha_k^{(m)}$
& Policy and dual iterates \\

$\hat\theta_k$
& Optimized network parameters
& $m$
& Iteration index \\

\midrule
\multicolumn{4}{@{}l}{\textit{Simulation design and policy-complexity evaluation}} \\
$\nu,\ T_\nu(x)$
& Rule complexity; score
& $a_j,\ b_j$
& ReLU breakpoints \\

$(z)_+$
& Positive-part function
& $h_\nu(X),\ a_\nu^\ast(X)$
& Score and optimal action \\

$\Delta_\nu(X)$
& Treatment-effect score
& $\sigma(z)$
& Logistic function \\

$N,\ N^{\mathrm{test}}$
& Learning/test sample sizes
& $\eta_{\mathrm{test}}$
& Test KL radius \\

$Q_{\mathrm{DRO}}(\pi;\eta_{\mathrm{test}})$
& Test-sample robust value
& $\hat\pi_k,\ \hat\pi$
& Candidate/selected policies \\

$R_{\mathrm{DRO}}(\hat\pi)$
& Robust selection regret
& $\lambda_1,\ \lambda_2$
& Shift severity parameters \\

$M_{\mathrm{env}}$
& Shifted-environment count
& $Q_{\min}(\pi),\ \hat V_m(\pi)$
& Worst/per-environment values \\

$\tilde\pi_k^\eta,\ \tilde\pi_k^0$
& Robust and nominal policies
& $\mathcal V_N^\eta,\ \mathcal V_N^0$
& Empirical robust/nominal values \\

\midrule
\multicolumn{4}{@{}l}{\textit{Distribution-shift simulation specifications}} \\
$\rho(x),\ c_\rho,\ b_\rho$
& Risk exposure; parameters
& $p_0(x),\ p_{\min},\ \Delta_p$
& Catastrophe risk; parameters \\

$U,\ Z$
& Uniform/transformed noise
& $\delta_L,\ \delta_H$
& Outcome magnitudes \\

$r_H,\ r_S,\ \sigma$
& Payoff levels and noise scale
& $\tilde u_m,\ u_m$
& Raw/unit shift directions \\

$\gamma_{\mathrm{cov}},\ s_m(x)$
& Tilt heterogeneity; score
& $\beta,\ \beta_{m,\lambda_1}$
& Tilt; calibrated tilt \\

$q_{i,m}(\beta;N^{\mathrm{test}})$
& Test-sampling probability
& $\mathbf p\{N^{\mathrm{test}}\}$
& Uniform sampling weights \\

$\mathbf q_m\{\beta;N^{\mathrm{test}}\}$
& Tilted sampling weights
& $\eta_{\mathrm{cov}}(\lambda_1)$
& Covariate-shift KL target \\

$\tilde v_m,\ v_m$
& Raw/unit drift directions
& $\phi(x)$
& Concept-drift features \\

$\gamma_h,\ B_h,\ h_m(x)$
& Drift strength; bound; score
& $\operatorname{clip}(z,l,u)$
& Clipping operator \\

$p_{m,\lambda_2}(x),\ b_{m,\lambda_2}$
& Drift risk and intensity
& $\eta_{\mathrm{drift}}(\lambda_2)$
& Conditional KL target \\

$\kappa_{\mathrm{drift}}$
& Drift-KL growth rate
& & \\

\midrule
\multicolumn{4}{@{}l}{\textit{Empirical application and additional diagnostics}} \\
$Q_{\mathrm{IPW}}(\pi)$, $Q_{\mathrm{IPW}}^{(b)}(\pi)$
& IPW and its bootstrap values,
& $W_1$
& Wasserstein-1 distance \\

$Q_{\mathrm{DR}}(\pi)$
& DR values
& $J$
& Diagnostic covariate count \\

$\hat F_{j,t},\ D_{t,s}$
& Monthly distributions; gaps
& $\mathrm{AUC}$
& Area under ROC curve \\

$\bar X_t,\ \Delta_t,\ S_t$
& Monthly means; shifts
& $\mathrm{ESS}_{q,a}$
& Action-quarter ESS \\

$w_i(\pi),\ w_{it,a}$
& Policy/action IPW weights
& $\mathcal I^{(b)},\ b$
& Bootstrap sample; index \\

$q$
& Evaluation-quarter index
& $s,\ \mathrm B$
& Training seed and benchmark \\

$\widehat\Delta^{(b)}$
& Paired value difference
& \\

\bottomrule
\end{tabular}
}
\end{table}

\section{Interpretation of Assumptions}\label{sec:assumptions in the main paper}
This section provides additional explanations of the assumptions underlying the proposed framework. 

\paragraph{Assumption \ref{ass:consistency} (Consistency).}
Consistency requires the observed outcome to coincide with the potential outcome under the treatment actually received. This condition connects observed data with the potential-outcome framework and is fundamental to counterfactual policy evaluation \citep{2764565, hernan_causal_2025}. In our application, treatments correspond to five explicitly defined credit-limit adjustments, and the observed outcome measures the realized consumer profit following the assigned adjustment. This well-defined treatment structure provides a natural basis for the consistency assumption.

\paragraph{Assumption \ref{ass:unconfoundedness} (Unconfoundedness).}
Unconfoundedness requires historical treatment assignments to be independent of potential outcomes conditional on observed covariates. Together with consistency and positivity, it justifies the identification of counterfactual policy values through IPW, as commonly assumed in observational policy learning \citep{athey2021policy, Leung_Huang_Li_Wu_2025}. In our application, the dataset contains rich pre-decision information, including consumer demographics, browsing and purchasing activities, credit usage, and repayment histories. These variables capture important factors governing both historical credit-limit decisions and subsequent profitability, providing institutional support for conditional unconfoundedness.

\paragraph{Assumption \ref{ass:positivity} (Positivity).}
Positivity requires each treatment to have a conditional assignment probability bounded away from zero. This ensures the identification of alternative policy values and controls the magnitude of inverse propensity weights in the finite-sample analysis \citep{2764565, hernan_causal_2025}. In our application, the platform implements five credit-limit adjustment levels, all of which are observed across the evaluation periods. The estimated propensity distributions also exhibit meaningful treatment overlap, as documented in Appendix \ref{sec:train_detail}, supporting the use of propensity-based policy evaluation.

\paragraph{Assumption \ref{ass:Boundedness} (Boundedness).}
Boundedness requires potential outcomes to lie within $[0,M]$. It ensures that the exponential terms in the KL dual objective are well controlled and supports the concentration inequalities underlying our finite-sample guarantees. Bounded rewards are not restrictive from a practical standpoint. It is indeed standard in the existing literature \citep{kallus2022doubly,zhou2023offline,si2023distributionally}. For example, in our application, consumer profit is transformed to the bounded interval $[0,1]$ before policy learning and evaluation. As a common positive affine transformation, this rescaling preserves the relative ranking of policies under both nominal and KL-robust objectives and therefore does not change the population-optimal policy.

\paragraph{Assumption \ref{ass:regularity condition} (Non-atomicity).}
Non-atomicity excludes point masses in the conditional potential-outcome distributions. Together with boundedness, it ensures that the KL dual optimizer is strictly positive for each policy, as established in Proposition \ref{prop:dual proposition}. Related regularity conditions appear in \cite{kallus2022doubly}, whose Assumption 2.1 also imposes a positive density lower bound for continuous conditional rewards. In our application, consumer profit reflects heterogeneous transaction amounts, installment charges, and credit losses, naturally motivating a continuous-outcome representation. This provides an economically meaningful setting for the adopted regularity condition.

\paragraph{Assumption \ref{ass:uniform lower bounded assumptions} (Uniform lower bound on the dual optimizer).}
This assumption requires the optimal KL dual parameter to be uniformly bounded away from zero across the policy class, allowing the dual optimization to be restricted to a common compact interval. It facilitates uniform convergence and finite-sample analysis over the sieve classes. Importantly, an equivalent condition is explicitly imposed in Assumption 2.3 of \cite{kallus2022doubly}. In our application, the bounded profit scale, fixed ambiguity radius, and nondegenerate variation in policy outcomes motivate a common interior range for the dual parameter, consistent with this established theoretical treatment.

\paragraph{Assumption \ref{ass:est converge} (Propensity-score estimation).}

Assumption~\ref{ass:est converge} requires the estimated propensity scores to converge uniformly to their true counterparts at a specified rate. This condition controls the additional estimation error introduced by replacing the true propensity scores with estimated values in the IPW objective. It is a theoretical condition on propensity-score estimation and does not prescribe the finite-sample stabilization procedure used in the empirical implementation. The use of estimated propensity scores is well established in offline policy learning \citep{athey2021policy, zhou2023offline}. In our application, the availability of extensive consumer-level historical records and a large observational sample supports the use of flexible propensity models to characterize the platform’s historical treatment-assignment mechanism.

\section{Proofs}
\label{sec:Proofs in the main paper}
Complete proofs for all main and subsidiary results are available on GitHub \url{https://github.com/lyjsilence/Robust-credit-allocation}.

\section{Details of Simulation Experiment} \label{sec: detail of simulation}

\subsection{Results with Estimated Propensity Scores}\label{sec:estimated-propensity}
In the main text, we conduct the simulation experiments using the true propensity scores, which are known under the specified DGP. To examine the performance of our method when the propensity scores are unknown, we estimate them using a random forest model fitted on the training data and repeat the experiments under the same settings.

Table~\ref{tab:compact-rf} reports the results under estimated propensity scores. Consistent with the findings under known propensity scores, PDRP achieves the highest out-of-sample robust value and the lowest selection regret across all three complexity settings, outperforming both fixed-complexity policies and conventional validation-based selection. Moreover, the results remain close to those obtained with known propensity scores, suggesting that the proposed method maintains its effectiveness when treatment assignment probabilities must be estimated from data.
\begin{table*}[htbp]
\centering
\caption{Out-of-sample robust performance and selection regret under estimated propensity scores.}
\label{tab:compact-rf}
\scriptsize
\setlength{\tabcolsep}{3pt}
\renewcommand{\arraystretch}{1.12}
\begin{adjustbox}{max width=\textwidth}
\begin{tabular}{l*{3}{ccc}}
\toprule
& \multicolumn{3}{c}{Low} & \multicolumn{3}{c}{Middle} & \multicolumn{3}{c}{High} \\
\cmidrule(lr){2-4}\cmidrule(lr){5-7}\cmidrule(lr){8-10}
Method & Width & $Q_{\mathrm{DRO}}^{\mathrm{test}}$ & $R^{\mathrm{test}}$ & Width & $Q_{\mathrm{DRO}}^{\mathrm{test}}$ & $R^{\mathrm{test}}$ & Width & $Q_{\mathrm{DRO}}^{\mathrm{test}}$ & $R^{\mathrm{test}}$ \\
\midrule
$k=4$ & 4 & $0.6089 \pm 0.0631^{***}$ & $0.0252 \pm 0.0631^{***}$ & 4 & $0.4721 \pm 0.0568^{***}$ & $0.1535 \pm 0.0567^{***}$ & 4 & $0.3789 \pm 0.0426^{***}$ & $0.2000 \pm 0.0456^{***}$ \\
$k=8$ & 8 & $0.6297 \pm 0.0064$ & $0.0045 \pm 0.0035$ & 8 & $0.6104 \pm 0.0324^{***}$ & $0.0152 \pm 0.0310^{***}$ & 8 & $0.4514 \pm 0.0562^{***}$ & $0.1275 \pm 0.0546^{***}$ \\
$k=16$ & 16 & $0.6250 \pm 0.0067^{***}$ & $0.0091 \pm 0.0053^{***}$ & 16 & $0.6122 \pm 0.0100^{***}$ & $0.0134 \pm 0.0089^{***}$ & 16 & $0.4911 \pm 0.0387^{***}$ & $0.0879 \pm 0.0379^{***}$ \\
$k=32$ & 32 & $0.6215 \pm 0.0070^{***}$ & $0.0127 \pm 0.0043^{***}$ & 32 & $0.5996 \pm 0.0073^{***}$ & $0.0260 \pm 0.0075^{***}$ & 32 & $0.5239 \pm 0.0302^{***}$ & $0.0550 \pm 0.0313^{***}$ \\
$k=64$ & 64 & $0.6201 \pm 0.0072^{***}$ & $0.0140 \pm 0.0050^{***}$ & 64 & $0.5952 \pm 0.0087^{***}$ & $0.0304 \pm 0.0078^{***}$ & 64 & $0.5395 \pm 0.0178^{***}$ & $0.0395 \pm 0.0195^{***}$ \\
$k=128$ & 128 & $0.6214 \pm 0.0063^{***}$ & $0.0127 \pm 0.0051^{***}$ & 128 & $0.5937 \pm 0.0205^{***}$ & $0.0319 \pm 0.0205^{***}$ & 128 & $0.5539 \pm 0.0150^{***}$ & $0.0250 \pm 0.0185^{***}$ \\
\midrule
Validation & 22 & $0.6250 \pm 0.0079^{***}$ & $0.0092 \pm 0.0058^{***}$ & 10 & $0.6172 \pm 0.0120^{***}$ & $0.0084 \pm 0.0100^{***}$ & 73 & $0.5684 \pm 0.0185^{*}$ & $0.0105 \pm 0.0106^{*}$ \\
PDRP & 4 & $\boldsymbol{0.6300 \pm 0.0067}$ & $\boldsymbol{0.0041 \pm 0.0047}$ & 8 & $\boldsymbol{0.6218 \pm 0.0077}$ & $\boldsymbol{0.0038 \pm 0.0055}$ & 33 & $\boldsymbol{0.5703 \pm 0.0180}$ & $\boldsymbol{0.0086 \pm 0.0101}$ \\
\bottomrule
\end{tabular}
\end{adjustbox}
\par\smallskip
\begin{minipage}{\textwidth}
\footnotesize
\textit{Notes.} Entries are means $\pm$ std. Bold denotes the best results and stars compare each other method with the bold method using two-sided paired $t$-tests: $^{*}p<0.10$, $^{**}p<0.05$, $^{***}p<0.01$. 
\end{minipage}
\end{table*}

\subsection{Generation of the Covariate Shift}\label{sec:convariate shift}
We retain the baseline experimental setting but replace the potential-outcome function with a lower-tail design. The score-preferred action $a_\nu^*(x)$ defined in Section 4.1 is associated with a risky payoff, while the alternative action provides a stable payoff. The catastrophe probability is specified as $\rho(x)=\sigma\!\left(c_\rho[\sin(2\pi x_1)\sin(2\pi x_2)-b_\rho]\right)$, \(x=[x_{1},x_{2}]^{\top}\), $p_0(x)=p_{\min}+\Delta_p\rho(x)$, where $\rho(x)$ measures risk exposure, $c_\rho$ and $b_\rho$ control its steepness and threshold, and $p_{\min}$ and $\Delta_p$ determine the baseline catastrophe probability and its variation across covariates.

Let $U\sim\mathrm{Unif}(0,1)$ and $Z=\sigma(\varepsilon)$, where $\varepsilon\sim N(0,\sigma^2)$, independently of each other and $X$. For $a\in\{0,1\}$, the potential outcomes are generated as
\begin{equation}\label{eqt:covariate shift DGP}
Y(a)=\begin{cases}
\delta_L Z, & a=a_\nu^*(X),\ U<p_0(X),\\
r_H+\delta_H Z, & a=a_\nu^*(X),\ U\geq p_0(X),\\
r_S+\delta_H Z, & a\neq a_\nu^*(X),
\end{cases}
\end{equation}
where $\delta_L$ controls the magnitude of catastrophic outcomes, $r_H$ and $r_S$ determine the high-payoff and stable-payoff levels, and $\delta_H$ and $\sigma$ govern outcome variability. The same $Z$ is used for both potential outcomes.

To generate covariate shift, we construct $M$ perturbed test environments by exponentially tilting the nominal test distribution toward high-exposure profiles. For each environment $m$, independently draw $\tilde u_m\sim N(0,\mathbf I_2)$ and set $u_m=\tilde u_m/\|\tilde u_m\|_2$.
Define $s_m(x)=\rho(x)\exp\{\gamma_{\mathrm{cov}}u_m^{\top}x\}$, 
where $\gamma_{\mathrm{cov}}>0$ controls the heterogeneity of covariate reweighting across environments. Specifically, the sampling probability of observation $i$ in environment $m$ is
\begin{equation*}
q_{i,m}(\beta;N^{\mathrm{test}})=\frac{\exp\{\beta s_m(X_i)\}}{\sum_{j=1}^{N^{\mathrm{test}}}\exp\{\beta s_m(X_j)\}},
\end{equation*}
where $\beta\geq0$ controls the extent of covariate reweighting. For simplicity, denote $\mathbf p\{N^{\mathrm{test}}\}=(1/N^{\mathrm{test}},\ldots,1/N^{\mathrm{test}})$ and $\mathbf q_m\{\beta;N^{\mathrm{test}}\}=(q_{1,m}(\beta;N^{\mathrm{test}}),\ldots, q_{N^{\mathrm{test}},m}(\beta;N^{\mathrm{test}}))$. For each shift severity $\lambda_1$,
we find $\beta_{m,\lambda_1}$ such that
\begin{equation*}
D_{\mathrm{KL}}\!\left(\mathbf q_m\{\beta_{m,\lambda_1};N^{\mathrm{test}}\}\,\middle\|\,\mathbf p\{N^{\mathrm{test}}\}\right)=\eta_{\mathrm{cov}}(\lambda_1),
\end{equation*}
where $\eta_{\mathrm{cov}}(\lambda_1)$ is the target KL divergence. Finally, we obtain a sample \(\{X_{i}^{m},Y_{i}^{m}(0),Y_{i}^{m}(1)\}_{i=1}^{N^{\mathrm{test}}}\) by drawing samples from \(\{X_{i},Y_{i}(0),Y_{i}(1)\}_{i=1}^{N^{\mathrm{test}}}\) repeatedly with probability \(\mathbf q_m\{\beta_{m,\lambda_1};N^{\mathrm{test}}\}\). At $\lambda_1=0$, the nominal outcomes are recovered. 

\subsection{Generation of the Concept Drift}\label{sec:concept shift}
Concept drift preserves the nominal covariate distribution but perturbs the conditional outcome mechanism through the catastrophe probability. Define $\phi(x)=\left(1,\widetilde{x_1},\widetilde{x_2},\widetilde{x_1x_2},\widetilde{x_1^2-x_2^2},\widetilde{\sin(\pi x_1)},\widetilde{\cos(\pi x_2)}\right)^\top$, where the tilde denotes standardization using the nominal test sample. For each environment $m$, independently draw $\tilde v_m\sim N(0,\mathbf{I}_7)$ and set $v_m=\tilde v_m/\|\tilde v_m\|_2$. Define $h_m(x)=\exp\!\left[\gamma_h\operatorname{clip}\{\phi(x)^\top v_m,-B_h,B_h\}\right]$, where $\gamma_h>0$ controls the degree of heterogeneous exposure to drift, $B_h>0$ bounds its magnitude, and $\operatorname{clip}(z,l,u)=\min\{u,\max\{l,z\}\}$. The directions $v_m$ are held fixed across shift severities.

At severity $\lambda_2$, the catastrophe probability becomes \(p_{m,\lambda_2}(x)=\sigma\!\left[\operatorname{logit}\{p_0(x)\}+b_{m,\lambda_2}h_m(x)\right]\), where $b_{m,\lambda_2}\geq0$ controls the magnitude of concept drift in environment $m$. It is calibrated to satisfy
\begin{equation*}
\begin{aligned}
\frac{1}{N^{\mathrm{test}}}\sum_{i=1}^{N^{\mathrm{test}}}D_{\mathrm{KL}}\!\left(\operatorname{Bern}\{p_{m,\lambda_2}(X_i)\}\,\middle\|\,\operatorname{Bern}\{p_0(X_i)\}\right)=\eta_{\mathrm{drift}}(\lambda_2)=\frac12(\kappa_{\mathrm{drift}}\lambda_2)^2,
\end{aligned}
\end{equation*}
where $\kappa_{\mathrm{drift}}>0$ controls the growth of the target KL divergence with shift severity. We use
the same severity grid and calibration scale as in the covariate-shift experiment. Finally, to generate a sample with concept drift under environment \(m\), we only need to generate \(Y_{i}(0)\) and \(Y_{i}(1)\) given an individual \(i\) whose covariates are \(X_{i}\) through Eq.~\eqref{eqt:covariate shift DGP} with \(p_{0}(X)\) in Eq.~\eqref{eqt:covariate shift DGP} is replaced by \(p_{m,\lambda_{2}}(X_{i})\). Running through the simulation for $N^{\mathrm{test}}$ individuals, the ultimate sample is later denoted as \(\{X_{i}^{m},Y_{i}^{m}(0),Y_{i}^{m}(1)\}_{i=1}^{N^{\mathrm{test}}}\). Note that concept drift changes the conditional outcome distribution without altering the marginal covariate distribution. At $\lambda_2=0$, the nominal outcomes are recovered. Both learned policies are evaluated under the same perturbed environments.

\subsection{Convergence with Increasing Sample Size}\label{app:sample-size}
To examine how the performance of PDRP changes with the amount of available data, we conduct an additional simulation experiment with sample sizes $N\in\{1000,2500,5000,10000,20000\}$, following the same policy-learning and evaluation procedure. Figure~\ref{fig:sample-size} reports the out-of-sample robust policy value and its regret.

As the sample size increases, the robust policy value steadily improves and approaches the optimal-policy benchmark, while the corresponding regret decreases substantially. The improvements are particularly significant at smaller sample sizes. These results suggest that additional data help PDRP learn more effective policies by reducing the estimation and selection errors associated with flexible policy classes. The observed pattern is consistent with the finite-sample guarantees and consistency results established in Section~3.5.

\begin{figure}[h]
    \centering
    \includegraphics[width=0.8\linewidth]{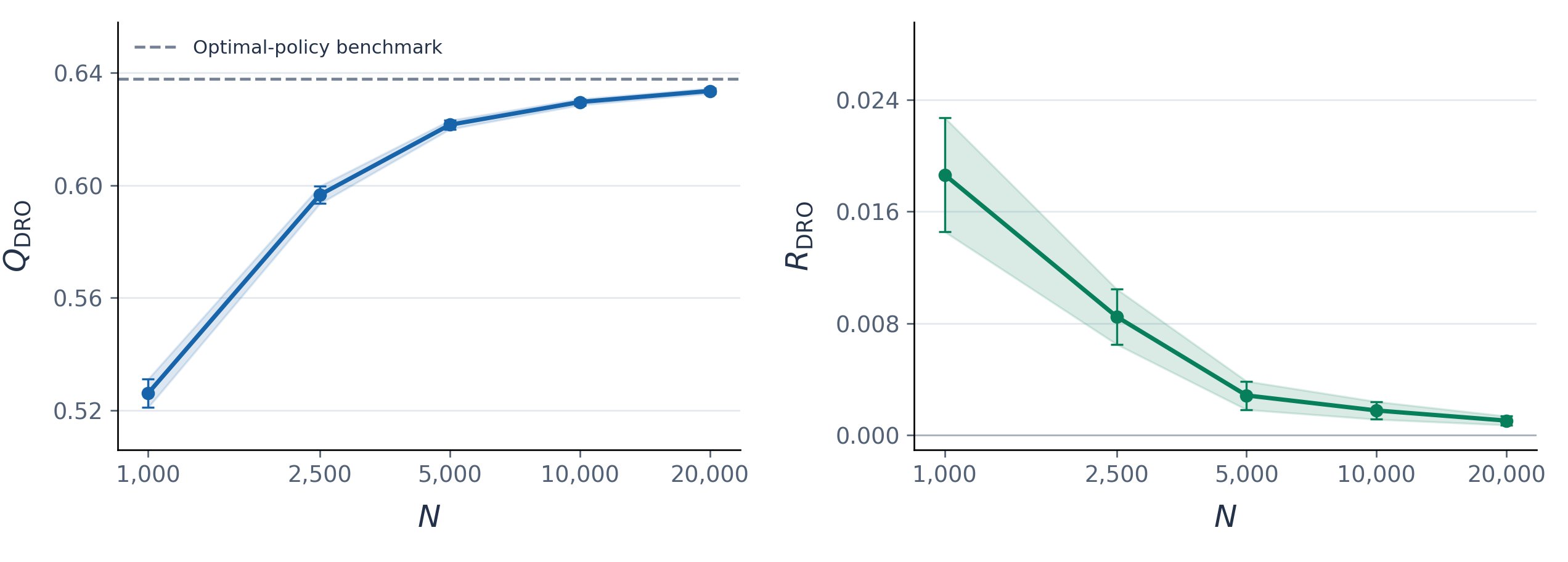}
    \caption{Robust policy value and regret with increasing sample size $N$. }
    \label{fig:sample-size}
\end{figure}

\section{Details of Empirical Experiment}\label{sec:appendix more results}

\subsection{Data Description}\label{sec:data description}
Table~\ref{tab:desc_stats_credit} presents the descriptive statistics of consumer characteristics, covering demographic profiles, browsing behavior, purchasing activities, and credit-related information. The consumers are relatively young, with an average age of 29.47 years and an average account tenure of 3.74 years. Their browsing activities exhibit substantial heterogeneity. For example, the average number of platform visits is 191.73, considerably higher than the median of 104, with a standard deviation of 279.60. Mobile devices dominate platform interactions, accounting for approximately 94.7\% of visits on average. These patterns indicate considerable variation in consumer engagement and digital behavior.

Purchasing and credit activities exhibit similar heterogeneity. Consumers place an average of 5.40 orders and purchase 7.71 products, while the corresponding medians are only 3 orders and 3 products. The average actual payment amount is 698.66, substantially exceeding the median of 223.11, suggesting that purchasing activity is concentrated among a relatively small proportion of highly active consumers. Credit utilization also varies considerably. The average borrowing amount is 696.39, compared with a median of 120.40, while the median installment fee and its 75th percentile are both zero. These findings suggest that consumers differ substantially in their demand for credit and their utilization of financial services.

Credit exposure and repayment outcomes further illustrate the heterogeneity underlying personalized credit-limit decisions. The average credit limit is 6,936.69, with an interquartile range from 4,141 to 9,000. Meanwhile, the average default amount is 65.79, but both its median and 75th percentile are zero, indicating that defaults are concentrated among a relatively small subset of consumers. The substantial variation in consumption, borrowing, and default exposure highlights the importance of accounting for heterogeneous consumer characteristics when allocating credit limits. 

\begin{table}[htbp]
\centering
\caption{Descriptive statistics of the main variables in the empirical analysis.}
\label{tab:desc_stats_credit}
\resizebox{0.8\textwidth}{!}{%
\begin{tabular}{@{}clccccc@{}}
\toprule
\multicolumn{1}{l}{Category} & Variable                                & Mean     & Std.     & $Q=25\%$ & $Q=50\%$ & $Q=75\%$    \\ \midrule
\multirow{5}{*}{Demographic} & Gender                                  & 0.583    & 0.493    & 0.000    & 1.000    & 1.000    \\
                             & Age                                     & 29.471   & 7.038    & 24.030   & 28.482   & 33.347   \\
                             & Account age                             & 3.737    & 1.971    & 2.262    & 3.407    & 4.822    \\
                             & Economic level of region of   residence & 3.417    & 2.371    & 1.000    & 4.000    & 6.000    \\
                             & Economic level of region of   birth     & 3.896    & 1.562    & 3.000    & 4.000    & 5.000    \\
                             \midrule
\multirow{6}{*}{Browse}      & Number of platform visit                & 191.727  & 279.599  & 39.000   & 104.000  & 235.000  \\
                             & Number of product visit                 & 100.969  & 141.744  & 22.000   & 56.000   & 125.000  \\
                             & Number of shop visit                    & 64.216   & 83.920   & 15.000   & 37.000   & 81.000   \\
                             & Number of brand visit                   & 57.687   & 76.126   & 14.000   & 33.000   & 72.000   \\
                             & Percent of visit from mobile            & 0.947    & 0.202    & 1.000    & 1.000    & 1.000    \\
                             & Percent of visit from PC                & 0.023    & 0.116    & 0.000    & 0.000    & 0.000    \\
                             \midrule
\multirow{6}{*}{Orders}      & Number of product purchased             & 7.705    & 26.229   & 1.000    & 3.000    & 9.000    \\
                             & Order amount before discount            & 1032.970 & 2000.203 & 29.000   & 356.600  & 1100.000 \\
                             & Order amount after discount             & 764.973  & 1556.391 & 20.000   & 251.200  & 766.300  \\
                             & Order actual payment                    & 698.656  & 1449.425 & 11.260   & 223.110  & 682.000  \\
                             & Order freight amount                    & 5.154    & 67.926   & 0.000    & 0.000    & 6.000    \\
                             & Number of orders                        & 5.396    & 8.074    & 1.000    & 3.000    & 7.000    \\
                             \midrule
\multirow{13}{*}{Credit}     & Borrow amount                           & 696.387  & 1584.040 & 0.000    & 120.400  & 624.000  \\
                             & Installment fee                         & 20.520   & 110.597  & 0.000    & 0.000    & 0.000    \\
                             & Installment fee discount                & 8.384    & 70.460   & 0.000    & 0.000    & 0.000    \\
                             & Number of loan                          & 2.064    & 3.347    & 0.000    & 1.000    & 3.000    \\
                             & Amount of repayment                     & 585.675  & 1129.823 & 0.000    & 211.300  & 657.770  \\
                             & Number of repayment                     & 0.896    & 0.906    & 0.000    & 1.000    & 1.000    \\
                             & Amount of refund                        & 93.614   & 644.413  & 0.000    & 0.000    & 0.000    \\
                             & Number of refund                        & 0.251    & 1.202    & 0.000    & 0.000    & 0.000    \\
                             & Order installment interest   rate       & 0.009    & 0.002    & 0.008    & 0.009    & 0.010    \\
                             & Bill installment interest rate          & 0.010    & 0.001    & 0.009    & 0.010    & 0.011    \\
                             & Overdue penalty rate                    & 0.001    & 0.000    & 0.001    & 0.001    & 0.001    \\
                             & Credit limit                            & 6936.693 & 3797.652 & 4141.000 & 6500.000 & 9000.000 \\
                             & Default amount                          & 65.786   & 399.628  & 0.000    & 0.000    & 0.000    \\ 
                             \bottomrule
\end{tabular}
}
\end{table}

\subsection{Distribution Shift: Frequency, Magnitude, and Persistence}\label{sec:shift-dynamics}
In this section, we examine whether distribution shift occurs in the BigTech platform's consumer-credit environment, focusing on its frequency, magnitude, and persistence over time. Directly identifying concept drift would require assessing changes in the conditional distribution of \(Y\) given \(X\), which is challenging with observational credit data because outcomes are observed only under historically assigned actions. Thus, our analysis only concentrates on changes in the distribution of observable consumer characteristics. i.e., covariates shift.  We construct 21 monthly cross-sections from the seven quarters and compare adjacent months and months separated by one quarter, yielding 20 and 18 comparisons, respectively. We assess distributional changes through three following complementary measures.

\begin{figure}[htbp]
\centering
\captionsetup[subfigure]{font=footnotesize,skip=1pt}

\begin{subfigure}[htbp]{0.34\linewidth}
\centering
\includegraphics[trim=0mm 0mm 0mm 16mm, clip, width=0.9\linewidth]{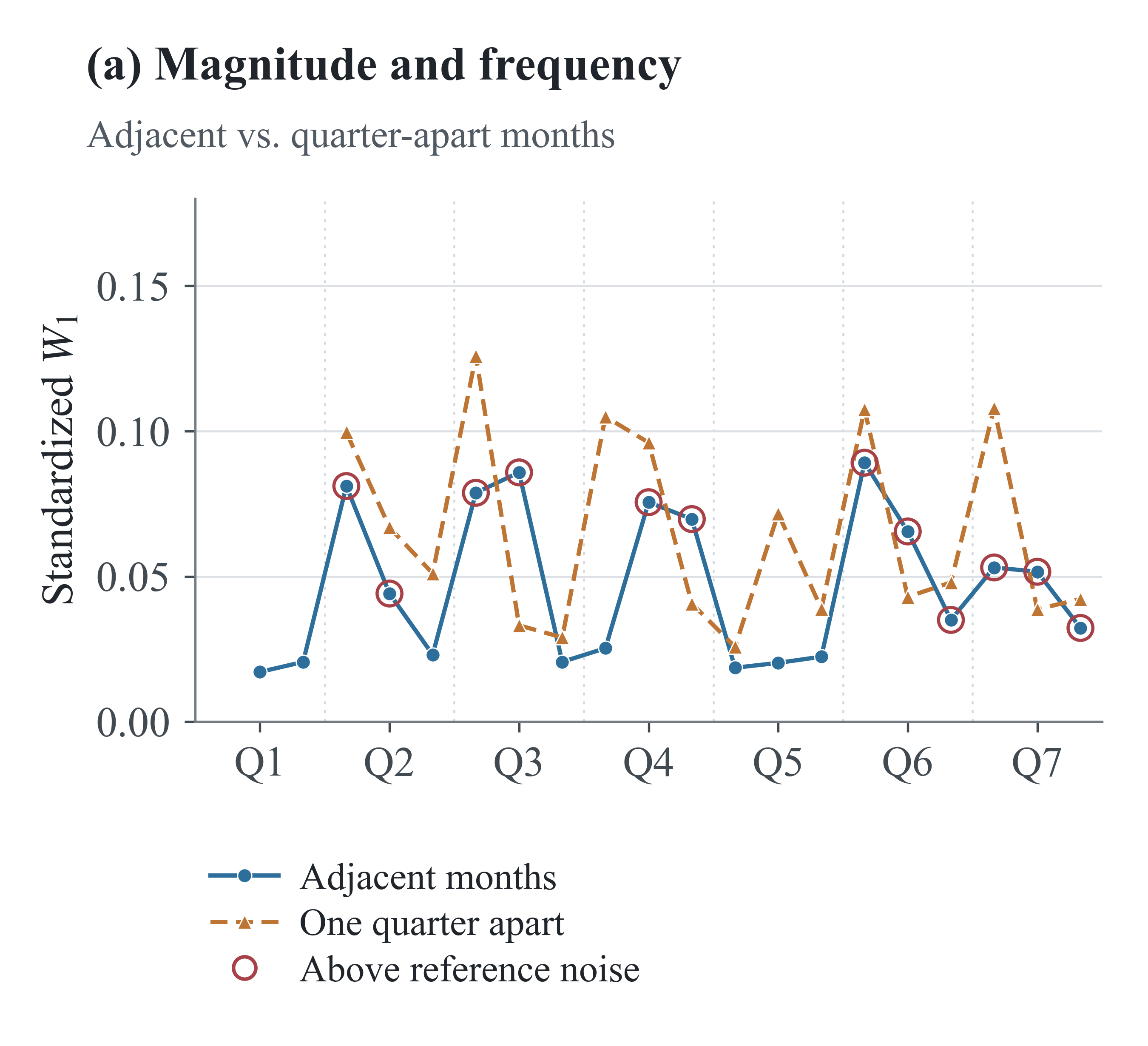}
\caption{Magnitude and frequency}
\label{fig:shift-magnitude}
\end{subfigure}
\begin{subfigure}[htbp]{0.31\linewidth}
\centering
\includegraphics[trim=0mm 0mm 0mm 16mm, clip, width=\linewidth]{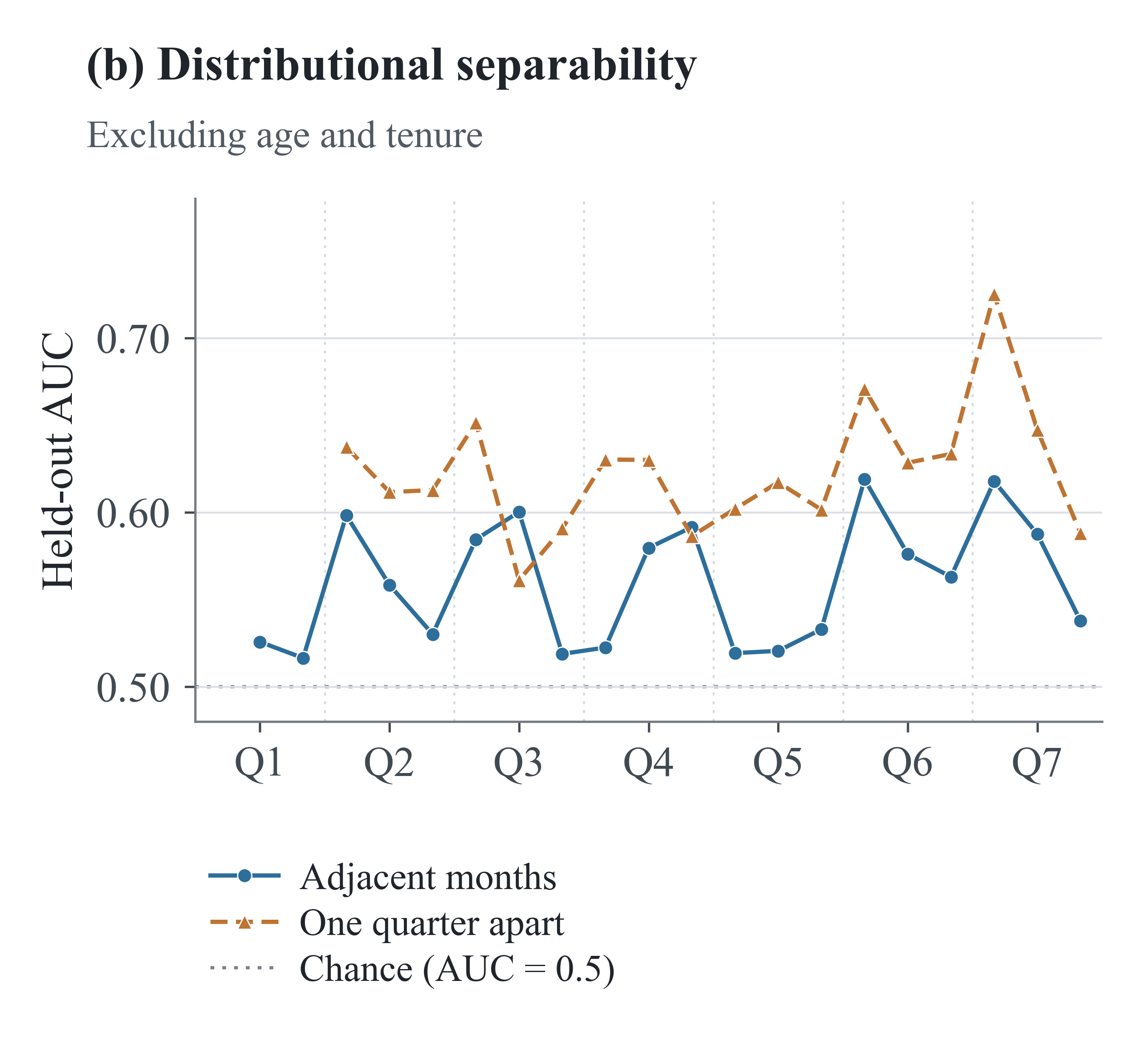}
\caption{Distributional separability}
\label{fig:shift-separability}
\end{subfigure}
\begin{subfigure}[htbp]{0.31\linewidth}
\centering
\includegraphics[trim=0mm 0mm 0mm 16mm, clip, width=\linewidth]{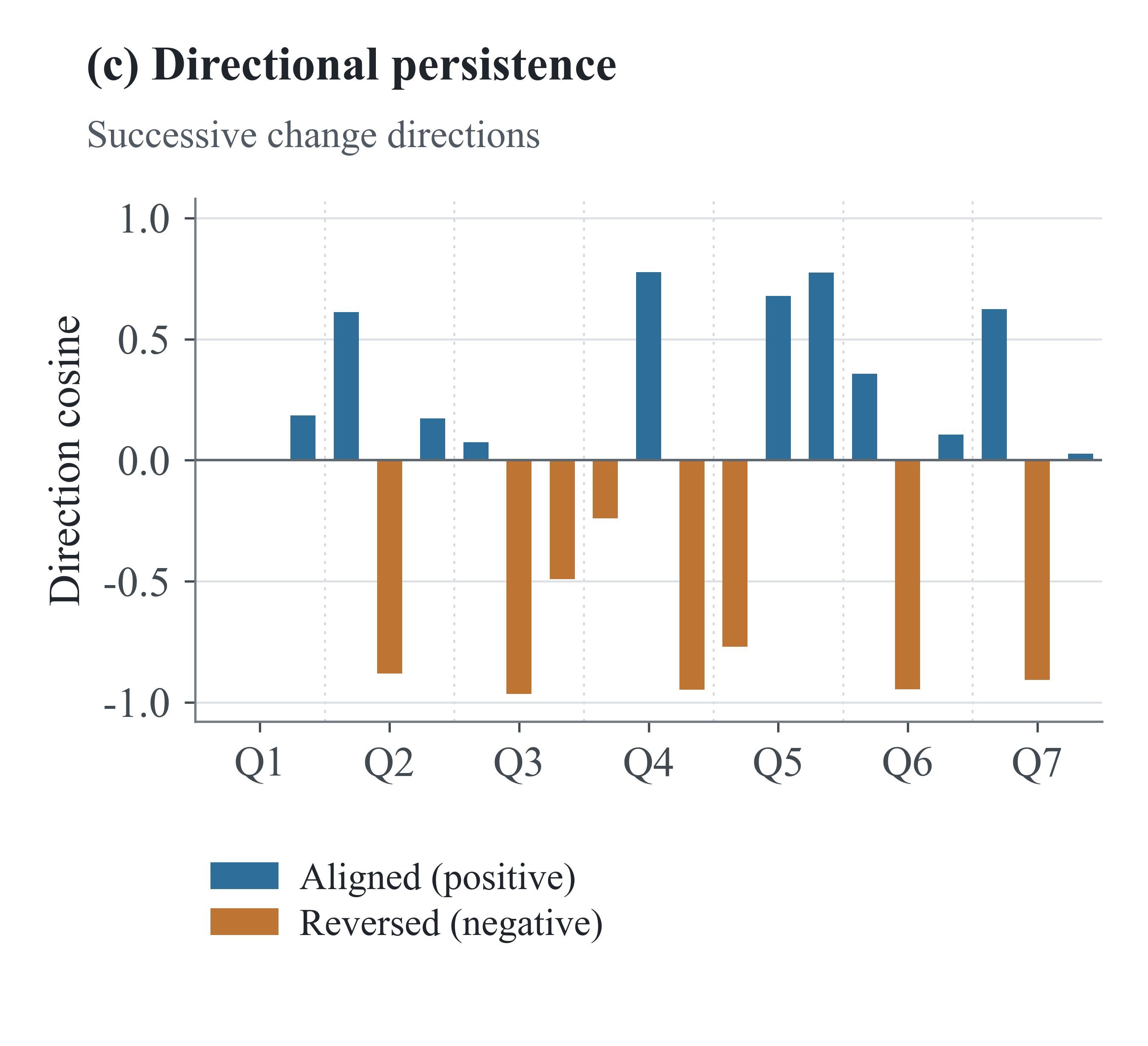}
\caption{Directional persistence}
\label{fig:shift-persistence}
\end{subfigure}
\caption{Distributional changes across seven quarters.}
\label{fig:shift-dynamics}
\end{figure}

\paragraph{Magnitude and frequency.} \label{sec:Magnitude and frequency.}
We measure the magnitude of distributional change using the average marginal Wasserstein-1 metric (\(W_{1}(\cdot,\cdot)\)) across all standardized covariates distance. Specifically, for months $t$ and $s$, define $D_{t,s}=\frac{1}{J}\sum_{j=1}^{J}W_1\left(\hat F_{j,t},\hat F_{j,s}\right)$, where $\hat F_{j,t}$ denotes the empirical distribution of the standardized $j$-th covariate in month $t$. We consider $s=t-1$ and $s=t-3$ to capture monthly and quarterly changes, respectively. To distinguish distributional changes from sampling fluctuations, we construct a fixed reference benchmark by repeatedly drawing two samples from the same reference distribution and computing their Wasserstein distance using the same procedure. Observed distances exceeding the resulting resampling benchmark are classified as detectable distributional changes.

\paragraph{Distributional separability.}
We also train a binary classifier to distinguish observations from two different months. Its discriminative performance is evaluated using AUC on held-out accounts, where an AUC of 0.5 indicates no discriminatory ability.  Higher AUC values indicate greater differences between the two periods' covariate distributions.

\paragraph{Directional persistence.}
To examine whether distributional changes persist in the same direction, let $\bar X_t$ denote the vector of standardized covariate means in month $t$ and define $\Delta_t=\bar X_t-\bar X_{t-1}$. We measure the alignment between successive changes using cosine similarity $S_t=\frac{\Delta_t^\top\Delta_{t-1}} {\|\Delta_t\|_2\|\Delta_{t-1}\|_2}.$ Positive values indicate that successive changes follow similar directions, whereas negative values indicate reversals.

Figure~\ref{fig:shift-dynamics} summarizes the results. Panel (a) shows that changes in consumer characteristics occur frequently, with 12 of the 20 adjacent-month comparisons exceeding the reference resampling benchmark. The magnitude of these changes varies considerably across months, as reflected by the standardized Wasserstein distances. Panel (b) provides further evidence of distributional differences, with held-out AUCs generally exceeding 0.5 for both adjacent-month and one-quarter-apart comparisons. Panel (c) reveals that these changes do not consistently follow the same direction. Among the 19 comparisons of successive changes, 11 exhibit positive alignment, while the remaining eight exhibit negative alignment, including several significant reversals.

These findings indicate that the platform experiences recurrent and non-monotonic changes in consumer characteristics over a timescale comparable to its quarterly policy-update cycle. Consequently, the deployment environment may continue to evolve during the period required for policy development and implementation. Importantly, these diagnostics characterize changes in the covariate distribution rather than the conditional outcome mechanism, and do not directly establish deterioration in policy performance. Nevertheless, they highlight the practical relevance of developing credit-allocation policies that can accommodate distributional uncertainty between successive policy updates.

\subsection{Training Details}\label{sec:train_detail}

\paragraph{Propensity Score Estimation and Weight Stabilization.}

Since the historical treatment-assignment probabilities are unknown, we estimate a propensity-score model using the corresponding historical training sample for each policy-learning cycle. The fitted model is then applied to the covariates in each evaluation quarter to obtain observation-specific propensity scores. Within each evaluation quarter, all competing methods use the same estimated propensity scores to ensure consistent policy evaluation. Moreover. to mitigate the influence of extreme inverse propensity weights in finite samples, we apply a lower clipping threshold of 0.01 to the estimated propensity scores, replacing values below this threshold. This threshold provides a practical stabilization of the IPW weights while retaining all observations. %

In addition, to examine empirical treatment overlap, Figures~\ref{fig:empirical-overlap} and~\ref{fig:estimated_propensity} present the historical action distributions and estimated propensity-score distributions for the five credit-limit adjustments across Q5--Q7. All five adjustment levels are represented in each quarter, with maintaining the existing credit limit being the most common action. The estimated propensity scores for historically assigned actions are generally not concentrated near zero, suggesting meaningful support for the observed treatment assignments. 

\begin{figure}[htbp]
    \centering
    \includegraphics[width=0.7\linewidth]{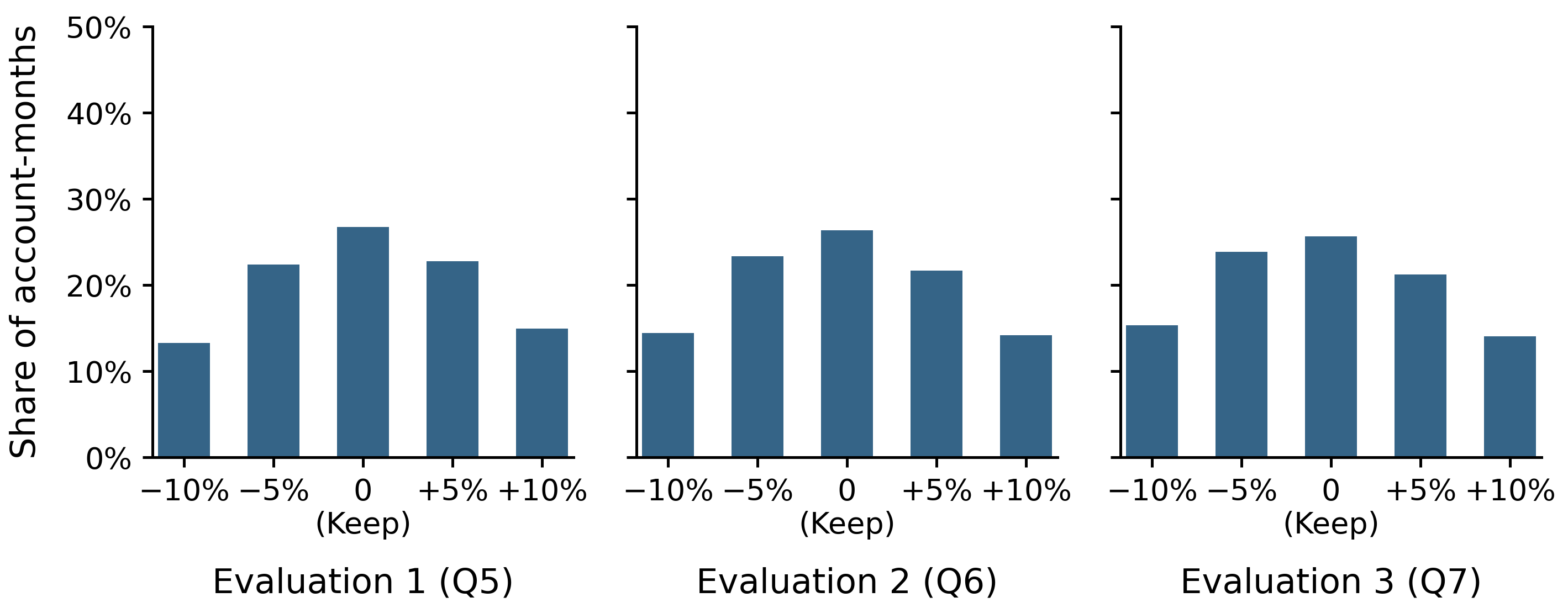}
    \caption{Historical action distributions}
    \label{fig:empirical-overlap}
\end{figure}

\begin{figure}[htbp]
    \centering
    \includegraphics[width=\linewidth]{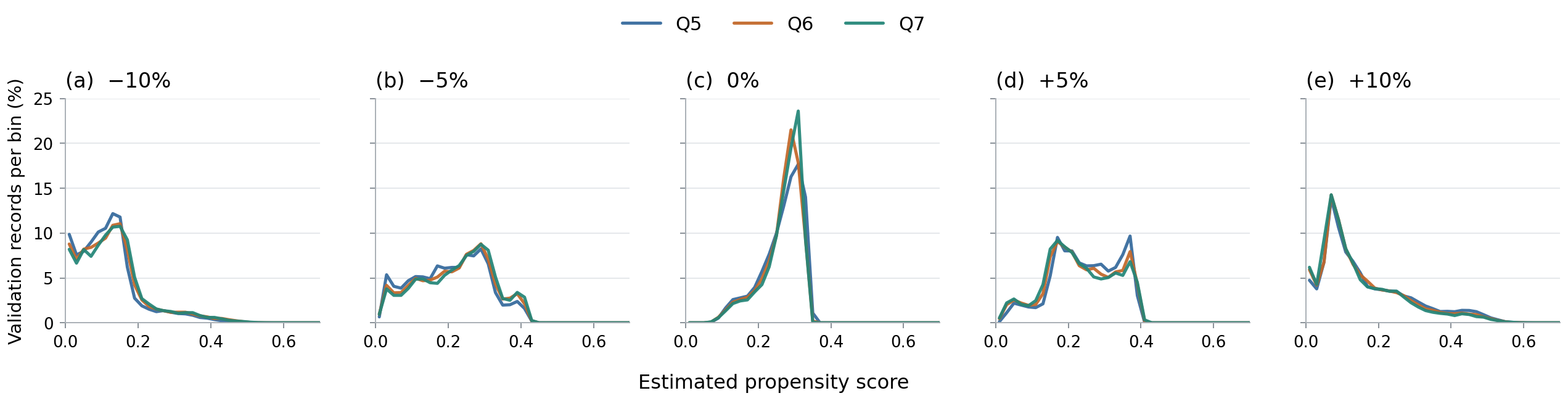}
    \caption{Estimated propensity score of five actions for three evaluation quarters. }
    \label{fig:estimated_propensity}
\end{figure}

We further assess the concentration of inverse propensity weights using the effective sample size (ESS). For each action $a$ and evaluation quarter $q$, define
\begin{align*}
w_{it,a}=\frac{\mathbf{1}_{\{A_{it}=a\}}}{\hat f_0(a|X_{it})},\qquad\mathrm{ESS}_{q,a}=\frac{\left(\sum_{i,t\in q}w_{it,a}\right)^2}{\sum_{i,t\in q}w_{it,a}^{\,2}}.
\end{align*}
The resulting ESS values are reported in Table~\ref{tab:ess-credit}.

\begin{figure}[htbp]
\centering

\begin{minipage}[c]{0.6\textwidth}
    \centering
    \captionof{table}{ESS by credit-limit adjustment and deployment quarter.}
    \label{tab:ess-credit}
    \small
    \setlength{\tabcolsep}{5pt}
    \renewcommand{\arraystretch}{1.15}
    \begin{tabular}{lccc}
    \toprule
    Credit-limit adjustment & Q5 ESS & Q6 ESS & Q7 ESS \\
    \midrule
    $-10\%$ & 16,584.8 & 17,658.4 & 17,965.7 \\
    $-5\%$  & 30,101.8 & 31,837.3 & 31,426.4 \\
    $0\%$   & 50,392.6 & 49,722.6 & 48,235.9 \\
    $+5\%$  & 33,629.6 & 31,427.9 & 30,081.3 \\
    $+10\%$ & 17,263.5 & 16,275.7 & 15,552.6 \\
    \bottomrule
    \end{tabular}
\end{minipage}
\hfill
\begin{minipage}[c]{0.36\textwidth}
    \centering
    \includegraphics[width=0.9\linewidth]{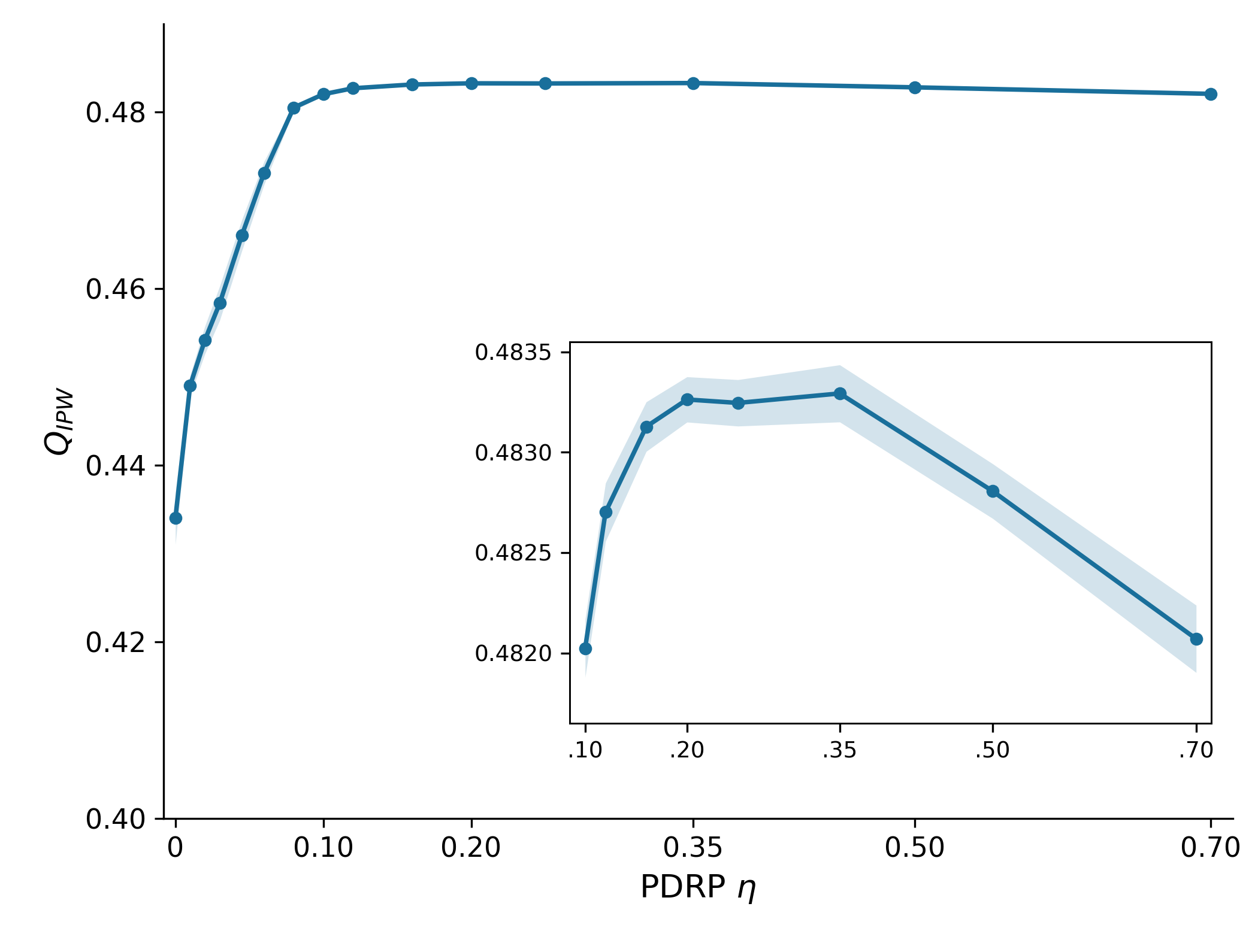}
    \captionof{figure}{Sensitivity analysis on $\eta$.}
    \label{fig:eta-sensitive}
\end{minipage}

\end{figure}

Table~\ref{tab:ess-credit} shows that the effective sample sizes remain substantial across the five credit-limit adjustments and three deployment quarters. The keep action consistently has the largest ESS, while the more substantial upward and downward adjustments have relatively smaller effective sample sizes. These diagnostics provide evidence of empirical treatment overlap and support the stability of inverse propensity weighting.

\noindent\paragraph{Policy Architecture.}
We parameterize the nonlinear policies using neural networks with input features and one ReLU hidden layer, whose width $k$ determines policy complexity. The network produces a scalar score $s_\theta(x)$, which is mapped to the five credit-limit adjustments through the logits. The action with the largest logit is selected for deployment. We consider candidate widths ranging from $2$ to $512$, with $K_{\max}=512$. 

\noindent\paragraph{Policy Optimization.}
Policy parameters are optimized using Adam with a learning rate of $0.005$.  Each policy optimization block permits up to 2,000 updates and retains the checkpoint with the lowest training loss. After at least 200 updates, the block terminates if the training loss has not improved by more than $10^{-5}$ for 100 consecutive updates. The dual variable is parameterized as $\alpha=\operatorname{softplus}(\beta)+\varepsilon$, where $\varepsilon=10^{-6}$. Holding the policy fixed, $\beta$ is optimized using Adam with a learning rate of $0.005$. The dual variable is restricted to $[\underline{\alpha},\bar{\alpha}]$, where $\underline{\alpha}=10^{-6}$ and $\bar{\alpha}=M/\eta=5$ for the normalized outcomes ($M=1$) and the selected ambiguity radius ($\eta=0.2$). Figure~\ref{fig:alpha value} shows that the optimized values of $\alpha$ for the final PDRP policies lie well within $[\underline{\alpha},\bar{\alpha}]$ across both simulation and empirical experiments.

\begin{figure}
\centering
\includegraphics[width=\linewidth]{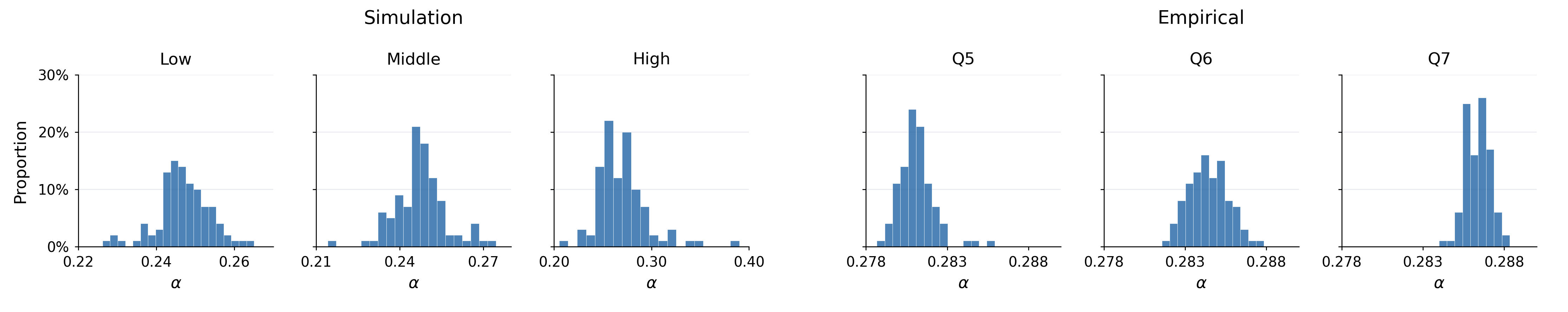}
\caption{Distribution of $\alpha$ for the final PDRP policies across simulation and empirical experiments.\label{fig:alpha value}}
\end{figure}

\paragraph{Ambiguity Radius Selection and Sensitivity Analysis.}
The ambiguity radius $\eta$ determines the degree of distributional uncertainty considered in robust policy learning. Following the out-of-sample calibration approach of \cite{mohajerin2018data}, we select $\eta$ based on historical policy performance. Specifically, for each candidate radius, we train a robust policy using PDRP based on Quarter 1 data. The resulting policies are then evaluated using Quarter 3 observations over grids from 0.005 to 0.7, and the radius with the highest estimated policy value is selected. This procedure yields $\hat{\eta}=0.2$, which is held fixed across all subsequent policy-update cycles and evaluation periods.

Figure \ref{fig:eta-sensitive} further examines the sensitivity of out-of-sample policy performance to alternative ambiguity radii. The estimated policy value $Q_{\mathrm{IPW}}$ increases substantially as $\eta$ moves away from zero and remains relatively stable over a broad range of moderate values, particularly between $0.2$ and $0.35$. Beyond this range, performance gradually declines, indicating limited additional benefits from increasing the degree of robustness. The historically calibrated radius $\hat{\eta}=0.2$ lies within this high-performing region, suggesting that the empirical performance of PDRP is not overly sensitive to moderate variations in the ambiguity radius.

\subsection{Paired Comparisons of Empirical Policy Values}\label{app:paired-comparison}
To complement the empirical results in Section \ref{sec:empirical_results}, we assess the statistical significance of the policy-value differences between PDRP and the benchmark methods using paired consumer-cluster bootstrap inference. For each bootstrap replication $b$,
we compute
\begin{equation*}
\begin{aligned}
Q_{\mathrm{IPW}}^{(b)}(\pi)
=
\frac{\sum_{i\in\mathcal I^{(b)}}\sum_t
w_{it}(\pi)Y_{it}}
{\sum_{i\in\mathcal I^{(b)}}\sum_t w_{it}(\pi)}, \qquad
\widehat\Delta^{(b)}
=
\frac{1}{100}\sum_{s=1}^{100}
\left[
Q_{\mathrm{IPW}}^{(b)}(\pi_s^{\mathrm{PDRP}})
-
Q_{\mathrm{IPW}}^{(b)}(\pi_s^{\mathrm{B}})
\right],
\end{aligned}
\end{equation*}
where $\mathcal I^{(b)}$ denotes the consumers sampled with replacement, $t$ indexes their within-quarter observations, $s$ indexes training seeds, and $\mathrm{B}$ denotes a benchmark method. We draw 4,999 paired bootstrap samples, retaining all observations of each sampled consumer and using identical resamples across methods and seeds. The IPW values are recomputed in each replication. We report pointwise
95\% percentile confidence intervals and two-sided centered-bootstrap tests, conditional on fitted policies and propensity
estimates. Table~\ref{tab:consumer-paired} shows the results. All confidence intervals exclude zero, with bootstrap tests significant at the 1\% level. Under train-once, the advantages over EWM and CTPL increase over time, whereas that over SNIPS remains relatively stable. Under quarterly retraining, PDRP maintains positive differences across all quarters, although their magnitudes vary.

\begin{table}[h]
\centering
\caption{Paired differences in estimated policy values with consumer-cluster bootstrap inference.}
\label{tab:consumer-paired}
\small
\setlength{\tabcolsep}{6pt}
\renewcommand{\arraystretch}{0.9}
\begin{adjustbox}{max width=0.8\textwidth}
\begin{tabular}{@{}lccc@{}}
\toprule
& \multicolumn{3}{c}{Deployment Quarter} \\
\cmidrule(lr){2-4}
Comparison & Q5 & Q6 & Q7 \\
\midrule
\multicolumn{4}{@{}l}{\textit{Panel A: Train Once}} \\
\addlinespace[3pt]
PDRP $-$ EWM
& $0.0326^{***}\;(0.0285,\,0.0366)$
& $0.0704^{***}\;(0.0660,\,0.0748)$
& $0.1250^{***}\;(0.1203,\,0.1297)$ \\
PDRP $-$ SNIPS
& $0.0304^{***}\;(0.0291,\,0.0317)$
& $0.0305^{***}\;(0.0292,\,0.0318)$
& $0.0278^{***}\;(0.0266,\,0.0291)$ \\
PDRP $-$ CTPL
& $0.0292^{***}\;(0.0248,\,0.0336)$
& $0.0696^{***}\;(0.0650,\,0.0743)$
& $0.1263^{***}\;(0.1214,\,0.1314)$ \\
\midrule
\multicolumn{4}{@{}l}{\textit{Panel B: Quarterly Retraining}} \\
\addlinespace[3pt]
PDRP $-$ EWM
& $0.0326^{***}\;(0.0285,\,0.0366)$
& $0.0701^{***}\;(0.0662,\,0.0740)$
& $0.1030^{***}\;(0.0993,\,0.1067)$ \\
PDRP $-$ SNIPS
& $0.0304^{***}\;(0.0291,\,0.0317)$
& $0.0327^{***}\;(0.0314,\,0.0340)$
& $0.0316^{***}\;(0.0303,\,0.0330)$ \\
PDRP $-$ CTPL
& $0.0292^{***}\;(0.0248,\,0.0336)$
& $0.0712^{***}\;(0.0670,\,0.0754)$
& $0.0473^{***}\;(0.0457,\,0.0490)$ \\
\bottomrule
\end{tabular}
\end{adjustbox}
\par\smallskip
\begin{minipage}{\textwidth}
\footnotesize
\textit{Notes.} Two-sided centered-bootstrap tests based on paired consumer-cluster resamples. $^{*}p<0.1, $$^{**}p<0.05$, and $^{***}p<0.01$.
\end{minipage}
\end{table}

\subsection{Doubly Robust Policy Evaluation}\label{app:doubly robust policy evaluation}
To assess the sensitivity of our empirical results to the evaluation method, we additionally employ a doubly robust (DR) estimator. Let $\hat m(a,x)$ denote the estimated conditional mean outcome $\mathbb E[Y\mid A=a,X=x]$, obtained through five-fold consumer-level cross-fitting within each evaluation quarter. The DR policy value is computed as
\begin{align*}
Q_{\mathrm{DR}}(\pi)=\frac{1}{N^{\mathrm{test}}}\sum_{i=1}^{N^{\mathrm{test}}}\left[\hat m(\pi(X_i),X_i)+w_i(\pi)\big(Y_i-\hat m(A_i,X_i)\big)\right],
\end{align*}
where $w_i(\pi)$ is defined in Eq. \eqref{eqt:weight for empirical evaluation} of Section~\ref{sec:experiment settings empirical} and $\hat m(a,X_i)$ is the out-of-fold prediction for observation $i$. The outcome models are shared across all methods and training seeds.

Table~\ref{tab:policy-value-dr} reports the policy values using \(Q_{\mathrm{DR}}(\pi)\). In line with the results in Eq.~\eqref{eqt:weight for empirical evaluation} of Section~\ref{tab:empirical_res} which reports the policy values using \(Q_{\mathrm{IPW}}(\pi)\), PDRP achieves the highest average policy value under both updating strategies, outperforming the strongest baseline by 6.59\% and 7.04\%, respectively. The DR estimates closely track their IPW counterparts, suggesting that the empirical advantages of PDRP are not sensitive to the choice of evaluation estimator.
\begin{table}[htbp]
\centering
\caption{Doubly robust estimates of policy value under alternative updating strategies.}
\label{tab:policy-value-dr}
\begingroup
\small
\setlength{\tabcolsep}{4pt}
\renewcommand{\arraystretch}{1.15}
\resizebox{\textwidth}{!}{%
\begin{tabular}{lcccccccc}
\toprule
& \multicolumn{4}{c}{Train Once}
& \multicolumn{4}{c}{Quarterly Retraining} \\
\cmidrule(lr){2-5}
\cmidrule(lr){6-9}
Method & Q5 & Q6 & Q7 & Average
       & Q5 & Q6 & Q7 & Average \\
\midrule
EWM
& $0.4724 \pm 0.0016$
& $0.4114 \pm 0.0020$
& $0.3341 \pm 0.0049$
& $0.4060 \pm 0.0024$
& $0.4724 \pm 0.0016$
& $0.4129 \pm 0.0058$
& $0.3579 \pm 0.0253$
& $0.4144 \pm 0.0094$ \\

SNIPS
& $0.4748 \pm 0.0007$
& $0.4514 \pm 0.0038$
& $0.4306 \pm 0.0078$
& $0.4522 \pm 0.0041$
& $0.4748 \pm 0.0007$
& $0.4502 \pm 0.0007$
& $0.4292 \pm 0.0007$
& $0.4514 \pm 0.0004$ \\

CTPL
& $0.4755 \pm 0.0011$
& $0.4120 \pm 0.0013$
& $0.3328 \pm 0.0022$
& $0.4068 \pm 0.0013$
& $0.4755 \pm 0.0011$
& $0.4116 \pm 0.0019$
& $0.4136 \pm 0.0448$
& $0.4336 \pm 0.0149$ \\

PDRP
& $\mathbf{0.5055 \pm 0.0009}$
& $\mathbf{0.4820 \pm 0.0010}$
& $\mathbf{0.4585 \pm 0.0011}$
& $\mathbf{0.4820 \pm 0.0009}$
& $\mathbf{0.5055 \pm 0.0009}$
& $\mathbf{0.4829 \pm 0.0010}$
& $\mathbf{0.4611 \pm 0.0010}$
& $\mathbf{0.4832 \pm 0.0006}$ \\
\bottomrule
\end{tabular}%
}
\par\vspace{3pt}
\begin{minipage}{\textwidth}
\footnotesize
\textit{Notes.} Entries report the mean $\pm$ sample standard deviation of $Q_{\mathrm{DR}}$ policy values across 100 training seeds.
\end{minipage}
\endgroup
\end{table}

\section{Computation Infrastructure}
All studies and experiments are conducted on Dell Precision 7920 Workstations equipped with Intel(R) Xeon(R) Gold 6256 CPUs at 3.60 GHz and three NVIDIA Quadro GV100 GPUs. All models are implemented in Python 3.8.20, with NumPy 1.24.1, pandas 1.5.3, SciPy 1.10.1, and PyTorch 2.3.0+cu118.
\end{APPENDICES}

\clearpage
\section*{Complete Proofs of \textit{Policy Learning under Distribution Shift with Infinite-Dimensional Policy Classes: An Application to Consumer Credit Allocation}}
In this section, we present all the necessary proofs in the main paper.

\begin{proof}{Proof of Proposition \ref{prop:dual proposition}} \
Rewrite \(\underset{\pi\in\Pi}{\max}\;\underset{\mathbb{P}\in\mathcal{U}_{\mathbb{P}_{0}}(\eta)}{\inf}\mathbb{E}_{\mathbb{P}}[Y(\pi(X))]\) as \(-\underset{\pi\in\Pi}{\min}\;\underset{\mathbb{P}\in\mathcal{U}_{\mathbb{P}_{0}}(\eta)}{\sup}\mathbb{E}_{\mathbb{P}}[-Y(\pi(X))]\). Denote \(H_{\pi}=\underset{}{\inf}\{t\in\mathbb{R}:\mathbb{P}_{0}\{-Y(\pi(X))>t\}=0\}\), \(\Upsilon=\mathbb{P}_{0}\{-Y(\pi(X))=H_{\pi}\}\), \(M(t)=\mathbb{E}_{\mathbb{P}_{0}}\big[e^{-tY(\pi(X))}\big]\), and \(\mathcal{S}=\{s\in\mathbb{R}^{+}:M(s)<+\infty\}\). According to Proposition 2 in \cite{hu2013kullback}, which states that \(\alpha^{\ast}(\pi)=0\) if and only if \(H_{\pi}<+\infty\), \(\Upsilon>0\), and \(\ln \Upsilon+\eta\geq 0\) when Assumption 1 in \cite{hu2013kullback} holds (i.e., \(\mathcal{S}\) is non-empty). Thus, we aim to prove \(\alpha^{\ast}(\pi)>0\) by showing that the assertion ``\(H_{\pi}<+\infty\), \(\Upsilon>0\), and \(\ln \Upsilon+\eta\geq 0\)'' does not hold when Assumption 1 in \cite{hu2013kullback} holds (i.e., \(\mathcal{S}\) is non-empty). Fix an arbitrary policy $\pi\in\Pi$. By Assumption \ref{ass:Boundedness}, $0\leq Y(\pi(X))\leq M$, and hence $-M\leq -Y(\pi(X))\leq0$, implying that \(\mathcal{S}\) is non-empty and \(H_{\pi}\) is finite. In addition, \(\mathbb{P}_{0}\{Y(\pi(X))=y\}=0\) for any \(y\in[0,M]\) according to Assumption \ref{ass:regularity condition}, implying that \(\Upsilon=0\). Hence, we conclude that \(\alpha^{\ast}(\pi)>0\). Using Assumption \ref{ass:Boundedness} again, we infer that \(e^{-\frac{M}{\alpha}}\leq e^{-\frac{Y(\pi(X))}{\alpha}}\leq 1\), which implies that \(-\alpha\eta\leq\phi(\pi,\alpha)\leq M-\alpha\eta\), where  $\phi(\pi,\alpha):=-\alpha\ln\mathbb E_{\mathbb P_0}[e^{-Y(\pi(X))/\alpha}]-\alpha\eta$. Since \(\mathcal{V}^{\eta}(\pi)=\phi(\pi,\alpha^{\ast}(\pi))=\inf_{\mathbb{P}\in\mathcal{U}_{\mathbb{P}_{0}}(\eta)}\mathbb{E}_{\mathbb{P}}[Y(\pi(X))]\geq0\), we have \(0\leq M-\alpha^{\ast}(\pi)\eta\), and hence \(\alpha^{\ast}(\pi)\leq\frac{M}{\eta}\).
\end{proof}

For real-valued function classes \(\mathcal{G}\), $\operatorname{VC}(\mathcal G)$ denotes the VC-subgraph dimension. For a policy class $\tilde{\Pi}$, $\operatorname{VC}(\tilde{\Pi})$ denotes the VC dimension of its induced binary graph class. The following Lemmas, in which corresponding proofs can be found in \cite{kitagawa2018should, ai2026data}, are useful when proving Proposition \ref{prop:all result}:

\begin{lemma}
\label{lem:vc-piecewise}
Let $\mathcal G$ be a VC class of subsets of a measurable space $\mathcal Z$ with finite VC dimension, i.e., $\operatorname{VC}(\mathcal G)=v<\infty$. Let $g,h:\mathcal Z\to\mathbb R$ be two fixed measurable functions. Then the function class \(\mathcal F=\left\{f_{G}(z)=g(z)\mathbf 1\{z\in G\}+h(z)\mathbf 1\{z\notin G\}:G\in\mathcal G\right\}\) is a VC-subgraph class with VC-subgraph dimension at most $v$.
\end{lemma}
\begin{lemma}\label{lemma:bounded VC for different operation}
Let $\mathcal G$ be a class of real-valued measurable functions with finite VC-subgraph dimension, and let $g$ be a fixed measurable function. Then \(\operatorname{VC}(g\otimes\mathcal G)\le2\operatorname{VC}(\mathcal G)\), where \(g\otimes\mathcal G=\{g f:f\in\mathcal G\}\). If $g$ is nonnegative, then \(\operatorname{VC}(g\otimes\mathcal G)\le
\operatorname{VC}(\mathcal G)\).
\end{lemma}

\begin{lemma}\label{lemma:global bounded}
Suppose \(\mathrm{VC}(\mathcal{G})<\infty\) and let $G$ be the envelope of $\mathcal{G}$ (i.e., $\forall\;g\in\mathcal{G}$, $|g|\leq G$). Then we have \(\mathfrak{N}(\epsilon\|G\|_{\mathcal{L}_{2}(\mathbb{Q})},\mathcal{G},\mathcal{L}_{2}(\mathbb{Q}))\leq\big(\frac{c_{0}}{\epsilon}\big)^{2\mathrm{VC}(\mathcal{G})}\; \forall\;\epsilon\in(0,1)\)
for a universal constant $c_{0}$ that can be computed explicitly.
\end{lemma}
\begin{lemma}[\cite{andrews1994empirical}]\label{lemma:global bounded product}
Given that $\mathcal{G}_{1}$ and $\mathcal{G}_{2}$ be two classes of functions, let $G_{1}$ and $G_{2}$ be two envelope of $\mathcal{G}_{1}$ and $\mathcal{G}_{2}$ respectively. For any probability measure $\mathbb{Q}$, let $\|\cdot\|$ denote the norm in $\mathcal{L}_{2}(\mathbb{Q})$.
Define
\begin{equation*}
\begin{aligned}
\mathcal{G}_{1}\oplus\mathcal{G}_{2}=\{g_{1}+ g_{2}:g_{1}\in\mathcal{G}_{1},g_{2}\in\mathcal{G}_{2}\},\quad\mathcal{G}_{1}\otimes\mathcal{G}_{2}=\{g_{1}\cdot g_{2}:g_{1}\in\mathcal{G}_{1},g_{2}\in\mathcal{G}_{2}\}.
\end{aligned}
\end{equation*}
The class $\mathcal{G}_{1}\oplus\mathcal{G}_{2}$ and $\mathcal{G}_{1}\otimes\mathcal{G}_{2}$ admit the envelopes $G_{1}+ G_{2}$ and $G_{1}\cdot G_{2}$. The covering numbers are bounded as
{\small
\begin{equation*}
\begin{aligned}
\mathfrak{N}(\epsilon\|G_{1}+G_{2}\|,\mathcal{G}_{1}\oplus\mathcal{G}_{2},\mathcal{L}_{2}(\mathbb{Q}))&\leq \mathfrak{N}\bigg(\frac{\epsilon\|G_{1}\|}{2},\mathcal{G}_{1},\mathcal{L}_{2}(\mathbb{Q})\bigg)\times\mathfrak{N}\bigg(\frac{\epsilon\|G_{2}\|}{2},\mathcal{G}_{2},\mathcal{L}_{2}(\mathbb{Q})\bigg),\\
\underset{\mathbb{Q}}{\sup}\;\mathfrak{N}(\epsilon\|G_{1}\cdot G_{2}\|,\mathcal{G}_{1}\otimes\mathcal{G}_{2},\mathcal{L}_{2}(\mathbb{Q}))&\leq \underset{\mathbb{Q}}{\sup}\;\mathfrak{N}\bigg(\frac{\epsilon\|G_{1}\|}{2},\mathcal{G}_{1},\mathcal{L}_{2}(\mathbb{Q})\bigg)\times\underset{\mathbb{Q}}{\sup}\;\mathfrak{N}\bigg(\frac{\epsilon\|G_{2}\|}{2},\mathcal{G}_{2},\mathcal{L}_{2}(\mathbb{Q})\bigg).
\end{aligned}
\end{equation*}
}\noindent
\end{lemma}
Let $\mathcal{G}$ be the set that contains all target functions. Given that $\{S_{i}:1\leq i\leq n\}$ are i.i.d. samples of $S$. Denote
{\small
\begin{equation*}
\begin{gathered}
\bigtriangleup=\underset{g\in\mathcal{G}}{\sup}\bigg|\frac{1}{n}\underset{i=1}{\overset{n}{\sum}}(g(S_{i})-\mathbb{E}[g(S_{i})])\bigg|,\quad\bigtriangleup_{\mathrm{Rad}}=\underset{g\in\mathcal{G}}{\sup}\bigg|\frac{1}{n}\underset{i=1}{\overset{n}{\sum}}2\sigma_{i} g(S_{i})\bigg|,\quad\sigma^{2}(\mathcal{G})\geq\underset{g\in\mathcal{G}}{\sup}\;\mathbb{E}[g(S)^{2}],\quad\mathcal{B}(\mathcal{G})\geq\underset{g\in\mathcal{G}}{\sup}\;\underset{s}{\sup}\;|g(s)|.
\end{gathered}
\end{equation*}
}\noindent
Here, $\{\sigma_i\}_{i=1}^n$ are independent Rademacher random variables, taking values $+1$ and $-1$ with equal probability, and are independent of the sample $\{S_i\}_{i=1}^n$. The following two lemmas study results related to \(\bigtriangleup\) and \(\bigtriangleup_{\mathrm{Rad}}\).
\begin{lemma}\label{lemma:expectation bound}
Assume that $\mathcal{B}(\mathcal{G})<\infty$ and $\mathrm{VC}(\mathcal{G})<\infty$. Suppose that there exists $V\geq 1$ such that the covering number of $\mathcal{G}$ is bounded by \(\underset{\mathbb{Q}}{\sup}\;\mathfrak{N}(\epsilon\|G\|,\mathcal{G},\mathcal{L}_{2}(\mathbb{Q}))\leq\big(\frac{c_{0}}{\epsilon}\big)^{2V}\) for a universal constant $c_{0}>0$. The supremum is taken over all probability measures in the domain of functions in $\mathcal{G}$. Then there exists a universal constant $c$ (depends on $c_{0}$ only) such that the following two bounds hold for all $n\geq 1$:
\begin{equation*}
\begin{aligned}
\mathbb{E}[\bigtriangleup_{\mathrm{Rad}}]&\leq c\mathcal{B}(\mathcal{G})\sqrt{\frac{V}{n}}.
\end{aligned}
\end{equation*}
In particular, due to symmetrization, the above bounds remain valid if we replace $\bigtriangleup_{\mathrm{Rad}}$ by $\bigtriangleup$.
\end{lemma}
\begin{lemma}[Talagrand's Inequality]\label{lemma:Talagrand}
Assume that \(\mathcal{B}(\mathcal{G})<\infty\). Then for all $\xi>0$, we have
\begin{align}
\mathbb{P}\{(\bigtriangleup-\mathbb{E}[\bigtriangleup])\geq\xi\}&\leq 2\exp\bigg(-\frac{n\xi^{2}}{8e\sigma^{2}(\mathcal{G})+16e\mathcal{B}(\mathcal{G})\mathbb{E}[\bigtriangleup]+4\mathcal{B}(\mathcal{G})\xi}\bigg),\label{eqt:Talagrand right}\\
\mathbb{P}\{-(\bigtriangleup-\mathbb{E}[\bigtriangleup])\geq\xi\}&\leq 2\exp\bigg(-\frac{n\xi^{2}}{2\sigma^{2}(\mathcal{G})+4\mathcal{B}(\mathcal{G})\mathbb{E}[\bigtriangleup]+2\mathcal{B}(\mathcal{G})\xi}\bigg).\label{eqt:Talagrand left}
\end{align}
\end{lemma}
\begin{proposition}\label{prop:all result}
Suppose \(\tilde{V}:=\mathrm{VC}(\tilde{\Pi})\) such that \(1\leq \tilde{V}<\infty\). Then there exists a constant \(c>0\), independent of the sample size \(n\) and \(\tilde V\), but possibly depending on \(M\), \(\underline\alpha\), and \(\bar\alpha\), such that
{\small
\begin{align}
\mathbb{E}_{\mathbb{P}_{0}}\!\left[\underset{\substack{\pi\in\tilde{\Pi}\\ \alpha\in[\underline{\alpha},\bar{\alpha}]}}{\sup}\;\left|P_n\!\left[\frac{\mathbf{1}_{\{A=\pi(X)\}}e^{-Y/\alpha}}{f_0(A|X)}\right]-\mathbb{E}_{\mathbb{P}_{0}}\!\left[\frac{\mathbf{1}_{\{A=\pi(X)\}}e^{-Y/\alpha}}{f_0(A|X)}\right]\right|\right]&\leq\frac{c}{\underline{f}}\sqrt{\frac{2\tilde{V}}{n}},\label{prop:result1}\\
\mathbb{E}_{\mathbb{P}_{0}}\bigg[\underset{\pi\in\tilde{\Pi}}{\sup}\;\bigg|P_{n}\frac{\mathbf{1}_{\{A=\pi(X)\}}}{f_{0}(A|X)}-\mathbb{E}_{\mathbb{P}_{0}}\bigg[\frac{\mathbf{1}_{\{A=\pi(X)\}}}{f_{0}(A|X)}\bigg]\bigg|\bigg]&\leq\frac{c}{\underline{f}}\sqrt{\frac{\tilde{V}}{n}}.\label{prop:result2}
\end{align}
}\noindent
\end{proposition}
We now present the proof of Proposition \ref{prop:all result}:
\begin{proof}{Proof of Proposition \ref{prop:all result}} \ 
Define $\mathcal{G}_{1}=\bigg\{\frac{\mathbf{1}_{\{A=\pi(X)\}}}{f_{0}(A|X)}:\pi\in\tilde{\Pi}\bigg\}$, $\mathcal{G}_{2}=\{e^{-\frac{Y}{\alpha}}:\alpha\in[\underline{\alpha},\bar{\alpha}]\}$, and \(\mathcal{G}_{1}\otimes\mathcal{G}_{2}=\bigg\{\frac{\mathbf{1}_{\{A=\pi(X)\}}}{f_{0}(A|X)}e^{-\frac{Y}{\alpha}}:\pi\in\tilde{\Pi},\;\alpha\in[\underline{\alpha},\bar{\alpha}]\bigg\}\).
Let us start computing $\underset{\mathbb{Q}}{\sup}\;\mathfrak{N}\bigg(\frac{\epsilon\|G_{2}\|}{2},\mathcal{G}_{2},\mathcal{L}_{2}(\mathbb{Q})\bigg)$. Clearly, any function in $\mathcal{G}_{2}$ is less than or equal to $1$. We choose $G_{2}=1$ such that $\|G_{2}\|=1$. Let $J_{\epsilon}=\bigg\lceil \frac{\bar{\alpha}-\underline{\alpha}}{\frac{\epsilon\underline{\alpha}^{2}}{4M}}\bigg\rceil$. Denote a set $\{e^{-\frac{Y}{\alpha_{i}}}|\alpha_{i}=\underline{\alpha}+\frac{(\bar{\alpha}-\underline{\alpha})i}{J_{\epsilon}},0\leq i\leq J_{\epsilon}\}$. We first show that the defined set is a cover of $\mathcal{G}_{2}$. Indeed, for any $g_{2}\in\mathcal{G}_{2}$, $g_{2}=e^{-\frac{Y}{\alpha}}$ for some $\alpha\in[\underline{\alpha},\bar{\alpha}]$. Choose $i$ s.t. $\alpha_{i}\leq \alpha<\alpha_{i+1}$. Then
\begin{equation*}
\begin{aligned}
&\begin{aligned}
&\|e^{-\frac{Y}{\alpha_{i}}}-e^{-\frac{Y}{\alpha}}\|^{2}=\int_{0}^{M}|e^{-\frac{y}{\alpha_{i}}}-e^{-\frac{y}{\alpha}}|^{2}\mathbb{Q}(dy)\\
&=\int_{0}^{M}\bigg(\frac{y}{(\tilde{\alpha})^{2}}e^{-\frac{y}{\tilde{\alpha}}}\bigg)^{2}|\alpha_{i}-\alpha|^{2}\mathbb{Q}(dy)
\leq \frac{M^{2}}{\underline{\alpha}^{4}}|\alpha_{i}-\alpha|^{2}\int_{0}^{M}\mathbb{Q}(dy)
\leq \frac{M^{2}}{\underline{\alpha}^{4}}|\alpha_{i+1}-\alpha_{i}|^{2}=\frac{M^{2}}{\underline{\alpha}^{4}}\bigg(\frac{\bar{\alpha}-\underline{\alpha}}{J_{\epsilon}}\bigg)^{2}
\end{aligned}\\
&\begin{aligned}
\Rightarrow &\|e^{-\frac{Y}{\alpha_{i}}}-e^{-\frac{Y}{\alpha}}\|_{\mathcal{L}_{2}(\mathbb{Q})}\leq \frac{M}{\underline{\alpha}^{2}}\bigg(\frac{\bar{\alpha}-\underline{\alpha}}{J_{\epsilon}}\bigg)=\frac{M}{\underline{\alpha}^{2}}\left(\frac{\bar{\alpha}-\underline{\alpha}}{\bigg\lceil \frac{\bar{\alpha}-\underline{\alpha}}{\frac{\epsilon\underline{\alpha}^{2}}{4M}}\bigg\rceil}\right)
\leq\frac{M}{\underline{\alpha}^{2}}\left(\frac{\bar{\alpha}-\underline{\alpha}}{\frac{\bar{\alpha}-\underline{\alpha}}{\frac{\epsilon\underline{\alpha}^{2}}{4M}}}\right)=\frac{M}{\underline{\alpha}^{2}}\frac{\epsilon\underline{\alpha}^{2}}{4M}<\frac{\epsilon}{2}.
\end{aligned}
\end{aligned}
\end{equation*}
Therefore, $\{e^{-\frac{Y}{\alpha_{i}}}|\alpha_{i}=\underline{\alpha}+\frac{(\bar{\alpha}-\underline{\alpha})i}{J_{\epsilon}},0\leq i\leq J_{\epsilon}\}$ is a covering of $\mathcal{G}_{2}$. Note that the cover is independent of $\mathbb{Q}$. Therefore, for any $\epsilon\in(0,1)$, we have
\begin{equation*}
\begin{aligned}
&\underset{\mathbb{Q}}{\sup}\;\mathfrak{N}\bigg(\frac{\epsilon\|G_{2}\|}{2},\mathcal{G}_{2},\mathcal{L}_{2}(\mathbb{Q})\bigg)\leq J_{\epsilon}+1=\bigg\lceil \frac{\bar{\alpha}-\underline{\alpha}}{\frac{\epsilon\underline{\alpha}^{2}}{4M}}\bigg\rceil+1
\leq \frac{\frac{4M(\bar{\alpha}-\underline{\alpha})}{\underline{\alpha}^{2}}}{\epsilon}+2\leq \frac{\frac{4M(\bar{\alpha}-\underline{\alpha})}{\underline{\alpha}^{2}}+2}{\epsilon}.
\end{aligned}
\end{equation*}
By Lemma \ref{lemma:bounded VC for different operation}, $\mathrm{VC}(\mathcal{G}_{1})\leq \mathrm{VC}(\{\mathbf{1}_{\{A=\pi(X)\}}:\pi\in\tilde{\Pi}\})=\mathrm{VC}(\tilde{\Pi})\coloneqq \tilde{V}$, we have \(\underset{\mathbb{Q}}{\sup}\;\mathfrak{N}(\epsilon\|G_{1}\|,\mathcal{G}_{1},\mathcal{L}_{2}(\mathbb{Q}))\leq\big(\frac{c_{0}}{\epsilon}\big)^{2\tilde{V}}\;\forall\;\epsilon\in(0,1)\)
for some universal constant $c_{0}$ (W.L.O.G., \(c_{0}\) can be chosen as greater than 1) according to Lemma \ref{lemma:global bounded}. Replacing $\epsilon$ by $\epsilon/2$ and enlarging $c_0$ if necessary, we obtain the same covering-number bound at radius $\epsilon\|G_1\|/2$. Hence, Lemma \ref{lemma:global bounded product} gives
{\small
\begin{equation*}
\begin{aligned}
\underset{\mathbb{Q}}{\sup}\;\mathfrak{N}(\epsilon\|G_{1}\cdot G_{2}\|,\mathcal{G}_{1}\otimes\mathcal{G}_{2},\mathcal{L}_{2}(\mathbb{Q}))
&\leq \frac{\frac{4M(\bar{\alpha}-\underline{\alpha})}{\underline{\alpha}^{2}}+2}{\epsilon}\times \bigg(\frac{c_{0}}{\epsilon}\bigg)^{2\tilde{V}}\leq 
\Biggl(\epsilon^{-1}\sqrt{c_{0}\left(\frac{4M(\bar{\alpha}-\underline{\alpha})}{\underline{\alpha}^{2}}+2\right)}\Bigg)^{2(2\tilde{V})}.
\end{aligned}
\end{equation*}
}\noindent
since $\frac{4M(\bar{\alpha}-\underline{\alpha})}{\underline{\alpha}^{2}}+2>1$ and $\epsilon\in(0,1)$, which means that $\frac{\frac{4M(\bar{\alpha}-\underline{\alpha})}{\underline{\alpha}^{2}}+2}{\epsilon}>1$ and $\frac{\frac{4M(\bar{\alpha}-\underline{\alpha})}{\underline{\alpha}^{2}}+2}{\epsilon}\leq \bigg(\frac{\frac{4M(\bar{\alpha}-\underline{\alpha})}{\underline{\alpha}^{2}}+2}{\epsilon}\bigg)^{2\tilde{V}}$. Standard computations give $\mathcal{B}(\mathcal{G}_{1}\otimes \mathcal{G}_{2})=\frac{1}{\underline{f}}$. Eq. \eqref{prop:result1} can be proved. Indeed, by Lemma \ref{lemma:expectation bound}, we have
{\small
\begin{equation*}
\begin{aligned}
&\mathbb{E}_{\mathbb{P}_{0}}\left[\underset{\substack{\pi\in\tilde{\Pi}\\\alpha\in[\underline{\alpha},\bar{\alpha}]}}{\sup}\;\bigg|P_{n}\frac{\mathbf{1}_{\{A=\pi(X)\}}e^{-\frac{Y}{\alpha}}}{f_{0}(A|X)}-\mathbb{E}_{\mathbb{P}_{0}}\bigg[P_{n}\frac{\mathbf{1}_{\{A=\pi(X)\}}e^{-\frac{Y}{\alpha}}}{f_{0}(A|X)}\bigg]\bigg|\right]
\leq c\mathcal{B}(\mathcal{G}_{1}\otimes \mathcal{G}_{2})\sqrt{\frac{2\tilde{V}}{n}}=\frac{c}{\underline{f}}\sqrt{\frac{2\tilde{V}}{n}}.
\end{aligned}
\end{equation*}
}\noindent
To prove Eq. \eqref{prop:result2}, since $\underset{\mathbb{Q}}{\sup}\;\mathfrak{N}(\epsilon\|G_{1}\|,\mathcal{G}_{1},\mathcal{L}_{2}(\mathbb{Q}))\leq\big(\frac{c_{0}}{\epsilon}\big)^{2\tilde{V}}$ $\forall$ $\epsilon\in(0,1)$ and $\mathcal{B}(\mathcal{G}_{1})=\frac{1}{\underline{f}} $, Lemma \ref{lemma:expectation bound} gives that
{\small
\begin{equation*}
\begin{aligned}
\mathbb{E}_{\mathbb{P}_{0}}\bigg[\underset{\pi\in\tilde{\Pi}}{\sup}\;\bigg|P_{n}\frac{\mathbf{1}_{\{A=\pi(X)\}}}{f_{0}(A|X)}-\mathbb{E}_{\mathbb{P}_{0}}\bigg[\frac{\mathbf{1}_{\{A=\pi(X)\}}}{f_{0}(A|X)}\bigg]\bigg|\bigg]&\leq \frac{c}{\underline{f}}\sqrt{\frac{\tilde{V}}{n}}.
\end{aligned}
\end{equation*}
}\noindent
\end{proof}

\begin{proof}{Proof of Proposition \ref{prop:tail effect}}\
Our goal is investigating \(\mathbb{P}_{0}\left\{\mathcal{A}_{k}-\mathbb{E}_{\mathbb{P}_{0}}[\mathcal{A}_{k}|\mathcal{F}^{\mathrm{train}}]\geq C_{\eta}\sqrt{\frac{k}{N}}\right\}\), which equals \(\mathbb{E}_{\mathbb{P}_{0}}\left[\mathbb{P}_{0}\left\{\mathcal{A}_{k}-\mathbb{E}_{\mathbb{P}_{0}}[\mathcal{A}_{k}|\mathcal{F}^{\mathrm{train}}]\geq C_{\eta}\sqrt{\frac{k}{N}}\middle| \mathcal{F}^{\mathrm{train}}\right\}\right]\). To start, denote \(\mathcal{J}_{1}=\{k\in\mathbb{N}:\Gamma_{\eta}^{1}\sqrt{N}\geq\Lambda_{\eta}^{1}\sqrt{k}\}\) and \(\mathcal{J}_{2}=\{k\in\mathbb{N}:\Gamma_{\eta}^{1}\sqrt{N}<\Lambda_{\eta}^{1}\sqrt{k}\}\). From Lemma \ref{lemma:Talagrand}, we have
{\small
\begin{equation*}
\begin{aligned}
&\mathbb{P}_{0}\left\{\mathcal{A}_{k}-\mathbb{E}_{\mathbb{P}_{0}}[\mathcal{A}_{k}|\mathcal{F}^{\mathrm{train}}]\geq C_{\eta}\sqrt{\frac{k}{N}}\middle| \mathcal{F}^{\mathrm{train}}\right\}\leq 2\exp\left(-\frac{\sqrt{N}k}{\Gamma_{\eta}^{1}\sqrt{N}+\Lambda_{\eta}^{1}\sqrt{k}}\right)\quad \exists\; \Gamma_{\eta}^{1},\;\Lambda_{\eta}^{1}>0\\
&\begin{aligned}
\Rightarrow &\sum_{k\in\mathbb{N}}\;\mathbb{P}_{0}\left\{\mathcal{A}_{k}-\mathbb{E}_{\mathbb{P}_{0}}[\mathcal{A}_{k}|\mathcal{F}^{\mathrm{train}}]\geq C_{\eta}\sqrt{\frac{k}{N}}\middle| \mathcal{F}^{\mathrm{train}}\right\}\leq 2\sum_{k\in\mathbb{N}}\;\exp\left(-\frac{\sqrt{N}k}{\Gamma_{\eta}^{1}\sqrt{N}+\Lambda_{\eta}^{1}\sqrt{k}}\right)\\
&=2\sum_{k\in\mathcal{J}_{1}}\;\exp\left(-\frac{\sqrt{N}k}{\Gamma_{\eta}^{1}\sqrt{N}+\Lambda_{\eta}^{1}\sqrt{k}}\right)+2\sum_{k\in\mathcal{J}_{2}}\;\exp\left(-\frac{\sqrt{N}k}{\Gamma_{\eta}^{1}\sqrt{N}+\Lambda_{\eta}^{1}\sqrt{k}}\right)\leq 2\sum_{k\in\mathbb{N}}\;\exp\left(-\frac{k}{2\Gamma_{\eta}^{1}}\right)+2\sum_{k\in\mathbb{N}}\;\exp\left(-\frac{\sqrt{k}}{2\Lambda_{\eta}^{1}}\right).
\end{aligned}
\end{aligned}
\end{equation*}
}\noindent
Clearly, we have \(\sum_{k\in\mathbb{N}}\;\exp\left(-\frac{k}{2\Gamma_{\eta}^{1}}\right)=\left(\exp\big(\frac{1}{2\Gamma_{\eta}^{1}}\big)-1\right)^{-1}<\infty\) and
{\small
\begin{equation*}
\begin{gathered}
\sum_{k\in\mathbb{N}}\;\exp\left(-\frac{\sqrt{k}}{2\Lambda_{\eta}^{1}}\right)\leq \sum_{k\in\mathbb{N}}\;(2k+1)\exp\left(-\frac{k}{2\Lambda_{\eta}^{1}}\right)\leq 2\exp\left(\frac{1}{2\Lambda_{\eta}^{1}}\right)\left(\exp\left(\frac{1}{2\Lambda_{\eta}^{1}}\right)-1\right)^{-2}+\left(\exp\left(\frac{1}{2\Lambda_{\eta}^{1}}\right)-1\right)^{-1}<\infty.
\end{gathered}
\end{equation*}
}\noindent
The proof is completed.
\end{proof}

\begin{proposition}\label{lemma:log sample bound}
Given $\delta \in(0,1)$ and $\tilde{\Pi}$ where \(1\leq \operatorname{VC}(\tilde{\Pi})<\infty\), denote \(\mathcal{D}_\eta:=\underset{\alpha\in[\underline\alpha,\bar\alpha]}{\sup}\alpha e^{M/\alpha}\) and suppose that Assumptions \ref{ass:consistency} - \ref{ass:est converge} hold. Suppose also that \(n\geq (a+\sqrt{a^{2}+2b})^{2}\) where \(a=\frac{c\sqrt{\operatorname{VC}(\tilde{\Pi})}}{\underline{f}}+2\sqrt{\big(\frac{2e}{\underline{f}}+\frac{4e}{\underline{f}^{2}}\big)\ln\big(\frac{2}{\delta}\big)}\) and \(b=\frac{4\ln\big(\frac{2}{\delta}\big)}{\underline{f}}\) and \(\operatorname{Rate}_{f_0}(N^{\mathrm{train}},\delta)\leq\frac{\underline f^2}{4}\), we have:
{\small
\begin{itemize}
\item with probability at least $1-2\delta$,
\begin{equation*}
\begin{gathered}
\sup_{\substack{\pi\in\tilde{\Pi},\\ \alpha\in[\underline\alpha,\bar\alpha]}}\alpha\left|\ln  P_n\left[\frac{\mathbf 1\{A=\pi(X)\}e^{-Y/\alpha}}{
f_0(A|X)}\right]-\ln  P_n\left[\frac{\mathbf 1\{A=\pi(X)\}e^{-Y/\alpha}}{\hat f_0(A|X)}\right]\right|\le\frac{4\mathcal{D}_\eta\operatorname{Rate}_{f_0}(N^{\mathrm{train}},\delta)}{\underline f^2},
\end{gathered}
\end{equation*}
\item with probability at least $1-2\delta$,
\begin{equation*}
\begin{aligned}
&\sup_{\substack{\pi\in\tilde{\Pi},\\ \alpha\in[\underline\alpha,\bar\alpha]}}\alpha\left|\ln  P_n\left[\frac{\mathbf 1\{A=\pi(X)\}e^{-Y/\alpha}}{f_0(A|X)}\right]-\ln  \mathbb{E}_{\mathbb{P}_{0}}\left[\frac{\mathbf 1\{A=\pi(X)\}e^{-Y/\alpha}}{f_0(A|X)}\right]\right|\\
&\quad\leq 2\mathcal{D}_{\eta}\left(\frac{c}{\underline{f}}\sqrt{\frac{2\mathrm{VC}(\tilde{\Pi})}{n}}+\frac{4\ln\big(\frac{2}{\delta}\big)}{n\underline{f}}+2\sqrt{\frac{1}{n}\bigg(\frac{2e}{\underline{f}}+\frac{4e}{\underline{f}^{2}}\bigg)\ln\big(\frac{2}{\delta}\big)}\right).
\end{aligned}
\end{equation*}
\end{itemize}
}\noindent
\end{proposition}

\begin{proof}{Proof of Proposition \ref{lemma:log sample bound}} \ 
For notational convenience, for any $\alpha\in[\underline\alpha,\bar\alpha]$, define \(U_{n,0}(\pi,\alpha):=P_n\left[\frac{\mathbf 1\{A=\pi(X)\}e^{-Y/\alpha}}{f_0(A|X)}\right]\) and \(U_n(\pi,\alpha):=P_n\left[\frac{\mathbf 1\{A=\pi(X)\}e^{-Y/\alpha}}{\hat f_0(A|X)}\right]\). By the mean value theorem, for each $\alpha\in[\underline\alpha,\bar\alpha]$, there exists $\lambda=\lambda(n,\pi,\alpha)\in(0,1)$ such that \(\alpha\left|\ln  U_{n,0}(\pi,\alpha)-\ln  U_n(\pi,\alpha)\right|=\alpha\frac{\left|U_{n,0}(\pi,\alpha)-U_n(\pi,\alpha)\right|}{\lambda U_{n,0}(\pi,\alpha)+(1-\lambda)U_n(\pi,\alpha)}\).

We first bound \(|U_{n,0}(\pi,\alpha)-U_n(\pi,\alpha)|\). Indeed, by Assumptions \ref{ass:positivity} and \ref{ass:est converge}, we have: with probability at least \(1-\delta\), 
\begin{equation*}
\begin{aligned}
&\left|U_{n,0}(\pi,\alpha)-U_n(\pi,\alpha)\right|\le\frac{1}{\underline f^2}P_n\left[\mathbf 1\{A=\pi(X)\}\left|\hat f_0(A|X)-f_0(A|X)\right|\right]\le\frac{\operatorname{Rate}_{f_0}(N^{\mathrm{train}},\delta)}{\underline f^2}.
\end{aligned}
\end{equation*}
To derive a lower bound for \(\lambda U_{n,0}(\pi,\alpha)+(1-\lambda)U_n(\pi,\alpha)\), we first consider \(\bigtriangleup_{n}^{prob}(\tilde{\Pi}):=\underset{\pi\in\tilde{\Pi}}{\sup}\left|P_{n}\frac{\mathbf{1}\{A=\pi(X)\}}{f_{0}(A|X)}-1\right|\). Using Lemma \ref{lemma:Talagrand}, we have \(\mathbb{P}\{(\bigtriangleup_{n}^{prob}(\tilde{\Pi})-\mathbb{E}[\bigtriangleup_{n}^{prob}(\tilde{\Pi})])\geq\xi\}\leq 2\exp\bigg(-\frac{n\xi^{2}}{\frac{8e}{\underline{f}}+\frac{16e}{\underline{f}^{2}}+\frac{4\xi}{\underline{f}}}\bigg)\) (here, we take \(\sigma^{2}(\mathcal{G})=\frac{1}{\underline{f}}\), \(\mathcal{B}(\mathcal{G})=\frac{1}{\underline{f}}\), and \(\mathbb{E}[\bigtriangleup_{n}^{prob}(\tilde{\Pi})]=\mathbb{E}[\underset{\pi\in\tilde{\Pi}}{\sup}\left|P_{n}\frac{\mathbf{1}\{A=\pi(X)\}}{f_{0}(A|X)}-\mathbb{E}\big[P_{n}\frac{\mathbf{1}\{A=\pi(X)\}}{f_{0}(A|X)}\big]\right|]\leq\frac{1}{\underline{f}}\) in Lemma \ref{lemma:Talagrand}). Thus, with probability at least \(1-\delta\), we have
{\small
\begin{equation*}
\begin{aligned}
\bigtriangleup_{n}^{prob}(\tilde{\Pi})&\leq\mathbb{E}[\bigtriangleup_{n}^{prob}(\tilde{\Pi})]+\frac{4\ln\big(\frac{2}{\delta}\big)}{n\underline{f}}+2\sqrt{\frac{\big(\frac{2e}{\underline{f}}+\frac{4e}{\underline{f}^{2}}\big)\ln\big(\frac{2}{\delta}\big)}{n}}\leq \frac{c}{\underline{f}}\sqrt{\frac{\operatorname{VC}(\tilde{\Pi})}{n}}+\frac{4\ln\big(\frac{2}{\delta}\big)}{n\underline{f}}+2\sqrt{\frac{\big(\frac{2e}{\underline{f}}+\frac{4e}{\underline{f}^{2}}\big)\ln\big(\frac{2}{\delta}\big)}{n}}.
\end{aligned}
\end{equation*}
}\noindent
The last inequality follows from Eq. \eqref{prop:result2}, Proposition \ref{prop:all result}. Since \(n\) is chosen such that \(n\geq (a+\sqrt{a^{2}+2b})^{2}\) where \(a=\frac{c\sqrt{\operatorname{VC}(\tilde{\Pi})}}{\underline{f}}+2\sqrt{\big(\frac{2e}{\underline{f}}+\frac{4e}{\underline{f}^{2}}\big)\ln\big(\frac{2}{\delta}\big)}\) and \(b=\frac{4\ln\big(\frac{2}{\delta}\big)}{\underline{f}}\), we conclude: with probability at least \(1-\delta\),
\begin{equation}
\begin{aligned}\label{eqt:prob_bound of sample average no Y}
\bigtriangleup_{n}^{prob}(\tilde{\Pi})&\leq\frac{1}{2}\Rightarrow \left|P_{n}\frac{\mathbf{1}\{A=\pi(X)\}}{f_{0}(A|X)}-1\right|\leq \frac{1}{2} \quad\forall\;\pi\in \tilde \Pi\Leftrightarrow -\frac{1}{2}\leq P_{n}\frac{\mathbf{1}\{A=\pi(X)\}}{f_{0}(A|X)}-1\leq \frac{1}{2} \quad\forall\;\pi\in\tilde{\Pi}.
\end{aligned}
\end{equation}
Since \(N^{\mathrm{train}}\) also satisfies \(\operatorname{Rate}_{f_{0}}(N^{\mathrm{train}},\delta)\leq\frac{\underline{f}^{2}}{4}\), with probability at least \(1-2\delta\),
{\small
\begin{equation*}
\begin{aligned}
&\lambda U_{n,0}(\pi,\alpha)+(1-\lambda)U_n(\pi,\alpha)\\
&\geq e^{-\frac{M}{\alpha}}\left\{1+\left(P_n\left[\frac{\mathbf 1_{\{A=\pi(X)\}}}{f_0(A|X)}\right]-1\right)+(1-\lambda)P_n\left[\frac{\mathbf 1_{\{A=\pi(X)\}}\{f_0(A|X)-\hat f_0(A|X)\}}{f_0(A|X)\hat f_0(A|X)}\right]\right\}\\
&\geq e^{-\frac{M}{\alpha}}\left\{1+\left(P_n\left[\frac{\mathbf 1_{\{A=\pi(X)\}}}{f_0(A|X)}\right]-1\right)-(1-\lambda)\frac{\|f_0-\hat f_0\|_{\infty}}{\underline{f}^{2}}\right\}\\
&\geq e^{-\frac{M}{\alpha}}\left\{1+\left(P_n\left[\frac{\mathbf 1_{\{A=\pi(X)\}}}{f_0(A|X)}\right]-1\right)-(1-\lambda)\frac{\operatorname{Rate}_{f_{0}}(N^{\mathrm{train}},\delta)}{\underline{f}^{2}}\right\}\geq e^{-\frac{M}{\alpha}}\left\{1-\frac{1}{2}-\frac{1}{4}\right\}=\frac{e^{-\frac{M}{\alpha}}}{4}\quad\forall\;\pi\in\tilde{\Pi}.
\end{aligned}
\end{equation*}
}\noindent
Thus, we have: with probability at least \(1-2\delta\),
{\small
\begin{equation*}
\begin{aligned}
&\underset{\substack{\pi\in\tilde{\Pi},\\ \alpha\in[\underline{\alpha},\bar{\alpha}]}}{\sup}\left|\alpha\ln  P_{n}\frac{\mathbf{1}_{\{A=\pi(X)\}}e^{-\frac{Y}{\alpha}}}{f_{0}(A|X)}-\alpha\ln P_{n}\frac{\mathbf{1}_{\{A=\pi(X)\}}e^{-\frac{Y}{\alpha}}}{\hat{f}_{0}(A|X)}\right|\\
&\leq \underset{\substack{\pi\in\tilde{\Pi},\\ \alpha\in[\underline{\alpha},\bar{\alpha}]}}{\sup}\alpha\frac{\left|U_{n,0}(\pi,\alpha)-U_n(\pi,\alpha)\right|}{\lambda U_{n,0}(\pi,\alpha)+(1-\lambda)U_n(\pi,\alpha)}\leq\frac{4\mathcal{D}_{\eta}\operatorname{Rate}_{f_{0}}(N^{\mathrm{train}},\delta)}{\underline{f}^{2}},\quad\text{where \(\mathcal{D}_{\eta}:=\underset{\alpha\in[\underline{\alpha},\bar{\alpha}]}{\sup}\;\alpha e^{\frac{M}{\alpha}}\)}.
\end{aligned}
\end{equation*}
}\noindent
We now prove the second assertion. Under Assumptions \ref{ass:consistency} - \ref{ass:positivity}, standard algebraic derivations give that \(\mathbb{E}_{\mathbb{P}_{0}}\bigg[e^{-\frac{Y(\pi(X))}{\alpha}}\bigg]=\mathbb{E}_{\mathbb{P}_{0}}\bigg[\frac{\mathbf{1}_{\{A=\pi(X)\}}e^{-\frac{Y}{\alpha}}}{f_{0}(A|X)}\bigg]\). Now, note that
{\small
\begin{equation*}
\begin{aligned}
&\underset{\substack{\pi\in\tilde{\Pi},\\ \alpha\in[\underline{\alpha},\bar{\alpha}]}}{\sup}\left|\alpha\ln  P_{n}\frac{\mathbf{1}_{\{A=\pi(X)\}}e^{-\frac{Y}{\alpha}}}{f_{0}(A|X)}-\alpha\ln \mathbb{E}_{\mathbb{P}_{0}}\bigg[e^{-\frac{Y(\pi(X))}{\alpha}}\bigg]\right|\\
&=\underset{\substack{\pi\in\tilde{\Pi},\\ \alpha\in[\underline{\alpha},\bar{\alpha}]}}{\sup}\left|\alpha\ln  P_{n}\frac{\mathbf{1}_{\{A=\pi(X)\}}e^{-\frac{Y}{\alpha}}}{f_{0}(A|X)}-\alpha\ln \mathbb{E}_{\mathbb{P}_{0}}\bigg[\frac{\mathbf{1}_{\{A=\pi(X)\}}e^{-\frac{Y}{\alpha}}}{f_{0}(A|X)}\bigg]\right|:=\underset{\substack{\pi\in\tilde{\Pi},\\ \alpha\in[\underline{\alpha},\bar{\alpha}]}}{\sup}\left|\alpha\ln  U_{n,0}(\pi,\alpha)-\alpha\ln  U_0(\pi,\alpha)\right|\\
&=\underset{\substack{\pi\in\tilde{\Pi},\\ \alpha\in[\underline{\alpha},\bar{\alpha}]}}{\sup}\alpha \frac{\left|U_{n,0}(\pi,\alpha)-U_0(\pi,\alpha)\right|}{U_0(\pi,\alpha)+\lambda (U_{n,0}(\pi,\alpha)-U_0(\pi,\alpha))}\leq \mathcal{D}_{\eta}\underset{\substack{\pi\in\tilde{\Pi},\\ \alpha\in[\underline{\alpha},\bar{\alpha}]}}{\sup}\frac{\left|U_{n,0}(\pi,\alpha)-U_0(\pi,\alpha)\right|}{1+\lambda (H_{n,0}(\pi)-H_0(\pi))},\quad\lambda=\lambda(n,\pi,\alpha)\in(0,1).
\end{aligned}
\end{equation*}
}\noindent
Here, \(H_{n,0}(\pi)=P_{n}\frac{\mathbf{1}_{\{A=\pi(X)\}}}{f_{0}(A|X)}\) and \(H_0(\pi)=\mathbb{E}_{\mathbb{P}_{0}}\big[\frac{\mathbf{1}_{\{A=\pi(X)\}}}{f_{0}(A|X)}\big]=1\). From Eq. \eqref{eqt:prob_bound of sample average no Y}, we have: for \(n\geq (a+\sqrt{a^{2}+2b})^{2}\) where \(a=\frac{c\sqrt{\operatorname{VC}(\tilde{\Pi})}}{\underline{f}}+2\sqrt{\big(\frac{2e}{\underline{f}}+\frac{4e}{\underline{f}^{2}}\big)\ln\big(\frac{2}{\delta}\big)}\) and \(b=\frac{4\ln\big(\frac{2}{\delta}\big)}{\underline{f}}\), we conclude: with probability at least \(1-\delta\), \(\frac{1}{1+\lambda (H_{n,0}(\pi)-H_0(\pi))}\leq 2\).
In addition, denote \(\bigtriangleup_{n}(\tilde{\Pi})=\underset{\substack{\pi\in\tilde{\Pi},\\ \alpha\in[\underline{\alpha},\bar{\alpha}]}}{\sup}|U_{n,0}(\pi,\alpha)-U_0(\pi,\alpha)|\). We have \(\mathbb{E}_{\mathbb{P}_{0}}[\bigtriangleup_{n}(\tilde{\Pi})]\leq\frac{1}{\underline{f}}\). In addition, standard computations give that \(\sigma^{2}(\mathcal{G})=\mathcal{B}(\mathcal{G})=\frac{1}{\underline{f}}\). As a result, applying Lemma \ref{lemma:Talagrand} gives
\begin{equation*}
\begin{aligned}
\mathbb{P}_{0}\left\{\bigtriangleup_{n}(\tilde{\Pi})-\mathbb{E}_{\mathbb{P}_{0}}[\bigtriangleup_{n}(\tilde{\Pi})]\geq \xi\right\}\leq 2\exp\left(-\frac{n\xi^{2}}{\frac{8e}{\underline{f}}+\frac{16e}{\underline{f}^{2}}+\frac{4\xi}{\underline{f}}}\right),
\end{aligned}
\end{equation*}
implying that we have: with probability at least \(1-2\delta\),
{\small
\begin{equation*}
\begin{aligned}
&\sup_{\substack{\pi\in\tilde{\Pi},\\ \alpha\in[\underline\alpha,\bar\alpha]}}\alpha\left|\ln  P_n\left[\frac{\mathbf 1\{A=\pi(X)\}e^{-Y/\alpha}}{f_0(A|X)}\right]-\ln  \mathbb{E}_{\mathbb{P}_{0}}\left[\frac{\mathbf 1\{A=\pi(X)\}e^{-Y/\alpha}}{f_0(A|X)}\right]\right|\\
&\leq 2\mathcal{D}_{\eta}\left(\frac{c}{\underline{f}}\sqrt{\frac{2\mathrm{VC}(\tilde{\Pi})}{n}}+\frac{4\ln\big(\frac{2}{\delta}\big)}{n\underline{f}}+2\sqrt{\frac{1}{n}\bigg(\frac{2e}{\underline{f}}+\frac{4e}{\underline{f}^{2}}\bigg)\ln\big(\frac{2}{\delta}\big)}\right).
\end{aligned}    
\end{equation*}
}\noindent
\end{proof}

\begin{proof}{Proof of Theorem \ref{thm:holdout result}} \ 
Define \(\hat{\phi}_{N}^{u}(\pi,\alpha)=-\alpha\ln\frac{P_{N}^{u}\frac{\mathbf{1}_{\{A=\pi(X)\}}e^{-\frac{Y}{\alpha}}}{\hat{f}_{0}(A|X)}}{P_{N}^{u}\frac{\mathbf{1}_{\{A=\pi(X)\}}}{\hat{f}_{0}(A|X)}}-\alpha\eta\), where \(u\in\{\mathrm{train},\mathrm{val}\}\), and recall that \(\hat{\pi}_{N,k}^{\eta;\mathrm{train}}\in\underset{\pi\in\Pi_{k}}{\arg\max}\underset{\alpha\in[\underline{\alpha},\bar{\alpha}]}{\sup}\;\hat{\phi}_{N}^{\mathrm{train}}(\pi,\alpha)\) is the exact empirical optimizer. Let \(\tilde{\pi}_{N,k}^{\eta;\mathrm{train}}\in\Pi_{k}\) denote the policy returned by the numerical training algorithm, satisfying \(\hat{\mathcal V}_{N}^{\eta;\mathrm{train}}\left(\hat{\pi}_{N,k}^{\eta;\mathrm{train}}\right)-\hat{\mathcal V}_{N}^{\eta;\mathrm{train}}\left(\tilde{\pi}_{N,k}^{\eta;\mathrm{train}}\right)\leq \mathcal E_{k,N}^{\mathrm{opt}}\). The penalized validation scores and the selected index for these computed candidates are
\begin{equation*}
\hat Q_{N,k}^{\eta}
=
\hat{\mathcal V}_{N}^{\eta;\mathrm{val}}
\left(\tilde{\pi}_{N,k}^{\eta;\mathrm{train}}\right)
-\tau^\eta(N,k),
\qquad
\hat k_N\in
\underset{k\in\mathcal K_N}{\arg\max}\;
\hat Q_{N,k}^{\eta}.
\end{equation*}
For any fixed \(k\in\mathcal K_N\), we can decompose the population performance loss of the selected policy as follows:
\begin{subequations}
\begin{align}
&\underset{\pi\in\Pi}{\max}\;\underset{\mathbb{P}\in\mathcal{U}_{\mathbb{P}_{0}}(\eta)}{\inf}\;\mathbb{E}_{\mathbb{P}}[Y(\pi(X))]-\underset{\mathbb{P}\in\mathcal{U}_{\mathbb{P}_{0}}(\eta)}{\inf}\;\mathbb{E}_{\mathbb{P}}[Y(\tilde{\pi}_{N,\hat{k}_{N}}^{\eta;\mathrm{train}}(X))]\nonumber\\
&=\underbrace{\underset{\pi\in\Pi}{\max}\;\underset{\mathbb{P}\in\mathcal{U}_{\mathbb{P}_{0}}(\eta)}{\inf}\;\mathbb{E}_{\mathbb{P}}[Y(\pi(X))]-\underset{\pi\in\Pi_{k}}{\max}\;\underset{\mathbb{P}\in\mathcal{U}_{\mathbb{P}_{0}}(\eta)}{\inf}\;\mathbb{E}_{\mathbb{P}}[Y(\pi(X))]}_{\mathcal V^\eta(\pi_{\mathrm{DRO}}^{\ast;\eta})-\mathcal V^\eta(\pi_k^{\ast,\eta})=\mathcal{E}_{k}^{\eta}}\label{eqt:decomposition 1 holdout}\\
&\quad+\underbrace{\underset{\pi\in\Pi_{k}}{\max}\;\underset{\mathbb{P}\in\mathcal{U}_{\mathbb{P}_{0}}(\eta)}{\inf}\;\mathbb{E}_{\mathbb{P}}[Y(\pi(X))]-\underset{\mathbb{P}\in\mathcal{U}_{\mathbb{P}_{0}}(\eta)}{\inf}\;\mathbb{E}_{\mathbb{P}}[Y(\tilde{\pi}_{N,\hat{k}_{N}}^{\eta;\mathrm{train}}(X))]}_{\mathcal V^\eta(\pi_k^{\ast,\eta})-\mathcal V^\eta(\tilde{\pi}_{N,\hat{k}_{N}}^{\eta;\mathrm{train}})}.\label{eqt:decomposition 2 holdout}
\end{align}
\end{subequations}

\paragraph{Study of Eq. \eqref{eqt:decomposition 2 holdout}} We further decompose Eq. \eqref{eqt:decomposition 2 holdout} as follows:
\begin{subequations}
\begin{align}
\text{Eq. \eqref{eqt:decomposition 2 holdout}}&=\underset{\pi\in\Pi_{k}}{\max}\;\underset{\mathbb{P}\in\mathcal{U}_{\mathbb{P}_{0}}(\eta)}{\inf}\;\mathbb{E}_{\mathbb{P}}[Y(\pi(X))]-\underset{\mathbb{P}\in\mathcal{U}_{\mathbb{P}_{0}}(\eta)}{\inf}\;\mathbb{E}_{\mathbb{P}}[Y(\tilde{\pi}_{N,\hat{k}_{N}}^{\eta;\mathrm{train}}(X))]\nonumber\\
&=\mathcal V^\eta(\pi_k^{\ast,\eta})-\mathcal V^\eta\left(\tilde\pi_{N,\hat k_N}^{\eta;\mathrm{train}}\right)\nonumber\\
&=\mathcal V^\eta(\pi_k^{\ast,\eta})-\hat Q_{N,\hat k_N}^{\eta}\label{eqt:decomp 1 holdout}\\
&\quad+\hat Q_{N,\hat k_N}^{\eta}-\mathcal V^\eta\left(\tilde\pi_{N,\hat k_N}^{\eta;\mathrm{train}}\right).\label{eqt:decomp 2 holdout}
\end{align}
\end{subequations}

\paragraph{Case 1: Bounding Eq.~\eqref{eqt:decomp 1 holdout}.} By the penalized selection rule and the approximate empirical optimality condition, we obtain
{\small
\begin{align}
\mathrm{Eq.}\,\eqref{eqt:decomp 1 holdout}
\le{}&\sup_{\alpha\in[\underline\alpha,\bar\alpha]}\left|\alpha\ln P_N^{\mathrm{val}}\left[\frac{\mathbf1_{\{A=\tilde\pi_{N,k}^{\eta;\mathrm{train}}(X)\}}}{\hat f_0(A|X)}\right]-\alpha\ln P_N^{\mathrm{val}}\left[\frac{\mathbf1_{\{A=\tilde\pi_{N,k}^{\eta;\mathrm{train}}(X)\}}}{f_0(A|X)}\right]\right|\label{eqt:temp bound holdout normalized 1}\\
&+\sup_{\alpha\in[\underline\alpha,\bar\alpha]}\left|\alpha\ln P_N^{\mathrm{val}}\left[\frac{\mathbf1_{\{A=\tilde\pi_{N,k}^{\eta;\mathrm{train}}(X)\}}}{f_0(A|X)}\right]-\alpha\ln\mathbb E_{\mathbb P_0}\left[\frac{\mathbf1_{\{A=\tilde\pi_{N,k}^{\eta;\mathrm{train}}(X)\}}}{f_0(A|X)}\right]\right|\label{eqt:temp bound holdout normalized 2}\\
&+\sup_{\alpha\in[\underline\alpha,\bar\alpha]}\left|\alpha\ln P_N^{\mathrm{val}}\left[\frac{\mathbf1_{\{A=\tilde\pi_{N,k}^{\eta;\mathrm{train}}(X)\}}e^{-Y/\alpha}}{f_0(A|X)}\right]-\alpha\ln P_N^{\mathrm{val}}\left[\frac{\mathbf1_{\{A=\tilde\pi_{N,k}^{\eta;\mathrm{train}}(X)\}}e^{-Y/\alpha}}{\hat f_0(A|X)}\right]\right|\label{eqt:temp bound holdout 1-added}\\
&+\sup_{\alpha\in[\underline\alpha,\bar\alpha]}\left|\alpha\ln P_N^{\mathrm{val}}\left[\frac{\mathbf1_{\{A=\tilde\pi_{N,k}^{\eta;\mathrm{train}}(X)\}}e^{-Y/\alpha}}{f_0(A|X)}\right]-\alpha\ln\mathbb E_{\mathbb P_0}\left[e^{-Y(\tilde\pi_{N,k}^{\eta;\mathrm{train}}(X))/\alpha}\right]\right|\label{eqt:temp bound holdout 1}\\
&+\sup_{\alpha\in[\underline\alpha,\bar\alpha]}\left|\alpha\ln P_N^{\mathrm{train}}\left[\frac{\mathbf1_{\{A=\pi_k^{\ast,\eta}(X)\}}e^{-Y/\alpha}}{f_0(A|X)}\right]-\alpha\ln P_N^{\mathrm{train}}\left[\frac{\mathbf1_{\{A=\pi_k^{\ast,\eta}(X)\}}e^{-Y/\alpha}}{\hat f_0(A|X)}\right]\right|\label{eqt:temp bound holdout 2-added}\\
&+\sup_{\alpha\in[\underline\alpha,\bar\alpha]}\left|\alpha\ln P_N^{\mathrm{train}}\left[\frac{\mathbf1_{\{A=\pi_k^{\ast,\eta}(X)\}}e^{-Y/\alpha}}{f_0(A|X)}\right]-\alpha\ln\mathbb E_{\mathbb P_0}\left[e^{-Y(\pi_k^{\ast,\eta}(X))/\alpha}\right]\right|\label{eqt:temp bound holdout 2}\\
&+\sup_{\alpha\in[\underline\alpha,\bar\alpha]}\left|\alpha\ln P_N^{\mathrm{train}}\left[\frac{\mathbf1_{\{A=\tilde\pi_{N,k}^{\eta;\mathrm{train}}(X)\}}e^{-Y/\alpha}}{f_0(A|X)}\right]-\alpha\ln P_N^{\mathrm{train}}\left[\frac{\mathbf1_{\{A=\tilde\pi_{N,k}^{\eta;\mathrm{train}}(X)\}}e^{-Y/\alpha}}{\hat f_0(A|X)}\right]\right|\label{eqt:temp bound holdout 3-added}\\
&+\sup_{\alpha\in[\underline\alpha,\bar\alpha]}\left|\alpha\ln P_N^{\mathrm{train}}\left[\frac{\mathbf1_{\{A=\tilde\pi_{N,k}^{\eta;\mathrm{train}}(X)\}}e^{-Y/\alpha}}{f_0(A|X)}\right]-\alpha\ln\mathbb E_{\mathbb P_0}\left[e^{-Y(\tilde\pi_{N,k}^{\eta;\mathrm{train}}(X))/\alpha}\right]\right|\label{eqt:temp bound holdout 3}\\
&+\sup_{\alpha\in[\underline\alpha,\bar\alpha]}\alpha\left|\ln P_N^{\mathrm{train}}\left[\frac{\mathbf1_{\{A=\pi_k^{\ast,\eta}(X)\}}}{\hat f_0(A|X)}\right]-\ln P_N^{\mathrm{train}}\left[\frac{\mathbf1_{\{A=\pi_k^{\ast,\eta}(X)\}}}{f_0(A|X)}\right]\right|\label{eqt:temp bound holdout normalized 3}\\
&+\sup_{\alpha\in[\underline\alpha,\bar\alpha]}\alpha\left|\ln P_N^{\mathrm{train}}\left[\frac{\mathbf1_{\{A=\pi_k^{\ast,\eta}(X)\}}}{f_0(A|X)}\right]-\ln \mathbb{E}_{\mathbb{P}_{0}}\left[\frac{\mathbf1_{\{A=\pi_k^{\ast,\eta}(X)\}}}{f_0(A|X)}\right]\right|\label{eqt:temp bound holdout normalized 4}\\
&+\sup_{\alpha\in[\underline\alpha,\bar\alpha]}\alpha\left|\ln P_N^{\mathrm{train}}\left[\frac{\mathbf1_{\{A=\tilde\pi_{N,k}^{\eta;\mathrm{train}}(X)\}}}{\hat f_0(A|X)}\right]-\ln P_N^{\mathrm{train}}\left[\frac{\mathbf1_{\{A=\tilde\pi_{N,k}^{\eta;\mathrm{train}}(X)\}}}{f_0(A|X)}\right]\right|\label{eqt:temp bound holdout normalized 5}\\
&+\sup_{\alpha\in[\underline\alpha,\bar\alpha]}\alpha\left|\ln P_N^{\mathrm{train}}\left[\frac{\mathbf1_{\{A=\tilde\pi_{N,k}^{\eta;\mathrm{train}}(X)\}}}{f_0(A|X)}\right]-\ln \mathbb{E}_{\mathbb{P}_{0}}\left[\frac{\mathbf1_{\{A=\tilde\pi_{N,k}^{\eta;\mathrm{train}}(X)\}}}{f_0(A|X)}\right]\right|+\tau^\eta(N,k)+\mathcal E_{k,N}^{\mathrm{opt}}.\label{eqt:temp bound holdout normalized 6}
\end{align}
}\noindent

Denote \(\Delta_{k}^{u;\mathrm{prob}}=\underset{\pi\in\Pi_k}{\sup}\left|P_N^u\left[\frac{\mathbf1_{\{A=\pi(X)\}}}{f_0(A|X)}\right]-1\right|\) and \(\Delta_{k}^{u;\mathrm{Y}}=\underset{\pi\in\Pi_k}{\sup}\left|P_N^u\left[\frac{\mathbf1_{\{A=\pi(X)\}e^{-Y/\alpha}}}{f_0(A|X)}\right]-\mathbb{E}_{\mathbb{P}_{0}}\left[\frac{\mathbf1_{\{A=\pi(X)\}e^{-Y/\alpha}}}{f_0(A|X)}\right]\right|\) for any fixed $k\in\mathcal K_N$ and $u\in\{\mathrm{train},\mathrm{val}\}$. Define also \(E_f:=\left\{\|\hat f_0-f_0\|_\infty\le\operatorname{Rate}_{f_0}(N^{\mathrm{train}},\delta) \right\}\). To start with, let us consider \(\mathbb{P}_{0}\left\{(\Delta_{k}^{u;\mathrm{prob}}-\mathbb{E}_{\mathbb{P}_{0}}[\Delta_{k}^{u;\mathrm{prob}}])\geq\xi\right\}\). By Lemma \ref{lemma:Talagrand}, we have
{\small
\begin{equation*}
\begin{aligned}
&\mathbb{P}_{0}\left\{(\Delta_{k}^{u;\mathrm{prob}}-\mathbb{E}_{\mathbb{P}_{0}}[\Delta_{k}^{u;\mathrm{prob}}])\geq\xi\right\}\leq \mathbb{P}_{0}\left\{(\Delta_{k}^{u;\mathrm{prob}}-\mathbb{E}_{\mathbb{P}_{0}}[\Delta_{k}^{u;\mathrm{prob}}])\geq\xi\right\}\\
&\leq 2\mathbb{P}_{0}\left\{(\Delta_{k}^{u;\mathrm{prob}}-\mathbb{E}_{\mathbb{P}_{0}}[\Delta_{k}^{u;\mathrm{prob}}])\geq\xi\right\}=2\exp\left(-\frac{N^{u}\xi^{2}}{\frac{8e}{\underline{f}}+\frac{16e}{\underline{f}^{2}}+\frac{4\xi}{\underline{f}}}\right).
\end{aligned}
\end{equation*}
}\noindent
As a result, with the nest sieve class, we have: with probability at least \(1-\delta\),
\begin{equation}
\begin{aligned}\label{eqt:cond_N for bound_prob}
\underset{\pi\in\Pi_k}{\sup}\left|P_N^u\left[\frac{\mathbf1_{\{A=\pi(X)\}}}{f_0(A|X)}\right]-1\right|\leq\frac{c}{\underline{f}}\sqrt{\frac{V_{k}}{N^{u}}}+\frac{\frac{4}{\underline{f}}\ln\big(\frac{2}{\delta}\big)}{N^{u}}+2\sqrt{\frac{\big(\frac{2e}{\underline{f}}+\frac{4e}{\underline{f}^{2}}\big)\ln\big(\frac{2}{\delta}\big)}{N^{u}}}.
\end{aligned}
\end{equation}
Similarly, we also have: with the nest sieve class and probability at least \(1-\delta\), 
\begin{equation}
\begin{aligned}\label{eqt:cond_N for general case}
\underset{\pi\in\Pi_k}{\sup}\left|P_N^u\left[\frac{\mathbf1_{\{A=\pi(X)\}e^{-Y/\alpha}}}{f_0(A|X)}\right]-\mathbb{E}_{\mathbb{P}_{0}}\left[\frac{\mathbf1_{\{A=\pi(X)\}e^{-Y/\alpha}}}{f_0(A|X)}\right]\right|\leq\frac{c}{\underline{f}}\sqrt{\frac{2V_{k}}{N^{u}}}+\frac{\frac{4}{\underline{f}}\ln\big(\frac{2}{\delta}\big)}{N^{u}}+2\sqrt{\frac{\big(\frac{2e}{\underline{f}}+\frac{4e}{\underline{f}^{2}}\big)\ln\big(\frac{2}{\delta}\big)}{N^{u}}}.
\end{aligned}
\end{equation}
Note that the upper bound in Eq. \eqref{eqt:cond_N for bound_prob} is less than the upper bound in Eq. \eqref{eqt:cond_N for general case}. In addition, for each fixed $k\in\mathcal K_N$, apply the bounds in Eqs.~\eqref{eqt:cond_N for bound_prob}--\eqref{eqt:cond_N for general case} with failure probability $\delta/|\mathcal K_N|$. A union bound over $k\in\mathcal K_N$ and $u\in\{\mathrm{train},\mathrm{val}\}$ shows that the four empirical-process bounds hold simultaneously for all $k\in\mathcal K_N$ with probability at least $1-4\delta$, with $\log(2/\delta)$ replaced by $\log(2|\mathcal K_N|/\delta)$. Intersecting this event with the common propensity-estimation event $E_f$, we obtain the Case 1 bound simultaneously for all $k\in\mathcal K_N$ with probability at least $1-5\delta$.

We now determine the sample-size condition: how large \(N\) is such that
{\small
\begin{align}
&\text{with probability at least \(1-\delta\),} \quad
\left| P_N^\mu \left[ \frac{\mathbf{1}_{\{A=\pi(X)\}}}{f_0(A|X)} \right] - 1 \right| \le \frac{1}{2} \quad \text{for any } \pi \in \Pi_k,\; k \in \mathcal{K}_N. \label{eqt:event prob_u}
\end{align}
}\noindent
If want both the right hand sides in Eqs. \eqref{eqt:cond_N for bound_prob} and \eqref{eqt:cond_N for general case} to be less than or equal to \(\frac{1}{2}\), then we should choose \(N^{u}\geq(\alpha^{u}+\sqrt{(\alpha^{u})^{2}+2\beta^{u}})^{2}\), where \(\alpha^{u}=\frac{c}{\underline{f}}\sqrt{2V_{k}}+2\sqrt{\big(\frac{2e}{\underline{f}}+\frac{4e}{\underline{f}^{2}}\big)\ln\big(\frac{2}{\delta}\big)}\) and \(\beta^{u}=\frac{4\ln\big(\frac{2}{\delta}\big)}{\underline{f}}\). To ensure we have a union upper bound of $\frac{1}{2}$ for any \(\pi \in \Pi_k,\;k\in\mathcal{K}_N\), let's consider \(\mathbb{P}_{0}\left\{\underset{k\in\mathcal{K}_{N}}{\max}(\Delta_{k}^{u;\mathrm{prob}}-\mathbb{E}_{\mathbb{P}_{0}}[\Delta_{k}^{u;\mathrm{prob}}])\geq\xi\right\}\). Standard computations suggest that the sample-size condition $N\ge N_{\mathrm{C}}(N, \delta):=\max\big\{(a(x)+\sqrt{a(x)^{2}+2b(x)})^{2}:x=\ell,1-\ell\big\}$ where \(a(x)=\frac{c}{\underline{f}}\sqrt{\frac{2V_{k_{N}^{\mathrm{max}}}}{x}}+2\sqrt{\frac{1}{x}\big(\frac{2e}{\underline{f}}+\frac{4e}{\underline{f}^{2}}\big)\ln\big(\frac{2|\mathcal{K}_{N}|}{\delta}\big)}\) and \(b(x)=\frac{4\ln\big(\frac{2|\mathcal{K}_{N}|}{\delta}\big)}{\underline{f}x}\) ensures that Eqs. \eqref{eqt:event prob_u} holds.

We now bound the sum of Eqs.~\eqref{eqt:temp bound holdout normalized 1}\footnote{For the normalization terms, apply the same logarithmic perturbation argument in Proposition \ref{lemma:log sample bound} with the exponential factor replaced by \(1\), while keeping the original interval \([\underline\alpha,\bar\alpha]\) fixed. The corresponding Lipschitz constant is \(\bar\alpha\).\label{fn:shared}}, \eqref{eqt:temp bound holdout 1-added}, \eqref{eqt:temp bound holdout 2-added}, \eqref{eqt:temp bound holdout 3-added}, \eqref{eqt:temp bound holdout normalized 3}\footref{fn:shared}, and \eqref{eqt:temp bound holdout normalized 5}\footref{fn:shared}. Generally, it suffices to consider \(\left|\ln P_{N}^{u}\frac{\mathbf{1}_{\{A=\pi(X)\}}f(Y;\alpha)}{\hat{f}_{0}(A|X)}-\ln P_{N}^{u}\frac{\mathbf{1}_{\{A=\pi(X)\}}f(Y;\alpha)}{f_{0}(A|X)}\right|\) for any \(\pi\in\Pi_{k}\) with positive \(f(Y;\alpha)\) which is bounded below from $0$ and bounded above by some positive constant. Applying mean value theorem, for some \(\lambda=\lambda(N,\alpha,\eta)\in(0,1)\), we have: for \(N\geq N^{u}\) such that \(\operatorname{Rate}_{f_{0}}(N^{\mathrm{train}},\delta)\leq\frac{\underline{f}^{2}}{4}\), with probability at least \(1-2\delta\),
\begin{align*}
&\left|\ln P_{N}^{u}\frac{\mathbf{1}_{\{A=\pi(X)\}}f(Y;\alpha)}{\hat{f}_{0}(A|X)}-\ln P_{N}^{u}\frac{\mathbf{1}_{\{A=\pi(X)\}}f(Y;\alpha)}{f_{0}(A|X)}\right|=\frac{\left|P_{N}^{u}\frac{\mathbf{1}_{\{A=\pi(X)\}}f(Y;\alpha)}{\hat{f}_{0}(A|X)}-P_{N}^{u}\frac{\mathbf{1}_{\{A=\pi(X)\}}f(Y;\alpha)}{f_{0}(A|X)}\right|}{\lambda P_{N}^{u}\frac{\mathbf{1}_{\{A=\pi(X)\}}f(Y;\alpha)}{\hat{f}_{0}(A|X)}+(1-\lambda)P_{N}^{u}\frac{\mathbf{1}_{\{A=\pi(X)\}}f(Y;\alpha)}{f_{0}(A|X)}}\\
&\lesssim\frac{\frac{\|\hat{f}_{0}-f_{0}\|_{\infty}}{\underline{f}^{2}}}{1+\big(P_{N}^{u}\frac{\mathbf{1}_{\{A=\pi(X)\}}}{f_{0}(A|X)}-1\big)+\lambda \big(P_{N}^{u}\frac{\mathbf{1}_{\{A=\pi(X)\}}}{\hat{f}_{0}(A|X)}-P_{N}^{u}\frac{\mathbf{1}_{\{A=\pi(X)\}}}{f_{0}(A|X)}\big)}\leq\frac{4\|\hat{f}_{0}-f_{0}\|_{\infty}}{\underline{f}^{2}}\leq\frac{4\operatorname{Rate}_{f_{0}}(N^{\mathrm{train}},\delta)}{\underline{f}^{2}}.
\end{align*}
The about result is due to the events \(\|\hat{f}_{0}-f_{0}\|_{\infty}\leq\operatorname{Rate}_{f_{0}}(N^{\mathrm{train}},\delta)\) and Eq. \eqref{eqt:event prob_u} with \(u\in\{\mathrm{train},\mathrm{val}\}\) for \(N\geq N_{C}(N,\delta)\) such that \(\operatorname{Rate}_{f_{0}}(N^{\mathrm{train}},\delta)\leq\frac{\underline{f}^{2}}{4}\). To conclude, we have: for \(N\geq N_{\mathrm{C}}(N, \delta)\) such that \(\operatorname{Rate}_{f_{0}}(N^{\mathrm{train}},\delta)\leq\frac{\underline{f}^{2}}{4}\), with probability at least \(1-3\delta\), \(\text{Eq. \eqref{eqt:temp bound holdout normalized 1}+Eq. \eqref{eqt:temp bound holdout 1-added}}+\text{Eq. \eqref{eqt:temp bound holdout 2-added}}+\text{Eq. \eqref{eqt:temp bound holdout 3-added}}+\text{Eq. \eqref{eqt:temp bound holdout normalized 3}}+\text{Eq. \eqref{eqt:temp bound holdout normalized 5}}\leq \frac{(12\mathcal{D}_{\eta}+12\bar{\alpha})\operatorname{Rate}_{f_{0}}\big(N^{\mathrm{train}},\delta\big)}{\underline{f}^{2}}\). 

Next, we bound the sum of \eqref{eqt:temp bound holdout normalized 2}\footref{fn:shared}, \eqref{eqt:temp bound holdout 1}, \eqref{eqt:temp bound holdout 2}, \eqref{eqt:temp bound holdout 3}, \eqref{eqt:temp bound holdout normalized 4}\footref{fn:shared}, and \eqref{eqt:temp bound holdout normalized 6}\footref{fn:shared}. Applying the mean value theorem, for some $\lambda=\lambda(N,u,\pi,\alpha)\in(0,1)$, we have
{\small
\begin{align*}
&\left|\ln \mathbb E_{\mathbb P_0}[f(Y(\pi(X));\alpha)]-\ln P_N^u\frac{\mathbf 1_{\{A=\pi(X)\}}f(Y;\alpha)}{f_0(A| X)}\right|=\frac{\left|\mathbb E_{\mathbb P_0}\left[\frac{\mathbf 1_{\{A=\pi(X)\}}f(Y;\alpha)}{f_0(A|X)}\right]-P_N^u\frac{\mathbf 1_{\{A=\pi(X)\}}f(Y;\alpha)}{f_0(A|X)}\right|}{\lambda P_N^u\frac{\mathbf 1_{\{A=\pi(X)\}}f(Y;\alpha)}{f_0(A|X)}+(1-\lambda)\mathbb E_{\mathbb P_0}\left[\frac{\mathbf 1_{\{A=\pi(X)\}}f(Y;\alpha)}{f_0(A|X)}\right]}.
\end{align*}
}\noindent
Since $f(Y;\alpha)\geq e^{-M/\alpha}$ when $f(Y;\alpha)=e^{-Y/\alpha}$, and $f(Y;\alpha)=1$ otherwise, Eq.~\eqref{eqt:event prob_u} ensures that the denominator is bounded below by $\frac12 e^{-M/\alpha}$ when $f(Y;\alpha)=e^{-Y/\alpha}$ and $\frac12$ when $f(Y;\alpha)=1$. Consequently, applying Eqs.~\eqref{eqt:cond_N for bound_prob} and \eqref{eqt:cond_N for general case} with failure probability $\delta/|\mathcal K_N|$ for each $k\in\mathcal K_N$ and $u\in\{\mathrm{train},\mathrm{val}\}$, and taking a union bound, we obtain simultaneous control of the four empirical-process deviations over all $k\in\mathcal K_N$. We have: for $N\geq N_C(N,\delta)$, with probability at least \(1-2\delta\),
{\small
\begin{equation*}
\resizebox{\textwidth}{!}{$
\begin{aligned}
&\left|\ln \mathbb E_{\mathbb P_0}[f(Y(\pi(X));\alpha)]-\ln P_N^u\frac{\mathbf 1_{\{A=\pi(X)\}}f(Y;\alpha)}{f_0(A|X)}\right|\leq
2\begin{cases}
e^{M/\alpha}\left[\frac{c}{\underline f}\sqrt{\frac{2V_k}{N^u}}+\frac{4\ln\big(\frac{2|\mathcal K_N|}{\delta}\big)}{N^u\underline f}+2\sqrt{\frac{\big(\frac{2e}{\underline f}+\frac{4e}{\underline f^2}\big)\ln\big(\frac{2|\mathcal K_N|}{\delta}\big)}{N^u}}\right],
& f(Y;\alpha)=e^{-Y/\alpha},\\
\frac{c}{\underline f}\sqrt{\frac{V_k}{N^u}}+\frac{4\ln\big(\frac{2|\mathcal K_N|}{\delta}\big)}{N^u\underline f}+2\sqrt{\frac{\big(\frac{2e}{\underline f}+\frac{4e}{\underline f^2}\big)\ln\big(\frac{2|\mathcal K_N|}{\delta}\big)}{N^u}},
& f(Y;\alpha)=1.
\end{cases}
\end{aligned}
$}
\end{equation*}
}\noindent
Consequently, for $N\geq N_C(N,\delta)$, these bounds also ensure Eq.~\eqref{eqt:event prob_u}, with probability at least $1-4\delta$, the following holds simultaneously for all $k\in\mathcal K_N$\footnote{The total failure probability is $4\delta$, corresponding to two empirical-process bounds on each of the training and validation samples. The uniform denominator bound in Eq.~\eqref{eqt:event prob_u} follows from these same events under $N\geq N_C(N,\delta)$ and therefore incurs no additional failure probability.}:
{\small
\begin{equation*}
\begin{aligned}
&\text{Eq. \eqref{eqt:temp bound holdout normalized 2}
+ Eq. \eqref{eqt:temp bound holdout 1}+ Eq. \eqref{eqt:temp bound holdout 2}+ Eq. \eqref{eqt:temp bound holdout 3}}+\text{Eq. \eqref{eqt:temp bound holdout normalized 4}+ Eq. \eqref{eqt:temp bound holdout normalized 6}}\\
&\leq
2\bar{\alpha}\left(
\frac{c}{\underline{f}}\sqrt{\frac{V_k}{\ell N}}
+\frac{4\ln\big(\frac{2|\mathcal K_N|}{\delta}\big)}
{\ell N\underline{f}}
+2\sqrt{
\frac{
\big(\frac{2e}{\underline{f}}+\frac{4e}{\underline{f}^{2}}\big)
\ln\big(\frac{2|\mathcal K_N|}{\delta}\big)}
{\ell N}}
\right)\\
&\quad+
2\mathcal D_\eta\left(
\frac{c}{\underline{f}}\sqrt{\frac{2V_k}{\ell N}}
+\frac{4\ln\big(\frac{2|\mathcal K_N|}{\delta}\big)}
{\ell N\underline{f}}
+2\sqrt{
\frac{
\big(\frac{2e}{\underline{f}}+\frac{4e}{\underline{f}^{2}}\big)
\ln\big(\frac{2|\mathcal K_N|}{\delta}\big)}
{\ell N}}
\right)\\
&\quad+
4\bar{\alpha}\left(
\frac{c}{\underline{f}}\sqrt{\frac{V_k}{(1-\ell)N}}
+\frac{4\ln\big(\frac{2|\mathcal K_N|}{\delta}\big)}
{(1-\ell)N\underline{f}}
+2\sqrt{
\frac{
\big(\frac{2e}{\underline{f}}+\frac{4e}{\underline{f}^{2}}\big)
\ln\big(\frac{2|\mathcal K_N|}{\delta}\big)}
{(1-\ell)N}}
\right)\\
&\quad+
4\mathcal D_\eta\left(
\frac{c}{\underline{f}}\sqrt{\frac{2V_k}{(1-\ell)N}}
+\frac{4\ln\big(\frac{2|\mathcal K_N|}{\delta}\big)}
{(1-\ell)N\underline{f}}
+2\sqrt{
\frac{
\big(\frac{2e}{\underline{f}}+\frac{4e}{\underline{f}^{2}}\big)
\ln\big(\frac{2|\mathcal K_N|}{\delta}\big)}
{(1-\ell)N}}
\right)+\tau^\eta(N,k)+\mathcal E_{k,N}^{\mathrm{opt}}.
\end{aligned}
\end{equation*}
}\noindent

Denoting $\mathcal Q(\ell)=\ell^{-1}(2e/\underline f+4e/\underline f^2)$, we therefore obtain, for \(N\geq N_{C}(N,\delta)\) such that \(\operatorname{Rate}_{f_{0}}(N^{\mathrm{train}},\delta)\leq \frac{\underline{f}^{2}}{4}\), with probability at least $1-5\delta$,
{\small
\begin{equation*}
\resizebox{\textwidth}{!}{$
\begin{aligned}
\text{Eq. \eqref{eqt:decomp 1 holdout}}\leq&\frac{(12\mathcal{D}_{\eta}+12\bar{\alpha})\operatorname{Rate}_{f_{0}}\big(N^{\mathrm{train}},\delta\big)}{\underline{f}^{2}}+\left(\frac{2\bar{\alpha}+2\sqrt{2}\mathcal{D}_{\eta}}{\sqrt{\ell}}+\frac{4\bar{\alpha}+4\sqrt{2}\mathcal{D}_{\eta}}{\sqrt{1-\ell}}\right)\frac{c}{\underline{f}}\sqrt{\frac{\operatorname{VC}(\Pi_{k})}{N}}\\
&+\left(\frac{2\bar{\alpha}+2\mathcal{D}_{\eta}}{\ell}+\frac{4\bar{\alpha}+4\mathcal{D}_{\eta}}{1-\ell}\right)\frac{4\ln\big(\frac{2|\mathcal{K}_{N}|}{\delta}\big)}{N\underline{f}}+\left((4\bar{\alpha}+4\mathcal{D}_{\eta})\sqrt{\mathcal{Q}(\ell)}+(8\bar{\alpha}+8\mathcal{D}_{\eta})\sqrt{\mathcal{Q}(1-\ell)}\right)\sqrt{\frac{\ln\big(\frac{2|\mathcal{K}_{N}|}{\delta}\big)}{N}}+\tau^{\eta}(N,k)+\mathcal E_{k,N}^{\mathrm{opt}}.
\end{aligned}
$}
\end{equation*}
}\noindent
\paragraph{Case 2: Bounding Eq.~\eqref{eqt:decomp 2 holdout}.} For simplicity, let's denote $r_N=\operatorname{Rate}_{f_0}(N^{\mathrm{train}},\delta)$. Note that $N$ is chosen such that $r_N\le\underline f^2/4$. Let's define \(U_N(\pi,\alpha)=P_N^{\mathrm{val}}\left[\frac{\mathbf1_{\{A=\pi(X)\}}e^{-Y/\alpha}}{\hat f_0(A|X)}\right]\), \(U(\pi,\alpha)=\mathbb E_{\mathbb P_0}\left[\frac{\mathbf1_{\{A=\pi(X)\}}e^{-Y/\alpha}}{\hat f_0(A|X)}\mid\mathcal F^{\mathrm{train}}\right]\), \(U_0(\pi,\alpha)=\mathbb E_{\mathbb P_0}\left[\frac{\mathbf1_{\{A=\pi(X)\}}e^{-Y/\alpha}}{f_0(A|X)}\right]\), \(H_N(\pi)=P_N^{\mathrm{val}}\left[\frac{\mathbf1_{\{A=\pi(X)\}}}{\hat f_0(A|X)}\right]\), \(H(\pi)=\mathbb E_{\mathbb P_0}\left[\frac{\mathbf1_{\{A=\pi(X)\}}}{\hat f_0(A|X)}\mid\mathcal F^{\mathrm{train}}\right]\) for any policy $\pi$. Note that
{\small
\begin{align}
&\text{Eq.~\eqref{eqt:decomp 2 holdout}}\nonumber\\
&\leq\sup_{\alpha\in[\underline\alpha,\bar\alpha]}\alpha\left|\ln P_N^{\mathrm{val}}\left[\frac{\mathbf1_{\{A=\tilde\pi_{N,\hat{k}_{N}}^{\eta;\mathrm{train}}(X)\}}}{\hat{f}_0(A|X)}\right]-\ln \mathbb{E}_{\mathbb{P}_{0}}\left[\frac{\mathbf1_{\{A=\tilde\pi_{N,\hat{k}_{N}}^{\eta;\mathrm{train}}(X)\}}}{f_0(A|X)}\right]\right|\nonumber\\
&\quad+\sup_{\alpha\in[\underline\alpha,\bar\alpha]}\alpha\left|\ln P_N^{\mathrm{val}}\left[\frac{\mathbf1_{\{A=\tilde\pi_{N,\hat{k}_{N}}^{\eta;\mathrm{train}}(X)\}}e^{-Y/\alpha}}{\hat{f}_0(A|X)}\right]-\ln \mathbb{E}_{\mathbb{P}_{0}}\left[\frac{\mathbf1_{\{A=\tilde\pi_{N,\hat{k}_{N}}^{\eta;\mathrm{train}}(X)\}}e^{-Y/\alpha}}{f_0(A|X)}\right]\right|-\tau^\eta(N,\hat{k}_{N})\\
&=\sup_{\alpha\in[\underline\alpha,\bar\alpha]}\alpha\left|\ln H_N(\tilde\pi_{N,\hat{k}_{N}}^{\eta;\mathrm{train}})-\ln \mathbb{E}_{\mathbb{P}_{0}}\left[\frac{\mathbf1_{\{A=\tilde\pi_{N,\hat{k}_{N}}^{\eta;\mathrm{train}}(X)\}}}{f_0(A|X)}\right]\right|\nonumber\\
&\quad+\sup_{\alpha\in[\underline\alpha,\bar\alpha]}\alpha\left|\ln U_N(\tilde\pi_{N,\hat{k}_{N}}^{\eta;\mathrm{train}},\alpha)-\ln U_0(\tilde\pi_{N,\hat{k}_{N}}^{\eta;\mathrm{train}},\alpha)\right|-\tau^\eta(N,\hat{k}_{N})\nonumber\\
&\leq\bar{\alpha} \frac{\left|H_N(\tilde\pi_{N,\hat{k}_{N}}^{\eta;\mathrm{train}})-H(\tilde\pi_{N,\hat{k}_{N}}^{\eta;\mathrm{train}})\right|}{|1+\bar{\lambda}(H_N(\tilde\pi_{N,\hat{k}_{N}}^{\eta;\mathrm{train}})-1)|}+\bar{\alpha} \frac{\left|H(\tilde\pi_{N,\hat{k}_{N}}^{\eta;\mathrm{train}})-1\right|}{|1+\bar{\lambda}(H_N(\tilde\pi_{N,\hat{k}_{N}}^{\eta;\mathrm{train}})-1)|}\nonumber\\
&\quad+\mathcal{D}_{\eta}\frac{\left|U_N(\tilde\pi_{N,\hat{k}_{N}}^{\eta;\mathrm{train}},\alpha)-U(\tilde\pi_{N,\hat{k}_{N}}^{\eta;\mathrm{train}},\alpha)\right|}{|1+\tilde{\lambda}(H_N(\tilde\pi_{N,\hat{k}_{N}}^{\eta;\mathrm{train}})-1)|}+\mathcal{D}_{\eta}\frac{\left|U(\tilde\pi_{N,\hat{k}_{N}}^{\eta;\mathrm{train}},\alpha)-U_0(\tilde\pi_{N,\hat{k}_{N}}^{\eta;\mathrm{train}},\alpha)\right|}{|1+\tilde{\lambda}(H_N(\tilde\pi_{N,\hat{k}_{N}}^{\eta;\mathrm{train}})-1)|}-\tau^\eta(N,\hat{k}_{N})\nonumber\\
&\leq\bar{\alpha}\frac{\mathbb{E}_{\mathbb{P}_{0}}[Z_{N,H}^{k_N^{\max}}|\mathcal{F}^{train}]}{|1+\bar{\lambda}(H_N(\tilde\pi_{N,\hat{k}_{N}}^{\eta;\mathrm{train}})-1)|}+\bar{\alpha} \frac{\left|H(\tilde\pi_{N,\hat{k}_{N}}^{\eta;\mathrm{train}})-1\right|}{|1+\bar{\lambda}(H_N(\tilde\pi_{N,\hat{k}_{N}}^{\eta;\mathrm{train}})-1)|}\label{eqt:case 2 bound 1}\\
&\quad+\bar{\alpha}\frac{|(Z_{N,H}^{k}-\mathbb{E}_{\mathbb{P}_{0}}[Z_{N,H}^{k}|\mathcal{F}^{train}])|_{k=\hat{k}_{N}}|}{|1+\bar{\lambda}(H_N(\tilde\pi_{N,\hat{k}_{N}}^{\eta;\mathrm{train}})-1)|}\label{eqt:case 2 bound 2}\\
&\quad+\mathcal{D}_{\eta}\frac{\mathbb{E}_{\mathbb{P}_{0}}[Z_{N,U}^{k_{N}^{\max}}|\mathcal{F}^{train}]}{|1+\tilde{\lambda}(H_N(\tilde\pi_{N,\hat{k}_{N}}^{\eta;\mathrm{train}})-1)|}+\mathcal{D}_{\eta}\frac{\left|U(\tilde\pi_{N,\hat{k}_{N}}^{\eta;\mathrm{train}},\alpha)-U_0(\tilde\pi_{N,\hat{k}_{N}}^{\eta;\mathrm{train}},\alpha)\right|}{|1+\tilde{\lambda}(H_N(\tilde\pi_{N,\hat{k}_{N}}^{\eta;\mathrm{train}})-1)|}\label{eqt:case 2 bound 3}\\
&\quad+\mathcal{D}_{\eta}\frac{|(Z_{N,U}^{k}-\mathbb{E}_{\mathbb{P}_{0}}[Z_{N,U}^{k}|\mathcal{F}^{train}])|_{k=\hat{k}_{N}}|}{|1+\tilde{\lambda}(H_N(\tilde\pi_{N,\hat{k}_{N}}^{\eta;\mathrm{train}})-1)|}-\tau^\eta(N,\hat{k}_{N}),\label{eqt:case 2 bound 4}
\end{align}
}\noindent
where \(Z_{N,H}^{k}=\sup_{\pi\in\Pi_{k}}|H_N(\pi)-H(\pi)|\), \(Z_{N,U}^{k}=\sup_{\alpha\in[\underline{\alpha},\bar{\alpha}],\pi\in\Pi_{k}}|U_N(\pi,\alpha)-U(\pi,\alpha)|\), \(\bar{\lambda}=\bar{\lambda}(N,\alpha,\eta)\in(0,1)\), \(\tilde{\lambda}=\tilde{\lambda}(N,\alpha,\eta)\in(0,1)\). Using Proposition \ref{prop:all result}, we have
\begin{equation*}
\begin{aligned}
\mathbb{E}_{\mathbb{P}_{0}}[Z_{N,H}^{k_{N}^{\max}}|\mathcal{F}^{train}]&\le\frac{c}{\underline f}\sqrt{\frac{V_{k_{N}^{\max}}}{N\ell}},\quad\mathbb{E}_{\mathbb{P}_{0}}[Z_{N,U}^{k_{N}^{\max}}|\mathcal{F}^{train}]\le\frac{c}{\underline f}\sqrt{\frac{2 V_{k_{N}^{\max}}}{N\ell}}.
\end{aligned}
\end{equation*}
Assumptions \ref{ass:positivity} and \ref{ass:est converge} imply that, uniformly over $\pi$ and $\alpha$, with probability at least \(1-\delta\), \(|H(\pi)-1|\leq \frac{r_N}{\underline f^2}\) and \(|U(\pi,\alpha)-U_{0}(\pi,\alpha)|\leq\frac{r_{N}}{\underline{f}^{2}}\). In addition, for \(N\) such that \(\operatorname{Rate}_{f_{0}}(N,\delta)\leq\frac{\underline{f}^{2}}{4}\), \(\frac{3}{4}\leq H(\pi)\leq\frac{5}{4}\). Recall the definition of \(E_f=\{\|\hat f_0-f_0\|_\infty\le r_N\}\) and define \(E_C=\left\{\underset{k\in\mathcal K_N}{\max}\left|H_N(\tilde\pi_{N,k}^{\eta;\mathrm{train}})-H(\tilde\pi_{N,k}^{\eta;\mathrm{train}})\right|\le\frac{1}{2}\right\}\). Applying Bernstein's inequality, we have \(\mathbb{P}_{0}\{E_{C}^{c}\}=\mathbb{E}_{\mathbb{P}_{0}}[\mathbb{P}_{0}\{E_{C}^{c}|\mathcal{F}^{train}\}]\le 2|\mathcal K_N|\exp\left(-\frac{3\ell N\underline{f}^{2}}{28}\right)=:\varepsilon_N\). Thus, we have: for \(N\geq\frac{28}{3\ell\underline{f}^{2}}\ln\big(\frac{2|\mathcal{K}_{N}|}{\delta}\big)\), with probability at least \(1-\delta\), \(|H_N(\tilde\pi_{N,k}^{\eta;\mathrm{train}})-H(\tilde\pi_{N,k}^{\eta;\mathrm{train}})|\leq \frac{1}{2}\) for every $k\in\mathcal{K}_{N}$. Thus, we have \(-\frac{3}{4}\leq H_N(\tilde\pi_{N,k}^{\eta;\mathrm{train}})-1\leq\frac{3}{4}\Rightarrow\frac{1}{4}\leq 1+\bar{\lambda}(H_{N}(\tilde\pi_{N,k}^{\eta;\mathrm{train}})-1)\leq \frac{7}{4},\;\frac{1}{4}\leq 1+\bar{\lambda}(H_{N}(\tilde\pi_{N,k}^{\eta;\mathrm{train}})-1)\leq \frac{7}{4}\) for every \(k\in\mathcal{K}_{N}\), implying that \(\frac{1}{4}\leq |1+\bar{\lambda}(H_{N}(\tilde\pi_{N,k}^{\eta;\mathrm{train}})-1)|\leq \frac{7}{4}\) and \(\frac{1}{4}\leq |1+\bar{\lambda}(H_{N}(\tilde\pi_{N,k}^{\eta;\mathrm{train}})-1)|\leq \frac{7}{4}\) for every \(k\in\mathcal{K}_{N}\). As such, we conclude that: for \(N\ge\frac{28}{3\ell\underline{f}^{2}}\ln\left(\frac{2|\mathcal K_N|}{\delta}\right)\), with probability at least \(1-2\delta\), 
\begin{equation*}
\begin{aligned}
&\text{Eq. \eqref{eqt:case 2 bound 1}\(+\)Eq. \eqref{eqt:case 2 bound 3}}\leq\frac{(4\bar\alpha+4\sqrt2\mathcal D_\eta)c}{\underline f}\sqrt{\frac{V_{k_{N}^{\max}}}{N\ell}}+\frac{4(\bar{\alpha}+\mathcal{D}_{\eta})r_{N}}{\underline{f}^{2}}.
\end{aligned}
\end{equation*}
Next, we consider \(\mathbb{P}_{0}\left\{\text{Eq. \eqref{eqt:case 2 bound 2}\(+\)Eq. \eqref{eqt:case 2 bound 4}}\geq t
\right\}\), which becomes
{\small
\begin{align}
&\mathbb{P}_{0}\left\{
\bar{\alpha} \frac{|(Z_{N,H}^{k}-\mathbb{E}_{\mathbb{P}_{0}}[Z_{N,H}^{k}|\mathcal{F}^{train}])|_{k=\hat{k}_{N}}|}{|1+\bar{\lambda}(H_N(\tilde\pi_{N,\hat{k}_{N}}^{\eta;\mathrm{train}})-1)|}+\mathcal{D}_{\eta}\frac{|(Z_{N,U}^{k}-\mathbb{E}_{\mathbb{P}_{0}}[Z_{N,U}^{k}|\mathcal{F}^{train}])|_{k=\hat{k}_{N}}|}{|1+\tilde{\lambda}(H_N(\tilde\pi_{N,\hat{k}_{N}}^{\eta;\mathrm{train}})-1)|}\geq t+\tau^{\eta}(N,\hat{k}_{N})
\right\}\label{eqt:sum tail upper bound target}\\
&\scalebox{1}{$\leq\mathbb{P}_{0}\left\{
\bar{\alpha} \frac{|(Z_{N,H}^{k}-\mathbb{E}_{\mathbb{P}_{0}}[Z_{N,H}^{k}|\mathcal{F}^{train}])|_{k=\hat{k}_{N}}|}{|1+\bar{\lambda}(H_N(\tilde\pi_{N,\hat{k}_{N}}^{\eta;\mathrm{train}})-1)|}+\mathcal{D}_{\eta}\frac{|(Z_{N,U}^{k}-\mathbb{E}_{\mathbb{P}_{0}}[Z_{N,U}^{k}|\mathcal{F}^{train}])|_{k=\hat{k}_{N}}|}{|1+\tilde{\lambda}(H_N(\tilde\pi_{N,\hat{k}_{N}}^{\eta;\mathrm{train}})-1)|}\geq t+\tau^{\eta}(N,\hat{k}_{N}),\;E_{C}
\right\}+\mathbb{P}_{0}\{E_{C}^{c}\}$}\nonumber\\
&\scalebox{0.85}{$\displaystyle\leq\underbrace{\mathbb{P}_{0}\left\{
\bar{\alpha} \frac{|(Z_{N,H}^{k}-\mathbb{E}_{\mathbb{P}_{0}}[Z_{N,H}^{k}|\mathcal{F}^{train}])|_{k=\hat{k}_{N}}|}{|1+\bar{\lambda}(H_N(\tilde\pi_{N,\hat{k}_{N}}^{\eta;\mathrm{train}})-1)|}+\mathcal{D}_{\eta}\frac{|(Z_{N,U}^{k}-\mathbb{E}_{\mathbb{P}_{0}}[Z_{N,U}^{k}|\mathcal{F}^{train}])|_{k=\hat{k}_{N}}|}{|1+\tilde{\lambda}(H_N(\tilde\pi_{N,\hat{k}_{N}}^{\eta;\mathrm{train}})-1)|}\geq t+\tau^{\eta}(N,\hat{k}_{N}),\;E_{C},\;E_{f}
\right\}}_{\Delta_{N}^{tail}}+\underbrace{\mathbb{P}_{0}\{E_{f}^{c}\}}_{\leq \delta\text{ by Assumption \ref{ass:est converge}}}+\epsilon_{N}.$}\nonumber
\end{align}
}\noindent
Note that
{\small
\begin{align}
\Delta_{N}^{tail}&\leq \mathbb{P}_{0}\left\{
4\bar{\alpha}\left|\left(Z_{N,H}^{k}-\mathbb{E}_{\mathbb{P}_{0}}[Z_{N,H}^{k}|\mathcal{F}^{train}]\right)\middle|_{k=\hat{k}_{N}}\right|+4\mathcal{D}_{\eta}\left|\left(Z_{N,U}^{k}-\mathbb{E}_{\mathbb{P}_{0}}[Z_{N,U}^{k}|\mathcal{F}^{train}]\right)\middle|_{k=\hat{k}_{N}}\right|\geq t+\tau^{\eta}(N,\hat{k}_{N})
\right\}\nonumber\\
&\leq \mathbb{E}_{\mathbb{P}_{0}}\left[\mathbb{P}_{0}\left\{\left|\left(Z_{N,H}^{k}-\mathbb{E}_{\mathbb{P}_{0}}[Z_{H,U}^{k}|\mathcal{F}^{train}]\right)\middle|_{k=\hat{k}_{N}}\right|\geq \frac{t+\tau^{\eta}(N,\hat{k}_{N})}{8\bar{\alpha}}
\middle|\mathcal{F}^{train}\right\}\right]\nonumber\\
&\quad+\mathbb{E}_{\mathbb{P}_{0}}\left[\mathbb{P}_{0}\left\{
\left|\left(Z_{N,U}^{k}-\mathbb{E}_{\mathbb{P}_{0}}[Z_{N,U}^{k}|\mathcal{F}^{train}]\right)\middle|_{k=\hat{k}_{N}}\right|\geq \frac{t+\tau^{\eta}(N,\hat{k}_{N})}{8\mathcal{D}_{\eta}}\middle|\mathcal{F}^{train}\right\}\right]\nonumber\\
&\leq \underset{k\in\mathbb{N}}{\sum}\mathbb{E}_{\mathbb{P}_{0}}\left[
\begin{aligned}
&\mathbb{P}_{0}\left\{
\left|\left(Z_{N,H}^{k}-\mathbb{E}_{\mathbb{P}_{0}}[Z_{N,H}^{k}|\mathcal{F}^{train}]\right)\right|\geq \frac{t+\tau^{\eta}(N,k)}{8\bar{\alpha}}
\middle|\mathcal{F}^{train}\right\}\\
&+\mathbb{P}_{0}\left\{
\left|\left(Z_{N,U}^{k}-\mathbb{E}_{\mathbb{P}_{0}}[Z_{N,U}^{k}|\mathcal{F}^{train}]\right)\right|\geq \frac{t+\tau^{\eta}(N,k)}{8\mathcal{D}_{\eta}}\middle|\mathcal{F}^{train}\right\}
\end{aligned}
\right],\label{eqt:sum upper bound}
\end{align}
}\noindent
we conclude that \(\text{Eq. \eqref{eqt:sum upper bound}}\lesssim\underset{k\in\mathbb{N}}{\sum}\exp\bigg(-\frac{N(t+\tau^{\eta}(N,k))^{2}}{\mathtt{C}+\mathtt{C}(t+\tau^{\eta}(N,k))}\bigg)\) for some constant \(\mathtt{C}>0\) by adding Eqs. \eqref{eqt:Talagrand right} and \eqref{eqt:Talagrand left} in Lemma \ref{lemma:Talagrand} directly after relaxing the constants. The last inequality follows from Boole's inequality. Let \(\mathcal{J}^{1}=\{k:\mathtt{C}\geq\mathtt{C}(t+\tau^{\eta}(N,k))\}\) and \(\mathcal{J}^{2}=\{k:\mathtt{C}<\mathtt{C}(t+\tau^{\eta}(N,k))\}\). Then {\small \(\underset{k\in\mathbb{N}}{\sum}\exp\bigg(-\frac{N(t+\tau^{\eta}(N,k))^{2}}{\mathtt{C}+\mathtt{C}(t+\tau^{\eta}(N,k))}\bigg)=\underset{k\in\mathcal{J}^{1}}{\sum}\exp\bigg(-\frac{N(t+\tau^{\eta}(N,k))^{2}}{\mathtt{C}+\mathtt{C}(t+\tau^{\eta}(N,k))}\bigg)+\underset{k\in\mathcal{J}^{2}}{\sum}\exp\bigg(-\frac{N(t+\tau^{\eta}(N,k))^{2}}{\mathtt{C}+\mathtt{C}(t+\tau^{\eta}(N,k))}\bigg)\leq\exp\bigg(-\frac{Nt^{2}}{2\mathtt{C}}\bigg)\underset{k\in\mathbb{N}}{\sum}\exp\bigg(-\frac{N\tau^{\eta}(N,k)^{2}}{2\mathtt{C}}\bigg)+\exp\bigg(-\frac{Nt}{2\mathtt{C}}\bigg)\underset{k\in\mathbb{N}}{\sum}\exp\bigg(-\frac{N\tau^{\eta}(N,k)}{2\mathtt{C}}\bigg)\)}. Note that \(\underset{k\in\mathbb{N}}{\sum}\exp\bigg(-\frac{N\tau^{\eta}(N,k)^{2}}{2\mathtt{C}}\bigg)<\infty\) and \(\underset{k\in\mathbb{N}}{\sum}\exp\bigg(-\frac{N\tau^{\eta}(N,k)}{2\mathtt{C}}\bigg)<\infty\) given \(\tau^{\eta}(N,k)=C_{\eta}\sqrt{\frac{k}{N}}\) (see the proofs in Proposition \ref{lemma:log sample bound}). 
Consequently, we have
\begin{equation*}
\begin{aligned}
&\text{Eq. \eqref{eqt:sum tail upper bound target}}\leq\Delta_{N}^{tail}+\delta+\epsilon_{N}\leq \delta+2|\mathcal{K}_{N}|\exp\bigg(-\frac{3\ell N\underline{f}^{2}}{28}\bigg)+\bar{C}e^{-\frac{Nt^{2}}{2\mathtt{C}}}+\bar{C}e^{-\frac{Nt}{2\mathtt{C}}}
\end{aligned}
\end{equation*}
for some constant $\bar{C}\geq 1$. As a result, the following holds:
{\small
\begin{align}
&\resizebox{0.9\textwidth}{!}{$\mathbb{P}_{0}\left\{
\bar{\alpha} \frac{\left|\left(Z_{N,H}^{k}-\mathbb{E}_{\mathbb{P}_{0}}[Z_{N,H}^{k}|\mathcal{F}^{train}]\right)\middle|_{k=\hat{k}_{N}}\right|}{|1+\bar{\lambda}(H_N(\tilde\pi_{N,\hat{k}_{N}}^{\eta;\mathrm{train}})-1)|}+\mathcal{D}_{\eta}\frac{\left|\left(Z_{N,U}^{k}-\mathbb{E}_{\mathbb{P}_{0}}[Z_{N,U}^{k}|\mathcal{F}^{train}]\right)\middle|_{k=\hat{k}_{N}}\right|}{|1+\tilde{\lambda}(H_N(\tilde\pi_{N,\hat{k}_{N}}^{\eta;\mathrm{train}})-1)|}-\tau^{\eta}(N,\hat{k}_{N})\geq \sqrt{\frac{2\mathtt{C}}{N}\ln\left(\frac{4\bar{C}}{\delta}\right)}+\frac{2\mathtt{C}}{N}\ln\left(\frac{4\bar{C}}{\delta}\right)
\right\}$}\label{eqt:bound 2 target eqt}\\
&\resizebox{0.9\textwidth}{!}{$\leq\delta+2|\mathcal{K}_{N}|\exp\bigg(-\frac{3\ell N\underline{f}^{2}}{28}\bigg)+\bar{C}\exp\left(-\frac{N\left(\sqrt{\frac{2\mathtt{C}}{N}\ln\left(\frac{4\bar{C}}{\delta}\right)}+\frac{2\mathtt{C}}{N}\ln\left(\frac{4\bar{C}}{\delta}\right)\right)^{2}}{2\mathtt{C}}\right)+\bar{C}\exp\left(-\frac{N\left(\sqrt{\frac{2\mathtt{C}}{N}\ln\left(\frac{4\bar{C}}{\delta}\right)}+\frac{2\mathtt{C}}{N}\ln\left(\frac{4\bar{C}}{\delta}\right)\right)}{2\mathtt{C}}\right).$}\nonumber
\end{align}
}\noindent
Now, consider the case for \(N\geq\frac{28}{3\ell\underline{f}^{2}}\ln\big(\frac{4|\mathcal{K}_{N}|}{\delta}\big)\). Then \(2|\mathcal{K}_{N}|\exp\bigg(-\frac{3\ell N\underline{f}^{2}}{28}\bigg)\leq\frac{\delta}{2}\). In addition, we have
{\small
\begin{align*}
&\bar{C}\exp\left(-\frac{N\left(\sqrt{\frac{2\mathtt{C}}{N}\ln\left(\frac{4\bar{C}}{\delta}\right)}+\frac{2\mathtt{C}}{N}\ln\left(\frac{4\bar{C}}{\delta}\right)\right)^{2}}{2\mathtt{C}}\right)\\
&=\bar{C}\exp\left(-\frac{2\mathtt{C}\ln\left(\frac{4\bar{C}}{\delta}\right)+4\bar{C}\bigg(\sqrt{\frac{2\mathtt{C}}{N}\ln\left(\frac{4\bar{C}}{\delta}\right)}\bigg)\bigg(\ln\left(\frac{4\bar{C}}{\delta}\right)\bigg)+\frac{4\mathtt{C}^{2}}{N}\left(\ln\left(\frac{4\bar{C}}{\delta}\right)\right)^{2}}{2\mathtt{C}}\right)\leq\bar{C}\exp\left(-\frac{2\mathtt{C}\ln\left(\frac{4\bar{C}}{\delta}\right)}{2\mathtt{C}}\right)=\frac{\delta}{4}\quad \text{and}\\
&\bar{C}\exp\left(-\frac{N\left(\sqrt{\frac{2\mathtt{C}}{N}\ln\left(\frac{4\bar{C}}{\delta}\right)}+\frac{2\mathtt{C}}{N}\ln\left(\frac{4\bar{C}}{\delta}\right)\right)}{2\mathtt{C}}\right)\leq\bar{C}\exp\left(-\frac{2\mathtt{C}\ln\left(\frac{4\bar{C}}{\delta}\right)}{2\mathtt{C}}\right)=\frac{\delta}{4}.
\end{align*}
}\noindent
We thus conclude that \(\text{Eq. \eqref{eqt:bound 2 target eqt}}\leq 2\delta\), implying that: for \(N\geq\frac{28}{3\ell\underline{f}^{2}}\ln\big(\frac{4|\mathcal{K}_{N}|}{\delta}\big)\), with probability at least \(1-2\delta\),
{\small
\begin{equation*}
\begin{aligned}
&\bar{\alpha} \frac{\left|\left(Z_{N,H}^{k}-\mathbb{E}_{\mathbb{P}_{0}}[Z_{N,H}^{k}|\mathcal{F}^{train}]\right)\middle|_{k=\hat{k}_{N}}\right|}{|1+\bar{\lambda}(H_N(\tilde\pi_{N,\hat{k}_{N}}^{\eta;\mathrm{train}})-1)|}+\mathcal{D}_{\eta}\frac{\left|\left(Z_{N,U}^{k}-\mathbb{E}_{\mathbb{P}_{0}}[Z_{N,U}^{k}|\mathcal{F}^{train}]\right)\middle|_{k=\hat{k}_{N}}\right|}{|1+\tilde{\lambda}(H_N(\tilde\pi_{N,\hat{k}_{N}}^{\eta;\mathrm{train}})-1)|}-\tau^{\eta}(N,\hat{k}_{N})\\
&\leq \sqrt{\frac{2\mathtt{C}}{N}\ln\left(\frac{4\bar{C}}{\delta}\right)}+\frac{2\mathtt{C}}{N}\ln\left(\frac{4\bar{C}}{\delta}\right)=\sqrt{\frac{2\mathtt{C}}{N}\ln\left(\frac{4\bar{C}}{\delta}\right)}\left(1+\sqrt{\frac{2\mathtt{C}}{N}\ln\left(\frac{4\bar{C}}{\delta}\right)}\right)=O\Bigg(\sqrt{\frac{\ln\big(\frac{4}{\delta}\big)}{N}}\Bigg).
\end{aligned}
\end{equation*}
}\noindent
To conclude, we have: for \(N\geq\frac{28}{3\ell\underline{f}^{2}}\ln\big(\frac{4|\mathcal{K}_{N}|}{\delta}\big)\), with probability at least \(1-4\delta\),
{\small
\begin{equation}
\begin{aligned}\label{eqt:second term bound-3}
\text{Eq. \eqref{eqt:decomp 2 holdout}}\leq \frac{4(\bar{\alpha}+\mathcal{D}_{\eta})r_{N}}{\underline{f}^{2}}+\frac{(4\bar\alpha+4\sqrt2\mathcal D_\eta)c}{\underline f}\sqrt{\frac{V_{k_N^{\max}}}{N\ell}}+O\Bigg(\sqrt{\frac{\ln\big(\frac{4}{\delta}\big)}{N}}\Bigg).
\end{aligned}
\end{equation}
}\noindent

Finally, we combine the bounds obtained in Cases 1 and 2. Since the Case 1 bound holds simultaneously for all $k\in\mathcal K_N$ and the Case 2 bound controls the data-dependent selected index $\hat k_N$, we may directly take the infimum over $k\in\mathcal K_N$, even when $\mathcal E_{k,N}^{\mathrm{opt}}$ is random. The four uniform empirical-process events contribute a total failure probability of at most $4\delta$, while the common propensity-estimation event $E_f$ contributes at most $\delta$ and is counted only once. The denominator bounds required in Case 2 are ensured by the same common event, and the remaining centered-fluctuation controls contribute at most $2\delta$. Consequently, with probability at least $1-7\delta$, we obtain
\begin{equation*}
\begin{aligned}
\mathcal V^\eta(\pi_{\mathrm{DRO}}^{*;\eta})-\mathcal V^\eta(\tilde\pi_{N,\hat k_N}^{\eta;\mathrm{train}})&\leq\inf_{k\in\mathcal K_N}\Big\{\mathcal E_k^\eta+\mathcal E_{k,N}^{\mathrm{Rate}}+\mathcal E_{k,N}^{\mathrm{train}}+\mathcal E_{k,N}^{\mathrm{val}}+\mathcal E_{k,N}^{\mathrm{opt}}+\tau^\eta(N,k)\Big\}+\mathcal R_N^{\mathrm{sel}}.
\end{aligned}
\end{equation*}
This completes the proof.

\end{proof}

\begin{proof}{Proof of Proposition \ref{prop:robust sieve approximation}} \ 
Note that \(\mathcal{E}_k^\eta\) can be rewritten as \(\mathcal{V}^{\eta}(\pi_{\mathrm{DRO}}^{\ast;\eta})-\mathcal{V}^{\eta}(\pi_k^{*,\eta})\). In addition, since \(\pi_k^{*,\eta}\) is the maximizer of \(\mathcal{V}^\eta\) over the restricted class \(\Pi_k\), it holds for any arbitrary policy \(\tilde{\pi}_k \in \Pi_k\) that \(\mathcal{V}^\eta\left(\pi_k^{*,\eta}\right) \ge \mathcal{V}^\eta(\tilde{\pi}_k)\).
Therefore, we have
\begin{equation*}
\begin{aligned}
\mathcal{E}_k^\eta &= \mathcal{V}^\eta\left(\pi_{\mathrm{DRO}}^{\ast;\eta}\right) - \mathcal{V}^\eta\left(\pi_k^{*,\eta}\right)\leq \mathcal{V}^\eta\left(\pi_{\mathrm{DRO}}^{\ast;\eta}\right) - \mathcal{V}^\eta(\tilde{\pi}_k)\leq \underset{\mathbb{P}\in\mathcal{U}_{\mathbb{P}_{0}}(\eta)}{\sup}|\mathbb{E}_{\mathbb{P}}[Y(\tilde{\pi}_k(X))]-\mathbb{E}_{\mathbb{P}}[Y(\pi_{\mathrm{DRO}}^{\ast;\eta}(X))]|.
\end{aligned}
\end{equation*}
Now, let \(E=\{\omega:\tilde{\pi}_k(X(\omega))\neq\pi_{\mathrm{DRO}}^{\ast;\eta}(X(\omega))\}\). Then we have \(-M\mathbf{1}_{E}\leq Y(\tilde{\pi}_k(X))-Y(\pi_{\mathrm{DRO}}^{\ast;\eta}(X))\leq M\mathbf{1}_{E}\), which implies that \(\underset{\mathbb{P}\in\mathcal{U}_{\mathbb{P}_{0}}(\eta)}{\sup}|\mathbb{E}_{\mathbb{P}}[Y(\tilde{\pi}_k(X))]-\mathbb{E}_{\mathbb{P}}[Y(\pi_{\mathrm{DRO}}^{\ast;\eta}(X))]|\leq M\underset{\mathbb{P}\in\mathcal{U}_{\mathbb{P}_{0}}(\eta)}{\sup}\mathbb{P}\{E\}\). Let \(T(\omega)=\mathbf{1}_{\{\omega\in E\}}\). Then for any \(\mathbb{P}\in\mathcal{U}_{\mathbb{P}_{0}}(\eta)\), we have \(T\sim\mathrm{Bern}(p)\) with \(p=(\mathbb{P}_{0}\circ T^{-1})(\{1\})=\mathbb{P}_{0}\{E\}\) under \(\mathbb{P}_{0}\) and \(T\sim\mathrm{Bern}(q)\) with \(q=(\mathbb{P}\circ T^{-1})(\{1\})=\mathbb{P}\{E\}\) under \(\mathbb{P}\). According to data-processing inequality, we have \(D_{KL}(\mathbb{P}\circ T^{-1}\|\mathbb{P}_{0}\circ T^{-1})\leq D_{KL}(\mathbb{P}\|\mathbb{P}_{0})\leq\eta\). Note that \(D_{KL}(\mathbb{P}\circ T^{-1}\|\mathbb{P}_{0}\circ T^{-1})=d_{\mathrm{KL}}(q\|p)\), we conclude that \(\mathbb{P}\{E\}=q\leq \Psi_{\eta}(p)=\Psi_{\eta}(\mathbb{P}_{0}\{E\})\). Thus, we have
\begin{equation*}
\begin{aligned}
\mathcal{E}_k^\eta \leq M \, \Psi_\eta\!\left(\mathbb{P}_0\{\tilde{\pi}_k(X) \neq \pi_{\mathrm{DRO}}^{\ast;\eta}(X)\}\right).    
\end{aligned}
\end{equation*}
Since this inequality holds for every \(\tilde{\pi}_k \in \Pi_k\), we may take the infimum over all \(\tilde{\pi}_k \in \Pi_k\) on the right-hand side. Because \(M\) is constant and \(\Psi_\eta(\cdot)\) is continuous and non-decreasing, the infimum passes through the function, yielding
\begin{equation*}
\begin{aligned}
\mathcal{E}_k^\eta \leq M \, \Psi_\eta\!\left(\inf_{\pi \in \Pi_k} \mathbb{P}_0\{\pi(X) \neq \pi_{\mathrm{DRO}}^{\ast;\eta}(X)\}\right)= M \, \Psi_\eta(d_k^\eta).
\end{aligned}
\end{equation*}
Finally, taking the limit as \(k \to \infty\), the density condition \(d_k^\eta \to 0\) and the continuity property \(\Psi_\eta(0)=0\) imply
\begin{equation*}
\begin{aligned}
\lim_{k \to \infty} \mathcal{E}_k^\eta \leq \lim_{k \to \infty} M \, \Psi_\eta(d_k^\eta) = M \, \Psi_\eta(0) = 0.
\end{aligned}
\end{equation*}
Since \(\mathcal{E}_k^\eta \ge 0\) by definition, the approximation error must converge to zero. Thus, the optimal robust policy in the finite-complexity sieve class \(\Pi_k\) asymptotically achieves the same robust value as the optimal policy in the full infinite-dimensional target class \(\Pi\).
\end{proof}

\end{document}